\documentclass[10pt,twocolumn,letterpaper]{article}

\usepackage[pagenumbers]{cvpr}

\newcommand{\highlight}[1]{\textcolor[rgb]{0, .5, .7}{#1}}

\newcommand{\myparagraph}[1]{\vspace{0.1cm}\noindent {\bf #1}}

\usepackage{booktabs}
\usepackage{multirow}
\newcommand{\hcref}[1]{\hyperref[#1]{\cref{#1}}}
\newcommand{\hCref}[1]{\hyperref[#1]{\Cref{#1}}}
\newcommand{\ours}[1]{\ensuremath{\text{\paper}^{\text{#1}}}}
\usepackage{tikz}
\usepackage[T1]{fontenc}
\usepackage{fontawesome5}
\usetikzlibrary{positioning,fit,backgrounds,calc,arrows.meta,decorations.pathreplacing}
\usepackage{xspace}
\newcommand{\paper}{MIRAGE\xspace}
\newcommand{\imgdata}
{MIRAPIX\xspace}
\newcommand{\viddata}
{MIRAVID\xspace}

\usepackage{siunitx}
\usepackage{colortbl}
\providecommand{\zebrastripes}{}
\newcommand{\tablestyle}{\small\setlength{\tabcolsep}{3pt}\renewcommand{\arraystretch}{1.1}\zebrastripes}

\definecolor{MemNum}{HTML}{D9822B}
\DeclareRobustCommand{\stepnum}[1]{\tikz[baseline=(n.base)]\node[circle,fill=MemNum,text=white,
  inner sep=0pt,minimum size=1.55ex,font=\sffamily\bfseries\fontsize{5.5}{5.5}\selectfont] (n) {#1};}

\let\svthefootnote\thefootnote
\newcommand\freefootnote[1]{%
  \let\thefootnote\relax%
  \footnotetext{#1}%
  \let\thefootnote\svthefootnote%
}

\definecolor{cvprblue}{rgb}{0.21,0.49,0.74}
\usepackage[pagebackref,breaklinks,colorlinks,allcolors=cvprblue]{hyperref}
\usepackage[capitalize]{cleveref}

\def\confName{CVPR}
\def\confYear{2027}

 \title{MIRAGE: Unlocking Proactive Video  Understanding from Image Streams}

\author{
    \begin{tabular}{ccccc}
       Moritz Böhle$^*$ & Hedi Ben Younes$^*$ & Hala Chafik & Amélie Royer \\
    \small{moritz@kyutai.org} & \small{hedi@kyutai.org} & \small{hala.chafik@kyutai.org} &
    \small{amelie@kyutai.org} &
    \end{tabular}
     \\
    \vspace{.8cm}
 \emph{Kyutai Labs, Paris}
}

\begin{document}
\maketitle
\begin{abstract}
A streaming video assistant must decide when to speak proactively, and remember what it has seen in the past in a memory-efficient manner. Learning when to speak or remain silent requires dense and fine-grained temporal annotation. To this end, we propose two complementary synthetic data generation pipelines which enable proactive behavior when used as pre-finetuning: \imgdata turns  existing image-text datasets into synthetic image streams whose answers and reply times are exact by construction, without the need for reannotation; \viddata uses VLMs to generate multi-turn dialogues for the full length of real videos with a modular ``narrate-then-discuss'' approach. To handle long contexts while keeping memory costs low, we convert existing VLMs to ingest the visual stream via cross-attention such that videos are attended one frame at a time; image tokens are thus never stored in the KV cache. We show that the model still carries past visual information through structural text tokens that tag every  frame, such as the timestamps. Finally, we propose a standardized evaluation protocol for streaming models, unifying recent benchmarks while being more consistent with real deployment conditions. Our model family, \textbf{\paper}, sets a new state of the art among streaming models on proactive and temporal grounding benchmarks, and is highly competitive on video understanding, across backbones from 0.8B to 9B parameters, while memory stays low over long streams. The project page is available at \url{https://kyutai.org/mirage}
\freefootnote{$^*$\,Equal contribution.}
\end{abstract}

\begin{figure*}[t]
\centering
\includegraphics[width=\linewidth]{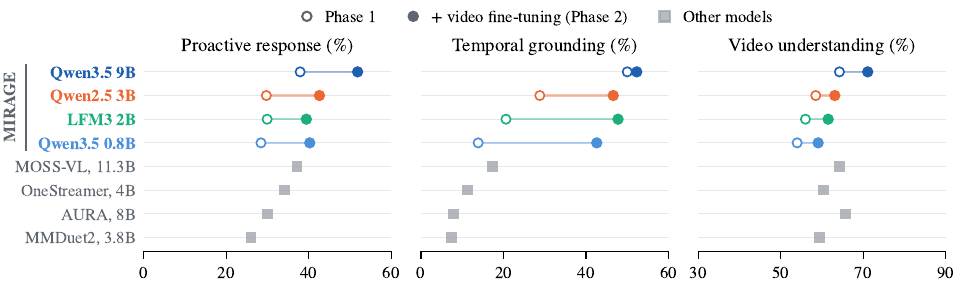}
\caption{\textbf{Proactive, video understanding, and temporal grounding performance of \paper models and baselines.}
Hollow circles show \paper after training on \imgdata and \viddata (Phase 1), filled circles after additional fine-tuning (Phase 2) on a mix of public video datasets and \viddata, see \hCref{sec:setup}.
For detailed results and evaluation protocol, see  \hCref{sec:experiments} and \hyperref[app:results]{Appendix \ref{app:results}}.
}
\label{fig:teaser}
\vspace{-0.25cm}
\end{figure*}

\section{Introduction}
\label{sec:intro}

A streaming video assistant takes in a live visual stream, such as what a camera sees, and discusses it with the user. Unlike offline video models, which can process a video post-hoc at an arbitrary frame rate, streaming video LLMs (sVLMs) receive the incoming stream as it happens, needing to proactively decide whether to speak or remain silent, answer questions about the current frame or past visual context, and  do this efficiently to allow for long conversations without running out of memory.

To achieve proactive behavior, existing sVLMs are trained on real videos annotated by humans or VLMs, or on speech transcripts~\cite{chen2024videollmonline,wang2024mmduet,chen2025livecc,lu2026aura,zeng2026onestreamer}. Human annotation is costly and not always accurate, thus VLMs have become a key tool to scale up sVLM training data~\cite{lu2026aura,wang2026mossvl,zeng2026onestreamer,wang2026mmduet2}.
Inference cost is a second challenge. Unlike the standard prefill-decode execution of VLMs, sVLMs must run at a sustained pace for a long time. However, when running on long video streams, most VLMs are limited by the memory bottleneck of their increasingly growing KV cache, as image tokens are directly interleaved within text tokens in the backbone's input sequence. To reduce memory costs, recent work prunes the KV cache~\cite{lu2026aura,xu2026streamingvlm}, compresses past frames~\cite{zhang2024flashvstream,zeng2025streamforest}, or replaces them with a text-based memory~\cite{chen2025livecc,zeng2026onestreamer}. These techniques reduce memory usage, but often at the expanse of performance over long contexts.
Finally, sVLM benchmarks~\cite{lin2024streamingbench,li2025ovobench,wang2025proactivevideoqa} show that proactive behavior remains a key challenge. Yet evaluation settings, such as frame rates or system prompts, differ across models and benchmarks and often do not match real deployment conditions, which makes a fair comparison difficult.
In summary, we identify and address three challenges to building strong and reliable sVLMs: \highlight{(i)} enabling proactive behavior without costly annotation, \highlight{(ii)} designing memory-efficient architectures with long context memory and \highlight{(iii)} evaluating sVLMs under realistic deployment conditions.

In this work, we propose \textbf{MIRAGE} (Multimodal Interactive Real-time Assistants from Generated Episodes), a family of sVLMs and the recipe to train them, tested on models ranging from 0.8B to 9B parameters. In particular:

\noindent \highlight{(i)} {We build two synthetic data pipelines to pre-finetune VLMs for proactive behaviors at a low annotation cost, while guaranteeing diversity of instruction formatting and streaming tasks encountered, matching real deployment use cases}: First, in \imgdata, we turn existing image-text datasets into synthetic image streams with dialogues, whose answers and reply times are exact by construction.
As illustrated in \hCref{fig:sfvstreams}, each sample  mimics a streaming scenario with proactive instructions and questions about past or current frames.
Second, in \viddata, a VLM annotates real videos with narrations and multi-turn dialogues across whole videos. These add real-video dynamics and natural multi-turn interactions; training on both in a pre-fine-tuning stage improves performance across video understanding tasks, especially for small models (\eg $\leq$ 3B).

\noindent \highlight{(ii)} To lower memory costs, we leverage  cross-attention (CA) VLMs, in which text tokens attend only to the latest frame~\cite{alayrac2022flamingo,bohle2025casa}, such that past image tokens are never stored in the KV cache.
Despite not explicitly retaining earlier video  frames, we show that the model nonetheless carries past visual information through structural text tokens, e.g. tokens marking the start and end of an image, timestamps, and silence/speak tokens. Memory cost thus grows only with the text sequence, allowing sustained execution for hours.

\noindent Finally,  \highlight{(iii)} we revisit existing sVLMs benchmarks and propose a rigorous unified protocol ensuring  evaluation stays consistent with deploying the models in a realistic setup for a variety of tasks (proactive responses, retrospective video understanding and temporal grounding). In particular this means evaluating the model under the same inference procedure for all tasks, at a fixed FPS and not allowing benchmark-specific system prompt.

\myparagraph{Contributions.} We introduce \highlight{(i)} \imgdata and \viddata, two synthetic data pipelines for pre-finetuning proactive sVLMs, \highlight{(ii)} \paper, a family of memory-efficient CA-based sVLMs that remember past frames through structural text tokens, and \highlight{(iii)} a unified evaluation protocol for sVLMs under realistic deployment conditions.
 \paper  set a new state of the art among sVLMs on proactive and temporal grounding benchmarks, is highly competitive on video understanding (\hCref{fig:teaser}), and runs efficiently over hours of streaming video.
We release the model weights, training and inference code, the \imgdata and \viddata pipelines, and the evaluation protocol for reproducibility: All released artifacts can be found at  \url{https://github.com/kyutai-labs/mirage}.

\section{Related Work}
\label{sec:related}
\vspace{-0.2cm}
\myparagraph{Streaming video LLMs.} A streaming video LLM (sVLM) makes two decisions at every frame: whether to reply, and what to say. Some models delegate the first decision to a separate module~\cite{fu2025vispeak,qian2025dispider,wang2025streambridge,ding2025streammind}.
VideoLLM-online~\cite{chen2024videollmonline} makes this decision part of the language model: After every frame, the model predicts either an end-of-turn token or the start of a reply.
Most later models, including ours, keep this end-to-end design and focus on what the model processes~\cite{wu2024videollmmod,li2025lionfs}, which states the model can
predict~\cite{xia2025streamo,zeng2026onestreamer,zhang2025eyewo}, or improving sVLMs training~\cite{zhang2025proassist,lu2026aura,wang2026mossvl,wang2026mmduet2,li2026streampro,tian2026syncpro}.

\myparagraph{Streaming supervision.}
Real video annotation for sVLMs is usually derived from human-annotated
segments~\cite{chen2024videollmonline,wang2024mmduet}, speech
transcripts~\cite{chen2025livecc,xu2026streamingvlm},
or annotations from a VLM
~\cite{wang2026mmduet2,lu2026aura,wang2026mossvl,xia2025streamo,zeng2026onestreamer,wang2025streambridge,yao2025timechatonline},
with the shared challenge of getting correct,  temporally aligned, annotations:
OneStreamer~\cite{zeng2026onestreamer} introduces VLM-judged verification stages to curate annotations, and MMDuet2~\cite{wang2026mmduet2} uses reinforcement learning to improve response timing.
In these datasets, the queries for a video are typically generated independently of each other, per scene, clip or question type, and then arranged by time~\cite{lu2026aura,wang2025streambridge,yao2025timechatonline}.
Similarly, \viddata annotates raw videos with narrations and whole-video dialogues: A VLM  reads the video a few seconds at once and plays the user and the assistant in turn, so that each turn follows from the dialogue so far.
In the offline video literature, past works have investigated learning temporal grounding and reasoning from synthetic sequences of still images rather than videos~\cite{deng2024seq2time,lydakis2025howimportant}.
Building on the long history of synthetic datasets~\cite{Fischer2015FlowNetLO,brown2025simsv}, we  bring  this paradigm to sVLMs:
\imgdata turns still images into streams with a decision at every frame, with proactive instructions, look-back questions, and immediate question-and-answer pairs.

\myparagraph{Cross-attention vision fusion.}
Most VLMs insert image tokens  directly into the language model's sequence.
Cross-attention (CA) models instead keep the image tokens outside the sequence and let the text tokens
attend to them~\cite{alayrac2022flamingo,laurencon2023obelics,grattafiori2024llama3,ye2024mplugowl3,dai2024nvlm,wang2026mossvl} via additional cross-attention layers.
MOSS-VL~\cite{wang2026mossvideopreview,wang2026mossvl} employs CA for sVLMs such that text tokens can cross-attend to all past video frames: As the sequence grows,  the cost of keeping all frames in memory becomes a bottleneck.
In contrast, in Flamingo~\cite{alayrac2022flamingo} and CASA~\cite{bohle2025casa}, text tokens attend only to the most recent image, and past images influence the model only through the text tokens that attended to them; \cite{bohle2025casa} shows that memory then stays nearly constant over long videos.
Motivated by this, we extend the CASA paradigm to build efficient sVLMs.

\myparagraph{The memory bottleneck.}
To achieve memory efficiency when the number of frames grows, insertion-based sVLMs employ a variety of context compression or retrieval strategies~\cite{zhang2024flashvstream,wang2024videollamb,di2025rekv,yao2025timechatonline,zeng2025streamforest,yang2025livestar},  dropping past frame tokens~\cite{lu2026aura}, using sliding
window attention~\cite{lu2026aura,xu2026streamingvlm},
or relying on textual memory~\cite{chen2025livecc,zeng2026onestreamer}.
These generally achieve efficiency at the expense of long context memory, with  performance degrading with video length.
We show that in CA-based sVLMs, memory of past frames can flow through structural text tokens (vision delimiters,
timestamps, silence/speak tokens), and this is sufficient to achieve good performance on long context video understanding tasks.

\section{Method}
\label{sec:method}
In \hCref{sec:data} we introduce two synthetic data pipelines for enabling proactive behavior:
\imgdata (\hcref{sec:sfv}) converts static image-text datasets into streams with exact and temporally grounded annotation at a low annotation cost. \viddata (\hcref{sec:alanis}) annotates real videos with narrations and dialogues, extending the construction principles of \imgdata to streaming understanding videos. In our experiments, both  pipelines are applied to publicly available sources: \imgdata draws on 10.2M annotated image samples, mainly from FineVision~\cite{wiedmann2025finevision}, and \viddata\ covers 176k videos (2.7k hours) from LLaVA-Video~\cite{zhang2024llavavideo} (\hCref{app:training}).
In \hCref{sec:model} we describe CA-based architectures for efficient streaming  processing and how we address the imbalance of speak and silence tokens in the loss.
Finally, in \hCref{sec:evalprotocol} we present our unified evaluation protocol for sVLMs under realistic deployment conditions.

\definecolor{SfvInk}{HTML}{262626}
\definecolor{SfvUser}{HTML}{2F6DB5}
\definecolor{SfvUserTint}{HTML}{DCE8F7}
\definecolor{SfvAsst}{HTML}{2E8B85}
\definecolor{SfvAsstTint}{HTML}{E3F1F0}
\definecolor{SfvPanel}{HTML}{F3F0E8}
\definecolor{SfvBox}{HTML}{E8A800}

\def\sfvtokside{2.8mm}
\def\sfvtokletter{5.4}
\tikzset{
  sfvtk/.style={minimum size=\sfvtokside,inner sep=0,text height={0.68*\sfvtokletter pt},text depth=0pt,
    rounded corners=.6mm,line width=.5pt,font=\rmfamily\fontsize{\sfvtokletter}{\sfvtokletter}\selectfont\itshape,text=SfvInk},
}
\newsavebox{\sfvboxQ}\newsavebox{\sfvboxA}\newsavebox{\sfvboxSil}\newsavebox{\sfvboxSpk}\newsavebox{\sfvboxSilNL}
\sbox{\sfvboxQ}{\tikz[x=1cm,y=1cm,baseline=(t.base)]\node[sfvtk,draw=SfvUser,fill=SfvUserTint] (t) {Q};}
\sbox{\sfvboxA}{\tikz[x=1cm,y=1cm,baseline=(t.base)]\node[sfvtk,draw=SfvAsst,fill=SfvAsstTint] (t) {A};}
\sbox{\sfvboxSil}{\tikz[x=1cm,y=1cm,baseline=(t.base)]{\node[sfvtk,draw=SfvAsst,fill=SfvAsst] (t) {};
  \foreach \dx in {-0.032,0.032}{\fill[white] ($(t.center)+(\dx-0.0125,-0.05)$) rectangle ++(0.025,0.1);}}}
\sbox{\sfvboxSpk}{\tikz[x=1cm,y=1cm,baseline=(t.base)]{\node[sfvtk,draw=SfvAsst,fill=SfvAsst] (t) {};
  \fill[white] ($(t.center)+(-0.039,-0.053)$) -- ++(0,0.106) -- ++(0.092,-0.053) -- cycle;}}
\sbox{\sfvboxSilNL}{\tikz[x=1cm,y=1cm,baseline=(t.base)]{\node[sfvtk,draw=SfvInk!35,dash pattern=on 1.2pt off 1pt,fill=none] (t) {};
  \foreach \dx in {-0.032,0.032}{\fill[SfvInk!35] ($(t.center)+(\dx-0.0125,-0.05)$) rectangle ++(0.025,0.1);}}}
\DeclareRobustCommand{\tokQ}{\usebox{\sfvboxQ}}
\DeclareRobustCommand{\tokA}{\usebox{\sfvboxA}}
\DeclareRobustCommand{\tokSil}{\usebox{\sfvboxSil}}
\DeclareRobustCommand{\tokSpk}{\usebox{\sfvboxSpk}}
\DeclareRobustCommand{\tokSilNL}{\usebox{\sfvboxSilNL}}
\newsavebox{\sfvboxT}
\sbox{\sfvboxT}{\tikz[x=1cm,y=1cm,baseline=(t.base)]\node[sfvtk,draw=SfvInk!45,fill=SfvInk!12] (t) {T};}
\DeclareRobustCommand{\tokT}{\usebox{\sfvboxT}}
\newcommand{\sfvtoks}[1]{\def\sfvsep{\hspace{.9pt}}#1}%

\newif\ifsfvlookback \sfvlookbackfalse

\newlength{\sfvu}
\def\sfvW{237.6}
\def\sfvpitch{48.2}
\def\sfvfw{44}
\def\sfvfh{30}
\def\sfvtx{97.7}
\def\sfvfont#1{\rmfamily\fontsize{#1}{1.22\dimexpr#1pt\relax}\selectfont}
\newcommand{\sfvhead}[3]{%
  \node[anchor=north west,inner sep=0,font=\sfvfont{7.6}\bfseries] at (0,\sfvy) {#1};
  \node[anchor=north east,inner sep=0,font=\sfvfont{6.6}\itshape,text=SfvInk!60] at (\sfvW,\sfvy-0.6) {source: #2};
  \pgfmathsetmacro{\sfvpt}{\sfvy-11.5}\pgfmathsetmacro{\sfvpb}{\sfvpt-#3}%
  \fill[SfvPanel] (0,\sfvpt) rectangle (\sfvW,\sfvpb);
}
\newcommand{\sfvtext}[3]{%
  \node[anchor=north west,inner sep=0,text width=136\sfvu,align=left,font=\sfvfont{6.5},text=SfvInk] at (\sfvtx,\sfvpt-3.2)
    {#1\\[2.2pt]{\tokQ}\ {\color{SfvInk!65}at #2}\\[.8pt]{\color{SfvUser}\itshape ``#3''}};
}
\newcommand{\sfvframe}[4]{%
  \pgfmathsetmacro{\sfvx}{(#1-1)*\sfvpitch}\pgfmathsetmacro{\sfvft}{\sfvpb-3.8}%
  \node[inner sep=0] at (\sfvx+\sfvfw/2,\sfvft-\sfvfh/2)
    {\includegraphics[width=\sfvfw\sfvu,height=\sfvfh\sfvu,keepaspectratio]{figs/fig3/#2}};
  \node[anchor=north west,inner sep=0,font=\sfvfont{6.2},text=SfvInk!70] at (\sfvx,\sfvft-\sfvfh-1.6) {#3};
  \node[anchor=north east,inner sep=0] at (\sfvx+\sfvfw,\sfvft-\sfvfh-1.6) {\sfvtoks{#4}};
}
\newcommand{\sfvanswer}[1]{%
  \node[anchor=east,inner sep=0,font=\sfvfont{6.6}\itshape,text=SfvAsst] at (\sfvW,\sfvpb-3.8-\sfvfh-16.5) {``#1''};
  \pgfmathsetmacro{\sfvynew}{\sfvpb-3.8-\sfvfh-25}\xdef\sfvy{\sfvynew}%
}

\begin{figure}[t]
\centering
\setlength{\sfvu}{\dimexpr\linewidth/238\relax}%
\begin{tikzpicture}[x=\sfvu,y=\sfvu]
  \xdef\sfvy{0}

  \sfvhead{Current Questions: Answer on the same frame}{FineVision}{40.3}
  \node[inner sep=0,anchor=west] at (3,{(\sfvpt+\sfvpb)/2}) {\includegraphics[width=48\sfvu]{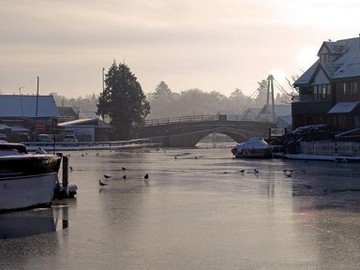}};
  \sfvtext{question: ``What is the bridge used to cross over?''\ \ answer: ``river''}{03:36}{What is the bridge used to cross over?}
  \sfvframe{1}{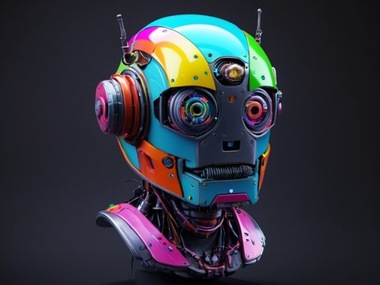}{03:32}{\tokSil}
  \sfvframe{2}{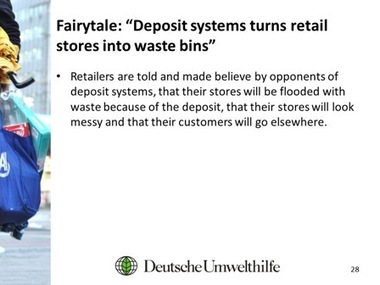}{03:33}{\tokSil}
  \sfvframe{3}{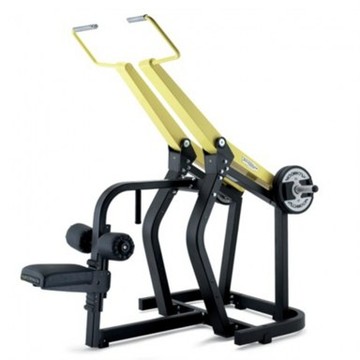}{03:34}{\tokSil}
  \sfvframe{4}{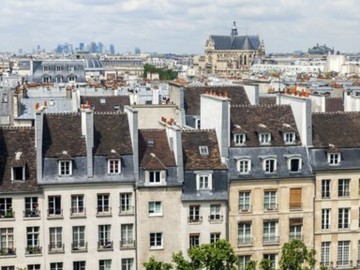}{03:35}{\tokSil}
  \sfvframe{5}{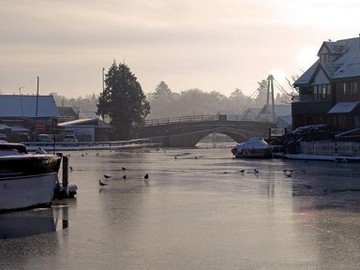}{03:36}{\tokQ\sfvsep\tokSpk\sfvsep\tokA}
  \sfvanswer{river}

  \sfvhead{Look-back Questions: What happened at \{time\} ?}{A-OKVQA}{55.7}
  \node[inner sep=0,anchor=west] at (3,{(\sfvpt+\sfvpb)/2}) {\includegraphics[width=48\sfvu]{}};
  \sfvtext{question: ``What will allow the people to see should this scene take place at night?''\ \ answer: ``street lamp''}{00:14}{Casting your mind back to 00:11, in that picture: What will allow \dots\ at night?}
  \sfvframe{1}{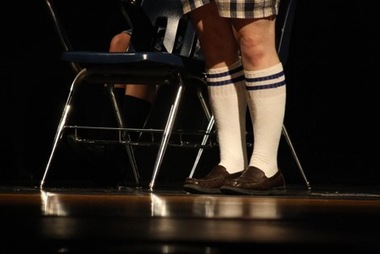}{00:10}{\tokSil}
  \sfvframe{2}{}{00:11}{\tokSil}
  \sfvframe{3}{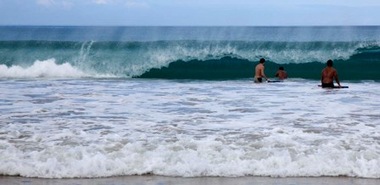}{00:12}{\tokSil}
  \sfvframe{4}{}{00:13}{\tokSil}
  \sfvframe{5}{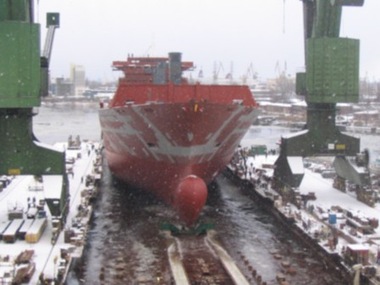}{00:14}{\tokQ\sfvsep\tokSpk\sfvsep\tokA}
  \sfvanswer{street lamp}

  \sfvhead{Proactive Questions: Pan until an object appears}{Open Images}{40.3}
  \node[inner sep=0,anchor=west] (src) at (3,{(\sfvpt+\sfvpb)/2}) {\includegraphics[width=53\sfvu]{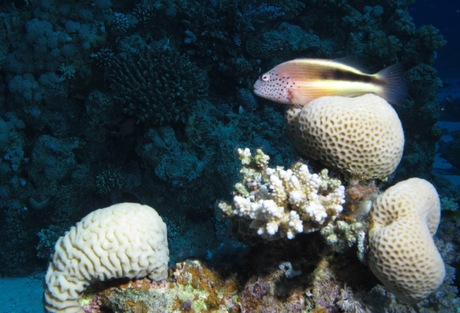}};
  \draw[SfvBox,line width=.8pt,shift={(src.north west)}] (0.538*53,-0.173*36.06) rectangle (0.896*53,-0.353*36.06);
  \sfvtext{box: ``Fish''}{00:00}{Say Fish the moment a Fish becomes visible.}
  \sfvframe{1}{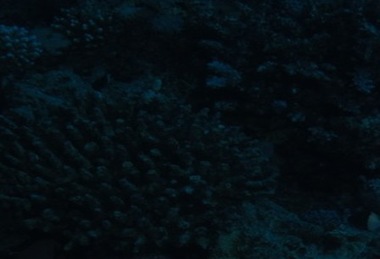}{00:52}{\tokSil}
  \sfvframe{2}{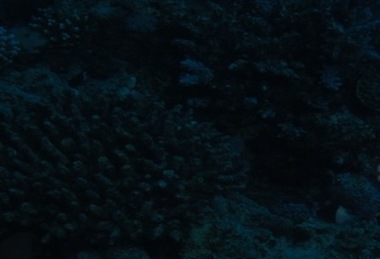}{00:53}{\tokSil}
  \sfvframe{3}{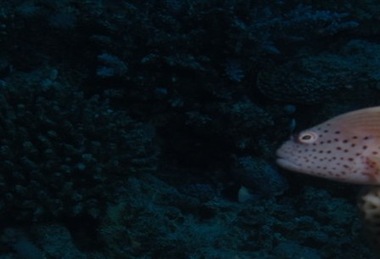}{00:54}{\tokSil}
  \sfvframe{4}{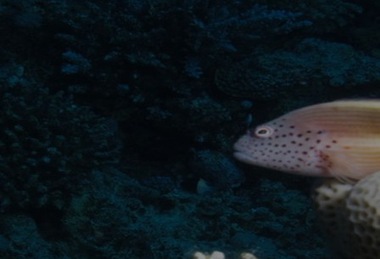}{00:55}{\tokSilNL}
  \sfvframe{5}{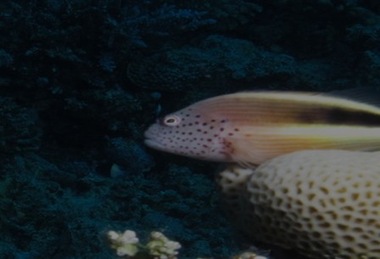}{00:56}{\tokSpk\sfvsep\tokA}
  \sfvanswer{Fish}

\end{tikzpicture}
\caption{\textbf{Building \imgdata.} Each row illustrates a question type, a source image-text sample, and an excerpt of the corresponding generated  \imgdata stream with the user question (\tokQ), the assistant's answer (\tokA), silence (\tokSil) and speak (\tokSpk) decisions. Dashed silence tokens are excluded from the loss computation.}
\label{fig:sfvstreams}
\vspace{-0.4cm}
\end{figure}

\subsection{Training data pipelines}
\label{sec:data}

\subsubsection{\imgdata}
\label{sec:sfv}
\imgdata is a synthetic data pipeline that turns image-text datasets into synthetic image streams with dialogue to train streaming behavior at a low annotation cost. We design it with three motivations: (i) since the streams are built from ground truth, their annotations are exact and temporally grounded by construction; (ii) it is cheap and configurable, as it needs no video collection or annotation and lets us vary the FPS, formatting, and time horizon of proactive tasks;  (iii) its annotations stay close to the backbone's training distribution, so the model learns streaming behavior, \eg proactive replies, while keeping its image understanding capabilities. For further details, see \hCref{app:datasets}.

\myparagraph{Temporal structure of \imgdata.}
A \imgdata sample is a stream of interleaved images and text, built from examples of the base  image dataset; in practice, we use $\sim$140 examples per stream.
The text spans form a dialogue between a user (questions or instructions) and an assistant (\ie the desired model answers).
As shown in \hCref{fig:sfvstreams}, we turn ground-truth image annotations into streaming question-answer dialogues with three time horizons.
(a) \textbf{Current:} questions about the latest frame, \eg ``\textit{describe the current scene}''.
(b) \textbf{Look-back:} questions about earlier frames, naming past frames by timestamp or context (\eg ``\textit{the image after the one showing \ldots}''), asking about the order of events, \etc.
(c) \textbf{Proactive:} The user gives an instruction that expects an answer on a future visual clue, \eg ``\textit{Alert me when you see a person}''.
In contrast to (a) and (b), the model must learn to stay silent and wait before answering.

\myparagraph{Generating full conversations.}
\imgdata further augments the image streams to resemble videos by turning single images into short clips and splicing them into the stream: a pan or zoom over an image, an image that is replaced by its edited version partway through a shot, or a synthetic transition between scenes, such as a cross-fade (\hCref{fig:sfvstreams}).
Each clip keeps the information that its question needs: for example, a pan for a proactive question continues until the annotated object comes into view, and the reply is due on that frame.
Note that \imgdata also includes negative examples, \ie proactive requests that are never fulfilled.

\myparagraph{Diversifying annotation format.}
By design, \imgdata allows for easily modifying the wording and style of instructions and answers.
In practice, we sample each instruction from varied similar sentence structures
(\eg ``\textit{tell me when a dog appears}'', ``\textit{let me know when a dog appears}''), draw system prompts from a broad pool, and vary how the assistant must reply when the event occurs: \eg, for events derived from captioned images, it could be a word that the user chooses freely, a short phrase from the caption of the image, or, when the user names no reply, the caption itself.
We find this variety makes the model more robust to request wordings not seen in training, see \hCref{app:ablationsfull}.

\subsubsection{\viddata}
\label{sec:realvideo} \label{sec:alanis}
\imgdata provides exact annotations for streams built from static images and QA annotations, which are often far from natural human dialogues.
For the model to also learn from real video signal and natural conversations, we build \viddata, a pipeline that annotates raw videos with VLM-generated narrations and whole-video dialogues, built on the same principles as \imgdata:
(i) \textit{Full-video conversations:}
Instead of concatenating isolated video clips, we annotate each video with one conversation that spans the whole video.
For this, we process the video in chunks of 4\,s, sampled at 8\,FPS for annotation, in two stages. In the first stage, the VLM narrates the video chunk by chunk: given its narration so far, it writes a caption on every frame that shows a change relative to what it has already described.
In a second stage, two instances of the VLM hold a conversation about the video, chunk by chunk, holding the role of the user and assistant respectively.
The narration of past chunks is given as context, such that later turns can refer back to earlier events, replies or instructions.
(ii) \textit{Diversity:}
Rather than relying on the VLM to  produce varied annotation, we create
the variety explicitly:
For each video, we sample the user's speaking style, the assistant's persona and, optionally, a standing instruction such as ``\textit{always mention when on-screen text appears}''.
For each chunk, we draw a few behaviors for the user to choose from, such as asking about the present or the past, asking to be alerted when something happens, or changing the assistant's persona.
(iii) \textit{Temporally grounded annotations:}
Neither model sees information beyond the current chunk,
preventing access to future information.
However, some instructions may benefit from knowledge of the future: for proactive tasks, a separate VLM call reads the narration of the following chunks and writes a request for an upcoming event the assistant should react to.
See \hCref{app:datasets} for further details and examples.

\begin{figure*}[tbh]
    \centering
    \input{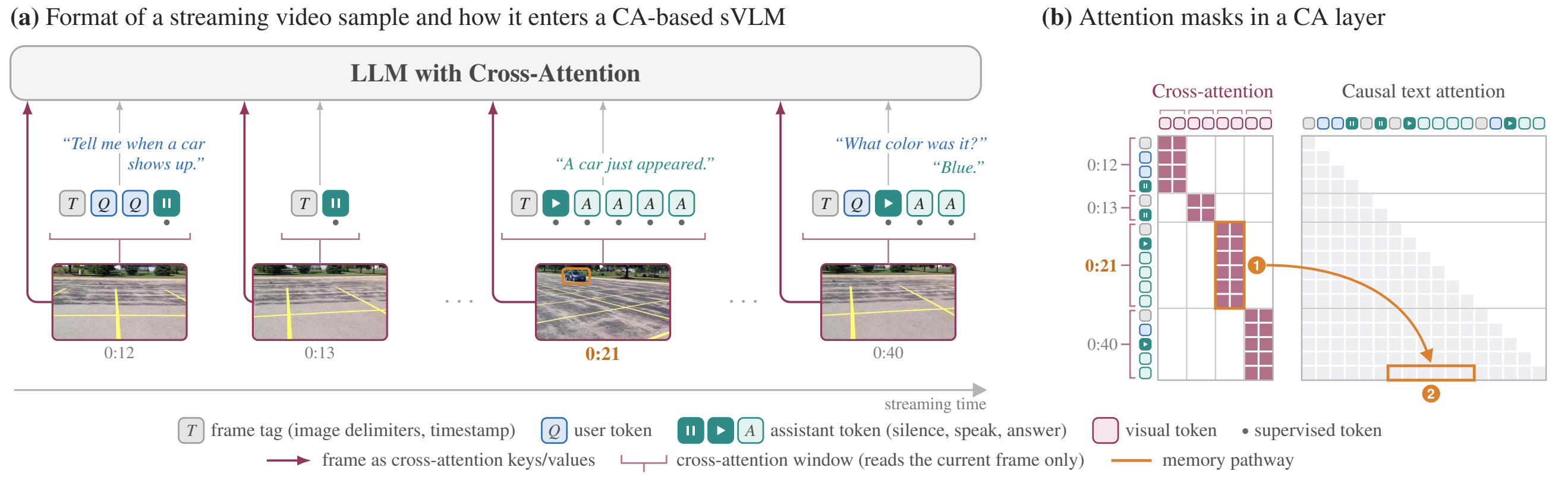}
    \caption{\textbf{\paper model and stream format.}
    \textbf{(a)}~Video frames are read through cross-attention (CA) and never enter the self-attention layers: as such they do not need to be kept in the KV cache, reducing memory cost. Each frame opens a new CA window, starting with a frame tag \tokT\ (image delimiters and timestamp). The model then either emits a silence token \tokSil\ or a speak token \tokSpk\ followed by its reply.
    \textbf{(b)}~In CA layers, each text window attends only to the visual tokens of its associated frame (left), so that we only need to keep the latest frame embeddings in memory. Text tokens attend to other text tokens using a standard causal attention (right).
    \stepnum{1} At 0:21, the text tokens in the current window, including structural tokens (\tokT\ \tokSil\ \tokSpk), capture information about the incoming car; \stepnum{2} at 0:40, the car frame is no longer available but the model can retrieve past frame information by attending to the text tokens of the previous window. }%
    \vspace{-0.25cm}
    \label{fig:architecture}
\end{figure*}

\subsection{Architecture Design}
\label{sec:model}
We build on and extend the formalism of CASA~\cite{bohle2025casa}, which shows that cross-attention-based image VLMs are an efficient alternative to the more widespread approach of directly inserting image tokens in the text tokens stream.

\myparagraph{CASA.}
In CASA, image tokens never enter the self-attention layers instead modifying text tokens via additional cross-attention (CA) layers (\hCref{fig:architecture}b). Moreover, text tokens only attend to the latest frame in CA layers, thus only the latest image embeddings need to be kept, which lowers the memory cost.
Building on this memory-efficient design, we adapt CASA to three backbone families:
Qwen2.5-VL~\cite{bai2025qwen25vl}, Qwen3.5~\cite{qwen35} and LFM~\cite{lfm2,lfm3}, replacing their attention layers with CASA layers. In our Qwen3.5 models, image tokens also enter the Gated DeltaNet (GDN) layers~\cite{yang2025gateddeltanet}. As these layers keep a state of constant size, this also does not increase the memory cost at inference time.
Finally, \cite{bohle2025casa} observes that insertion-based models typically yield slightly better visual understanding in return for their high memory cost. We perform a systematic ablation on LFM models, comparing CA and insertion including a sliding-window variant. We confirm this trend on absolute performance, but observe that CA-based variants are more stable in training, especially at small scale, and exhibit a better efficiency-accuracy trade-off ({\hyperref[app:cahybrid]{App. \ref{app:cahybrid}}}).

\myparagraph{Speak and silence tokens.}
We add learnable \texttt{speak} and \texttt{silence} token embeddings to the model's vocabulary and initialize them from the start-of-turn and end-of-turn tokens of the given backbone, respectively. These new tokens are inserted in the assistant turns to mark the model's decision to answer or stay silent, as illustrated in \hCref{fig:architecture}.
Our instruction format also carries structural tokens marking the timestamp of every frame as well as begin/end of image tokens marking the position of each frame in the text stream.

\myparagraph{Visual memory through text tokens.}
Because each cross-attention window attends only to its own frame, the image tokens of a frame are no longer available once the next one arrives.
However, the model can still access information from past frames indirectly by self-attending to the text tokens which cross-attended to them.
In \hCref{appl:gist}, we show that structural tokens  carry information about past frames beyond their CA windows and that in Qwen3.5 models, the state of the GDN layers can also carry such information.

\myparagraph{Training objective.} We train our sVLMs with next-token prediction and supervise only the tokens of the assistant turns, including its speak and silence tokens.
Silence tokens far outnumber speak tokens, creating an imbalance in the cross-entropy  loss.
To address this imbalance, we experiment with several correction schemes and find our training pipeline to be robust to the exact choice (\hCref{app:ablationsfull}).
In practice, we use two correction mechanisms, in different phases of training.
(i) \textit{Hard silence mining} applies the loss only to the silence tokens the model is least confident about, and a higher loss to speak tokens.
(ii) The \textit{$\alpha$-weighted silence loss} weights each silence token by $\alpha(d)$, which decays exponentially with $d$, the number of frames since the assistant's last speak token. Thus, for long consecutive silences
the weight of the silence tokens decreases, which prevents the model from falling completely silent after a long pause:
\begin{equation}
  \alpha(d) = \alpha_0 + (1-\alpha_0)\,\gamma^{d-1};
\end{equation}
$\alpha_0$ is a minimum value and $\gamma<1$ the decay factor. Silence tokens before the first speak token are weighted by $\alpha_0$.

\subsection{Evaluation protocol}
\label{sec:evalprotocol}

In the literature, evaluation of sVLMs is not standardized:
\eg FPS, number of frames and system prompts differ across models and benchmarks.
We propose a simple unified protocol centered around two principles.

\myparagraph{Everything is a stream.} A deployed model sees one stream and does not know which benchmark it is in, so we make no distinction between online and offline evaluation.
Video understanding and temporal grounding benchmarks are usually run offline: frames are subsampled uniformly from the whole video, which is not possible on a live stream, and sVLMs often switch to a dedicated mode for them.
We instead stream every video at the same frame rate as all other benchmarks, with teacher-forced silent assistant turns, and ask the question on the last frame.
We call this setting \emph{retrospective} video understanding as it tests how well the sVLMs retain past visual information.
Proactive benchmarks are run in \textit{closed loop}: instead of continuously polling whether it is time to answer~\cite{lin2024streamingbench}, the model produces a single rollout and decides at every frame whether to reply or stay silent.
\begin{figure}[t]
\centering
\includegraphics[width=\columnwidth]{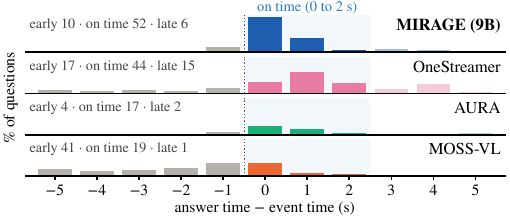}
\caption{\textbf{When do sVLMs answer?} We plot the distribution of the difference between answer time minus ground-truth event time in 1\,s bins, across all 250 questions of StreamingBench-Proactive and for different models. \paper (Qwen3.5-9B) answers most often on time and importantly, after the event happens; MOSS-VL tends to answer too early, while OneStreamer tends to answer late.}
\label{fig:sb_timing}
\vspace{-0.35cm}
\end{figure}

\myparagraph{One model for all benchmarks.} Published numbers often rely on a dedicated offline checkpoint~\cite{wang2026mossvl} or inference mode~\cite{zeng2026onestreamer}, on a system prompt written for one benchmark, such as proactive alerting~\cite{wang2025omnimmi,zeng2026onestreamer}, or on frame rates and frame limits chosen per benchmark.
To allow for a fair comparison of a single, deployable model, we evaluate each model as one checkpoint with one system prompt, at 1\,FPS and $448^2$ pixels per frame without a frame limit, on all tasks.

Finally, a reply only counts when the event happens. Wide tolerance windows credit early or absent replies: on StreamingBench, MOSS-VL answers up to 5\,s before the event on 41\% of the questions (\hCref{fig:sb_timing}), and under the official RIVER scorer~\cite{Shi2026RIVERAR} a silent model scores 68.6 on very long videos (\hCref{app:eval}).
We count a reply only in a short, fixed window at the event.
In \hyperref[app:eval]{Appendix~\ref{app:eval}}, we reproduce, where possible, the reported results of the baselines, and  discuss how our protocol differs from existing ones.

\section{Experiments}
\label{sec:experiments}
\label{sec:setup}

\subsection{Experimental Setup}

\myparagraph{Backbones.}
We train seven \paper models across three families:  Qwen2.5-VL (3B, 7B) is a standard self-attention VLM; LFM2.5 and LFM3 (1.6B and 2B) are hybrid architectures mixing self-attention and short convolution layers;
Qwen3.5 (0.8B, 4B, 9B) is a natively multimodal hybrid architecture alternating   GDN layers with self-attention.
For all models, we convert the self-attention layers to ingest image tokens via cross-attention rather than by inserting them in the stream as described in \hyperref[app:casa]{Appendix \ref{app:casa}}.

\myparagraph{Training.}
\label{sec:pipeline}
 \paper training  consists of  three phases. \textbf{Phase 0} follows CASA~\cite{bohle2025casa} and finetunes the cross-attention-converted model for 12k steps on FineVision~\cite{wiedmann2025finevision}. \textbf{Phase 1} is a pre-finetuning of 24k steps on 55\% \imgdata, 30\% \viddata dialogues and 15\% \viddata narrations, with hard silence mining to correct the silence imbalance (\hCref{sec:model}). \textbf{Phase 2} is a short finetune of 3k steps on public video data and \viddata dialogues, with the $\alpha$-weighted silence loss. All runs use 16 H100 GPUs and the same hyperparameters for all models (\hyperref[app:training]{Appendix \ref{app:training}}).

\myparagraph{Training data.}
For Phase 1,
\imgdata is built on a  subset of FineVision~\cite{wiedmann2025finevision}, COCO captions~\cite{lin2014coco}, OpenImages detections~\cite{kuznetsova2020openimages}, OmniEdit edit pairs~\cite{wei2024omniedit}, Sherlock region annotations~\cite{hesselhwang2022abduction}, PIN objects~\cite{Dorkenwald_2024_CVPR} and DOCCI dense captions~\cite{onoe2024docci}.
\viddata is generated with Gemma-4-31B~\cite{team2026gemma} on the videos of LLaVA-Video-178K~\cite{zhang2024llavavideo} and RepCount~\cite{hu2022transrac}.
In Phase 2, we train on 25\% \viddata dialogues, 50\% OneStreamer~\cite{zeng2026onestreamer}, a recent sVLM training dataset, and 25\% of public offline video data (LLaVA-Video-178K, CLEVRER~\cite{yi2020clevrer}, TimeLens~\cite{zhang2025timelens}).
For each dataset we only use their training split and remove any video that also occurs in one of our evaluation benchmarks.

\subsection{Evaluation}
\label{sec:evalsetup}

\myparagraph{Protocol.}
We evaluate \paper and all baselines under the protocol of \hCref{sec:evalprotocol} with videos sampled at 1\,FPS and $448^2$ pixels, with no limit on the number of frames. Each model uses a single system prompt for all benchmarks: baselines use their recommended streaming prompts, and a single system prompt is selected for \paper models.

\myparagraph{Baselines and metrics.}
We compare to  AURA (8B)~\cite{lu2026aura},  MOSS-VL-Realtime (11B)~\cite{wang2026mossvl}, OneStreamer (4B)~\cite{zeng2026onestreamer} and MMDuet2 (3B)~\cite{wang2026mmduet2},
 using their official inference code.

For readability, we report scores averaged per capability: proactive, video understanding, temporal grounding, and image understanding as defined in the following.

\myparagraph{Proactive benchmarks} include StreamingBench proactive \cite{lin2024streamingbench}, RIVER-Pro-Instant~\cite{Shi2026RIVERAR},
OmniMMI PA~\cite{wang2025omnimmi} and ProactiveVideoQA~\cite{wang2025proactivevideoqa}.
On StreamingBench, a reply counts as correct if it comes at most 2\,s after the ground-truth event; a reply before the event does not count. On RIVER-Pro-Instant we use the Short and Medium buckets.
 Its original metric gives full credit in a window around the event whose size grows with the video length, so the timing requirement is looser for longer videos. We instead use the same window for all videos: full credit within 2\,s before and after the event, then a linear decrease to zero at 4\,s.
 OmniMMI PA counts a reply if it falls within an annotated time span provided for each event.
Finally, ProactiveVideoQA additionally scores \textit{what} the model says using an LLM as a judge (PAUC metric): we use the benchmark's scoring code, with Qwen3-32B as the judge, see also \hyperref[app:eval]{Appendix~\ref{app:eval}}.

\myparagraph{Video understanding} is measured on common video QA benchmarks: NExT-QA~\cite{xiao2021next}, MVBench~\cite{Li_2024_CVPR}, PerceptionTest~\cite{patraucean2023perceptiontest}, Video-MME~\cite{fu2025video}, LongVideoBench~\cite{wu2024longvideobench} and MLVU~\cite{zhou2025mlvu}, and the real-time and sequential splits of StreamingBench.
Questions are asked on the last frame and we use the scoring method of the original benchmarks.

\myparagraph{Temporal grounding} is measured on Charades-STA~\cite{gao2017tall}, ActivityNet Captions~\cite{krishna2017densecaptioning} and QVHighlights~\cite{lei2021qvhighlights}, as re-annotated by TimeLens~\cite{zhang2025timelens}.
At the end of the video, the model is asked for the start and end time of an event; we report the fraction of answers whose time span overlaps the ground truth with an IoU of at least 0.5 (R@0.5).

\myparagraph{Long-range memory} is measured on RIVER~\cite{Shi2026RIVERAR},  where questions are asked at different delays after the event  (RIVER-Live-Perception and RIVER-Retro-Memory).

\myparagraph{Image understanding} is measured on six image benchmarks: CountBenchQA~\cite{paiss2023countbench,beyer2024paligemma}, AI2D~\cite{kembhavi2016ai2d}, ChartQA~\cite{masry2022chartqa}, OCRBench~\cite{liu2024ocrbench}, RealWorldQA~\cite{xai2024realworldqa} and TextVQA~\cite{singh2019textvqa}, with a single image per stream; the question is asked on this frame, and we report the accuracy of each benchmark.

\subsection{Main results}

\begin{table*}
\centering
\small
\resizebox{\linewidth}{!}{%
\begin{tabular}{lcccc>{\columncolor{gray!12}}ccccccccc>{\columncolor{gray!12}}cccc>{\columncolor{gray!12}}c}
\toprule
\multirow{2}{*}{Model}
  & \multicolumn{5}{c}{\textbf{Proactive}} & \multicolumn{9}{c}{\textbf{Video Understanding}} & \multicolumn{4}{c}{\textbf{Temporal grounding}} \\
\cmidrule(lr){2-6} \cmidrule(lr){7-15} \cmidrule(lr){16-19}
  & \footnotesize SB-PA & \footnotesize RIVER & \footnotesize PA & \footnotesize PVQA & \footnotesize\textbf{Avg} & \footnotesize NQA & \footnotesize PT & \footnotesize MVB & \footnotesize VMME & \footnotesize LVB & \footnotesize MLVU & \footnotesize SB-RT & \footnotesize SB-SQA & \footnotesize\textbf{Avg} & \footnotesize CSTA & \footnotesize ANet & \footnotesize QVH & \footnotesize\textbf{Avg} \\
\midrule
MOSS-VL-RT {\scriptsize\textcolor{gray}{11B}} & 19.2 & 31.9 & 55.0 & 42.7 & 37.2 & 77.1 & 62.9 & 58.4 & \underline{62.1} & 58.3 & 68.3 & 77.7 & 49.6 & 64.3 & 19.4 & 14.5 & 18.0 & 17.3 \\
AURA {\scriptsize\textcolor{gray}{8B}} & 17.2 & 35.6 & 37.0 & 30.5 & 30.1 & \textbf{82.4} & \textbf{76.9} & \underline{68.3} & 56.4 & 52.8 & 53.4 & \underline{81.1} & \underline{54.0} & 65.7 & 15.5 & 4.9 & 3.3 & 7.9 \\
MMDuet2 {\scriptsize\textcolor{gray}{3B}} & \phantom{0}6.8 & 18.1 & 39.5 & 39.6 & 26.0 & 78.9 & 63.0 & 62.8 & 49.6 & 50.7 & 48.1 & 75.8 & 46.4 & 59.4 & 7.6 & 5.5 & 9.1 & 7.4 \\
OneStreamer {\scriptsize\textcolor{gray}{4B}} & 44.4 & 11.8 & 34.5 & \textbf{45.6} & 34.1 & 78.3 & 66.8 & 63.0 & 50.4 & 53.0 & 52.8 & \textbf{81.6} & 37.2 & 60.4 & 20.8 & 7.9 & 5.3 & 11.3 \\
\;\;+ captions & -- & -- & -- & -- & -- & 78.6 & 65.5 & 62.5 & 53.4 & 54.3 & 55.3 & \textbf{81.6} & --$^\ast$ & -- & 30.7 & 9.3 & 7.2 & 15.7 \\
\midrule
\multicolumn{19}{l}{{\textbf{\paper (ours)}}} \\
\;\;Qwen3.5-0.8B & 44.4 & 32.0 & 49.0 & 35.6 & 40.3 & 68.1 & 66.2 & 57.3 & 53.3 & 53.0 & 56.3 & 72.3 & 46.0 & 59.1 & 30.4 & 40.4 & 57.0 & 42.6 \\
\;\;LFM2.5-1.6B & 25.2 & 34.6 & 41.0 & 33.0 & 33.5 & 68.6 & 63.4 & 53.5 & 46.2 & 44.6 & 53.3 & 70.5 & 45.6 & 55.7 & 24.5 & 24.0 & 31.1 & 26.5 \\
\;\;LFM3-2B & 39.2 & 34.9 & 46.5 & 37.1 & 39.4 & 76.2 & 66.3 & 59.7 & 52.2 & 54.8 & 62.7 & 75.3 & 44.8 & 61.5 & 38.2 & 43.1 & 62.0 & 47.8 \\
\;\;Qwen2.5-VL-3B & 47.2 & 37.2 & 51.0 & 35.0 & 42.6 & 78.2 & 66.0 & 62.8 & 57.1 & 57.1 & 66.5 & 75.9 & 41.2 & 63.1 & 36.6 & 42.1 & 61.1 & 46.6 \\
\;\;Qwen2.5-VL-7B & 39.6 & 38.4 & 52.0 & 38.4 & 42.1 & 80.8 & 68.4 & 65.0 & 59.8 & 58.2 & 67.4 & 76.6 & 46.0 & 65.3 & 35.6 & 38.0 & 47.4 & 40.3 \\
\;\;Qwen3.5-4B & \textbf{56.0} & \underline{43.2} & \underline{63.5} & 42.5 & \underline{51.3} & 79.9 & 74.5 & 66.5 & 61.7 & \underline{59.9} & \underline{71.0} & 78.1 & 51.2 & \underline{67.9} & \textbf{44.9} & \textbf{53.0} & \textbf{68.2} & \textbf{55.4} \\
\;\;Qwen3.5-9B & \underline{51.6} & \textbf{46.6} & \textbf{66.0} & \underline{43.2} & \textbf{51.9} & \underline{82.0} & \underline{75.9} & \textbf{70.3} & \textbf{67.2} & \textbf{62.5} & \textbf{76.0} & 79.5 & \textbf{55.2} & \textbf{71.1} & \underline{42.1} & \underline{50.4} & \underline{64.4} & \underline{52.3} \\
\bottomrule
\end{tabular}
}

{\\[.1em]\color{gray}\scriptsize{$^\ast$In the official code release, OneStreamer's caption pipeline is not designed to answer follow-up questions and can therefore not be evaluated on SB-SQA.
}}
\caption{\textbf{sVLM scores.} SB-PA: StreamingBench (SB) proactive; RIVER: mean of RIVER-Pro-Instant-Short and -Medium; PA: OmniMMI PA; PVQA: mean of ProactiveVideoQA splits; {NQA: NExT-QA; PT: PerceptionTest; MVB: MVBench;} VMME: Video-MME, mean of Short, Medium and Long; LVB: LongVideoBench. SB-RT / SB-SQA: SB real-time / sequential. {Temporal grounding: R@0.5 for Charades-STA (CSTA), ActivityNet Captions (ANet) and QVHighlights (QVH), TimeLens versions.}  \textbf{Best} in bold, \underline{second best} underlined.}
\vspace{-0.35cm}
\label{tab:mainresults}
\end{table*}

\myparagraph{Proactive video tasks.}
\hCref{tab:mainresults} reports the results on proactive benchmarks. Six of our seven models, from all three backbone families, obtain a higher proactive average than every baseline. This includes our smallest model, Qwen3.5-0.8B (40.3 vs.\ 37.2 for the best baseline), although the baselines have 4 to 14$\times$ more parameters.
Our best models outperform all baselines on StreamingBench proactive (56.0 vs.\ 44.4), RIVER-Pro-Instant (58.4 vs.\ 54.1 on Short, 34.7 vs.\ 20.9 on Medium) and OmniMMI PA (66.0 vs.\ 55.0).
On ProactiveVideoQA, which scores the content of replies with an LLM judge, our models remain competitive (\hCref{app:eval}).
Lastly, \hCref{fig:sb_timing} shows that \paper answers at the event time more consistently than the baselines.

\begin{figure}[b]
  \centering
  \vspace{-0.3cm}
\includegraphics[width=\columnwidth]{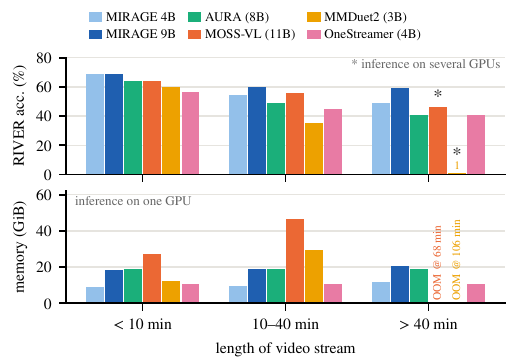}
  \caption{\textbf{Recall and memory on long contexts.} \textbf{Top:} RIVER Live-Perception and Retro-Memory accuracy, with the questions grouped by stream length. \textbf{Bottom:} Peak GPU memory per group on a single H100. \paper yields the highest accuracy on long streams with a low memory cost. In contrast, MOSS-VL and MMDuet2 run out of memory. AURA and OneStreamer prune past tokens to keep memory cost constant. We run OneStreamer in its inference mode where past frames are retained as text captions.
  }
  \label{fig:river_memory}
\end{figure}

\myparagraph{Retrospective video understanding.}
We report results on video understanding benchmarks under the retrospective protocol of \hCref{sec:evalprotocol}, so the score reflects what the model retains from the stream, as it would in deployment.
On video understanding, our models are competitive at all sizes: at 3B and 4B, they exceed the baselines of the same size (63.1 vs.\ 59.4 for MMDuet2, 67.9 vs.\ 60.4 for OneStreamer), and our two largest Qwen3.5 models obtain the highest averages overall (67.9 and 71.1 vs.\ 65.7 for AURA, \hCref{tab:mainresults}).
\paper with Qwen3.5-9B scores best on five of eight benchmarks and is close to the best on the others. On Video-MME Long, it scores best (56.4 vs.\ 51.6 for MOSS-VL), although it attends to only one frame at a time.

\myparagraph{Temporal grounding.}
Temporal grounding asks for the time span of an event after the whole video has been streamed, so the model must recall what it saw and when.
Again, although their CA layers attend only to one frame at a time, all seven \paper models obtain a higher grounding average than every baseline (26.5 to 55.4 vs.\ 17.3 for the best baseline, \hCref{tab:mainresults}). With Qwen3.5-4B, \paper reaches 44.9, 53.0 and 68.2 R@0.5 on Charades-STA, ActivityNet Captions and QVHighlights.

\myparagraph{Efficiency on long streams.}
As the number of frames increases in long streams, memory becomes a bottleneck. \hCref{fig:river_memory} reports accuracy on RIVER Live-Perception and Retro-Memory, and GPU memory, at different stream lengths.
By design, AURA and OneStreamer keep a flat memory as the stream grows (about 19 and 10.5\,GiB), and their accuracy falls from 63.7 and 56.3 on the shortest streams to 40.4 and 40.6 on the longest, respectively.
MOSS-VL's state grows by about 650\,MiB/minute. It runs out of memory on a single H100 after 68 minutes, and still scores below \paper on the longest streams (46.1 vs.\ 59.4).
\paper never adds image tokens to its KV cache, so its memory grows only with the text sequence, by about 21\,MiB/minute, roughly 30$\times$ less than MOSS-VL.
\ours{Qwen3.5-9B} leads at every stream length and loses only 9.6 points from the shortest to the longest streams. Please refer to \hCref{app:efficiency} for additional details.

\myparagraph{Real Deployment.}
While streaming benchmarks are useful to validate and iterate during model development, they cannot cover actual deployment in the wild. \hyperref[app:quali]{Appendix \ref{app:quali}}  provides qualitative examples of real world interaction between a user and \paper to assess real usage performance.

\begin{table}[t]
\centering
\footnotesize
\begin{tabular*}{\linewidth}{@{}l@{\extracolsep{\fill}}ccrccr@{\hspace{0.8em}}}
\toprule
 & \multicolumn{3}{c}{Proactive score} & \multicolumn{3}{c}{Image understanding score} \\
\textbf{(a)} Phase 1 & without & with & $\Delta$ & without & with & $\Delta$ \\
\midrule
Qwen2.5-VL-3B & 28.2 & 42.6 & \textcolor[rgb]{0,.5,.2}{+14.4} & 65.0 & 66.6 & \textcolor[rgb]{0,.5,.2}{+1.6} \\
Qwen2.5-VL-7B & 34.5 & 42.1 & \textcolor[rgb]{0,.5,.2}{+7.6} & 69.8 & 68.5 & \textcolor[rgb]{.75,0,0}{$-$1.3} \\
Qwen3.5-0.8B & 24.2 & 40.3 & \textcolor[rgb]{0,.5,.2}{+16.1} & 58.1 & 63.1 & \textcolor[rgb]{0,.5,.2}{+5.0} \\
Qwen3.5-4B & 45.1 & 51.3 & \textcolor[rgb]{0,.5,.2}{+6.2} & 69.4 & 71.9 & \textcolor[rgb]{0,.5,.2}{+2.5} \\
Qwen3.5-9B & 47.8 & 51.9 & \textcolor[rgb]{0,.5,.2}{+4.1} & 72.9 & 73.3 & \textcolor[rgb]{0,.5,.2}{+0.4} \\
LFM2.5-1.6B & 19.7 & 33.5 & \textcolor[rgb]{0,.5,.2}{+13.8} & 64.7 & 67.6 & \textcolor[rgb]{0,.5,.2}{+2.9} \\
LFM3-2B & 29.9 & 39.4 & \textcolor[rgb]{0,.5,.2}{+9.5} & 66.8 & 69.3 & \textcolor[rgb]{0,.5,.2}{+2.5} \\
\bottomrule
\end{tabular*}

\vspace{0.5em}
\begin{tabular*}{\linewidth}{@{}l@{\extracolsep{\fill}}cccc@{}}
\toprule
\textbf{(b)} Phase 1 data & Proactive & Video QA & Grounding & Images \\
\midrule
LLaVA-Video & 29.0 & 59.7 & 29.1 & 55.4 \\
\viddata & 33.0 & 62.6 & 37.6 & 59.0 \\
\imgdata & 35.2 & 62.1 & 43.4 & 65.4 \\
\imgdata{} + \viddata & \textbf{42.6} & \textbf{63.1} & \textbf{46.6} & \textbf{66.6} \\
\bottomrule
\end{tabular*}

\caption{\textbf{Benefits of Phase 1 training.} Scores are defined as in \hCref{sec:evalsetup}, and reported after the full \paper training, including Phase 2 finetuning. \textbf{(a)} Phase 1 improves the proactive score of every backbone and image understanding for six of the seven. \textbf{(b)} Data used during Phase~1 (Qwen2.5-VL-3B, one seed): \imgdata \textit{and} \viddata together is best on every measure, while training LLaVA-Video alone performs  the worst.}
\label{tab:phase1benefits}
 \vspace{-0.3cm}
\end{table}

\subsection{Ablation experiments.}

\myparagraph{Phase 1 pre-finetuning.}
\hCref{tab:phase1benefits}a compares the full training pipeline (Phase 1 + Phase 2) with training Phase 2 alone. Pre-finetuning on \imgdata and \viddata in Phase 1 improves the proactive score of every backbone, by 4.1 to 16.1 points, and within each model family the gain is larger for the smaller model. The gain persists when Phase 2 alone is trained for longer (\hCref{app:ablationsfull}). Phase 1 also raises the image understanding score of six of the seven backbones, by 0.4 to 5.0 points; it helps small models ($\leq$\,3B) most, making it particularly interesting for building efficient sVLMs.

\myparagraph{Data used in Phase 1.}
\hCref{tab:phase1benefits}b ablates the data distribution in Phase 1. Combining \imgdata and \viddata is best on every measure, which is most clearly observed on proactive tasks (42.6 vs.\ 35.2 and 33.0 for either alone). Each pipeline alone already improves over LLaVA-Video across tasks, and \imgdata retains strong video understanding (62.1). \imgdata, which is built from image question answering datasets and has exact temporal alignment by design, contributes most to image understanding and grounding  as expected (65.4 and 43.4 vs.\ 59.0 and 37.6 for \viddata alone). We provide additional results in \hCref{app:ablationsfull}.

\begin{table}
    \centering
      \centering
  \small
  \setlength{\tabcolsep}{3.5pt}
  \resizebox{.95\linewidth}{!}{%
  \begin{tabular}{@{}ll ccc@{}}
    \toprule
    Model & Hidden & Proactive & Video und. & Grounding \\
    \midrule
    Qwen2.5-VL-3B & -- & 45.1 & 63.8 & 46.6 \\
      & tags & 32.0 & 54.6 & \phantom{0}6.0 \\
      & + silence & 13.8 & 53.5 & \phantom{0}4.8 \\
    \midrule
    LFM3-2B & -- & 40.2 & 62.1 & 47.8 \\
      & tags & 27.5 & 54.6 & \phantom{0}4.3 \\
      & + silence & 26.8 & 52.0 & \phantom{0}3.7 \\
    \midrule
    Qwen3.5-9B & -- & 54.7 & 71.8 & 52.3 \\
      & tags & 54.3 & 65.9 & 13.2 \\
      & + silence & 50.9 & 62.2 & \phantom{0}9.3 \\
    \bottomrule
  \end{tabular}}

  \caption{\textbf{Where is visual memory retained? } We perform probing experiments at inference comparing (a) normal execution, (b) a setting where tokens are
  prevented from reading the frame tags  of past frames (image delimiters and timestamp) and (c) additionally masking the silence/speak token of past frames.  All other text tokens (assistant's answer, user question) stay visible.
  The protocol is as described in \hcref{sec:evalsetup}, without ProactiveVideoQA and Video-MME Long, which were not run in this ablation setting.}
    \label{tab:gist}
    \vspace{-0.35cm}
\end{table}

\myparagraph{Memory retention in \paper.}
\label{appl:gist}
 In  our sVLMs, past image tokens are not kept in the text sequence; instead information about past frames persists only in the text tokens that cross-attended to them, or in the GDN layers in Qwen3.5.
To test where past frames are stored, we mask the frame tags
(image delimiters and timestamps, and silence tokens in a second setting) of all past frames at inference. Other text tokens stay visible in both settings.
In \hCref{app:gist_examples}, we verify that this masking experiment does not produce malformed outputs: Answers keep their expected format and proactive alerts still name the requested event, but grounding answers move toward the start of the video and some alerts are simply not given. This points to lost memory of past frames rather than to a out-of-distribution failure.

\hCref{tab:gist} shows that masking the frame tags lowers every score, and temporal grounding the most, as expected from removing timestamps.
For proactive tasks, the drop comes almost entirely from missed events rather than bad timing. Masking the silence/speak tokens as well makes the model speak much less often, increasing this behavior.
In \hCref{app:gist_knockout}, we show that keeping only the last few frames readable recovers most of the proactive score, whereas grounding needs the timestamps of distant frames.
For video understanding, the effect is smaller than for temporal grounding. A possible reason is that such benchmarks can often be answered well above chance from the question text alone, and nearly as well from one or a few frames as from the full video~\cite{cores2024lost,song2026videoindex,neptune}.
For Qwen3.5, the proactive score is stable when masking frame tags (54.7 vs.\ 54.3), and video understanding is less impacted than for other models, which could be due to memory being additionally carried through the GDN states.
Lastly, an attention analysis corroborates the masking experiment: when asked about a past scene, the model attends most to the frame tags of the scene in question (\hCref{app:attention}).
In short, our experiments show that \paper models are able to store visual information effectively by relying on structural text tokens.

\section{Conclusions}
Despite constant improvements of Vision-Language models, streaming video understanding poses unique challenges in terms of visual understanding, memory-compute costs and proactive behavior.
\paper addresses all three:
it consists of the data pipelines \imgdata and \viddata, a unified training recipe and evaluation protocol, and relies on cross-attention models to preserve memory efficiency.
Across backbones from 0.8B to 9B parameters, our models exhibit strong performance, especially on proactive responding and temporal grounding; for video understanding tasks, they are competitive at their respective model size.

\paragraph{Acknowledgements.}
This project is funded by Iliad Group, CMA CGM Group and Schmidt Sciences.

{
    \small
    \bibliographystyle{ieeenat_fullname}
    \bibliography{main}
}

\clearpage
\appendix
\setcounter{page}{1}
\maketitlesupplementary
\newcommand{\suppentry}[2]{%
  \par\smallskip\noindent\hyperref[#1]{\textbf{\ref*{#1}\quad\nameref*{#1}}}\dotfill\pageref{#1}\par
  \nopagebreak\noindent\hangindent=1.2em\hangafter=0\relax{\small #2\par}}

\noindent\textbf{Contents.}
\suppentry{app:quali}{Four excerpts of live sessions in which a user walks in a street with a phone camera streamed to \paper: alerts on request after a long silence, answers about past frames and their times, and reading of signs, including a false alert. Supports the discussion of real deployment in \hCref{sec:experiments}.}
\suppentry{app:eval}{The protocol of every benchmark (\ref{sec:suppl_eval_common}); what we run for each baseline (\ref{sec:suppl_eval_baselines}); how replies are scored on the proactive benchmarks and how the published numbers of the baselines relate to ours (\ref{sec:suppl_eval_proactive}); the retrospective benchmarks (\ref{sec:suppl_eval_retro}). Supports \hCref{sec:evalprotocol} and \hCref{tab:mainresults}.}
\suppentry{app:datasets}{Statistics of both datasets and their composition by request type; sources, construction and examples of \imgdata (\ref{app:sfv}) and \viddata (\ref{app:alanis}). Supports \hCref{sec:data}.}
\suppentry{app:casa}{How each backbone family is converted to cross-attention, and a comparison with token insertion (\ref{app:insertion}). Supports \hCref{sec:model}.}
\suppentry{app:training}{Trained parameters, schedule, compute and data mixture of each training phase; removal of evaluation videos from the training data. Supports \hCref{sec:pipeline}.}
\suppentry{app:results}{Per-split scores behind the averaged columns of \hCref{tab:mainresults}; scores of all models on the six image understanding benchmarks.}
\suppentry{app:efficiency}{How the accuracy and the GPU memory of \hCref{fig:river_memory} are measured.}
\suppentry{app:ablationsfull}{Variants of the speak and silence loss in Phase 1 and in Phase 2 (\ref{app:silence}; \hCref{sec:model}). Phase 1 with more backbones, at matched compute and at different lengths, and the Phase 1 data ablation per benchmark with a second seed (\ref{app:miratrain}; \hCref{tab:phase1benefits}). Robustness to the wording of requests (\ref{app:wording}; \hCref{sec:sfv}). Where the memory of past frames is kept (\ref{app:memory}; \hCref{appl:gist}): how far back the masking reaches and which tokens it hides, what masking changes in the outputs, and the attention to the frame tags when the model answers about a past scene.}
\medskip

\section{Qualitative examples}
\label{app:quali}
\begin{figure*}[!h]
\centering
  \vspace{1.3cm}
\includegraphics[width=\textwidth]{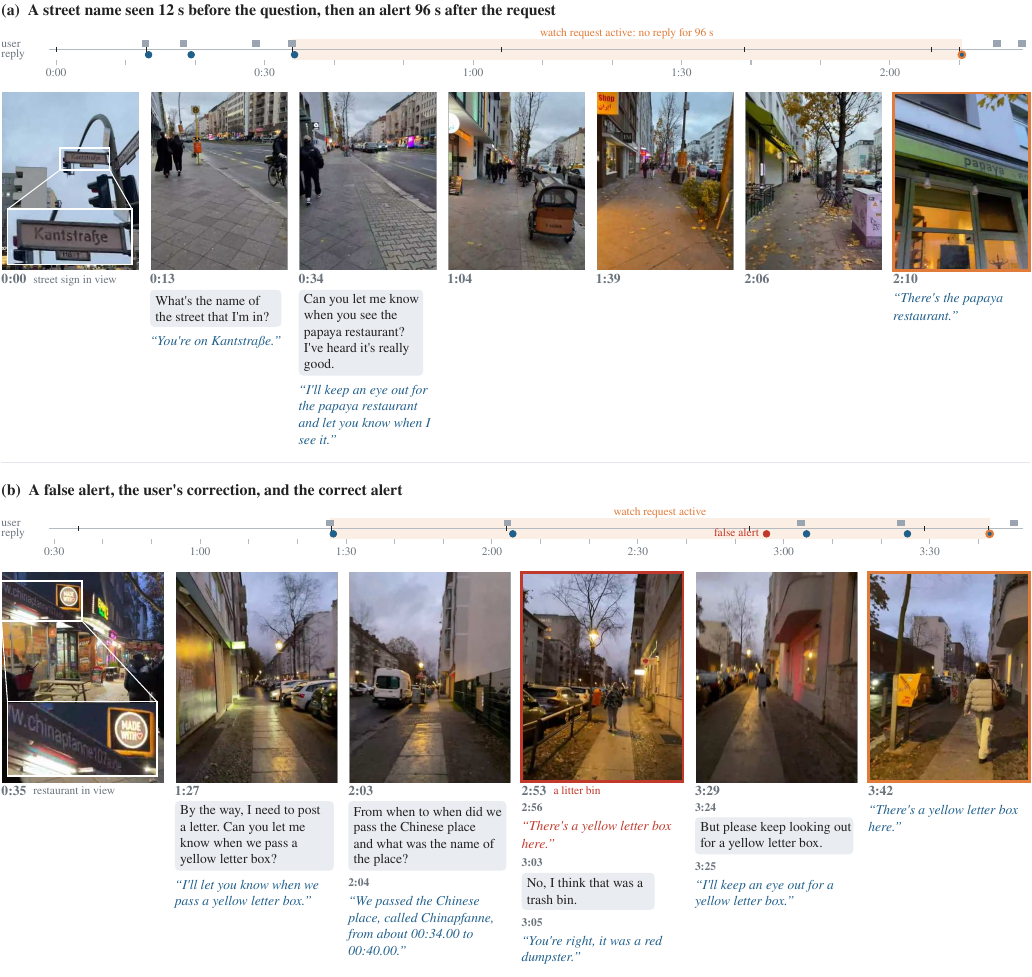}
  \vspace{1.3cm}
\caption{\textbf{Alerts during a walk.}
(a) A street name seen 12\,s before the question, then an alert 96\,s after the request.
(b) A false alert, the user's correction, and the correct alert.
Top of each panel: timeline of the excerpt with the user's turns (grey squares) and the model's replies (blue dots; red for a false alert); the orange band runs from the request to be alerted to the correct alert.
Below: frames with their stream time, with the user turn (grey box) and the reply (blue italics) at that time.
Orange frame border: correct alert; red: false alert.
The insets enlarge the street sign in (a) and the name on the awning of the restaurant in (b).}
\label{fig:quali_alerts}
\end{figure*}

\begin{figure*}[!h]
\centering
  \vspace{1.9cm}
\includegraphics[width=\textwidth]{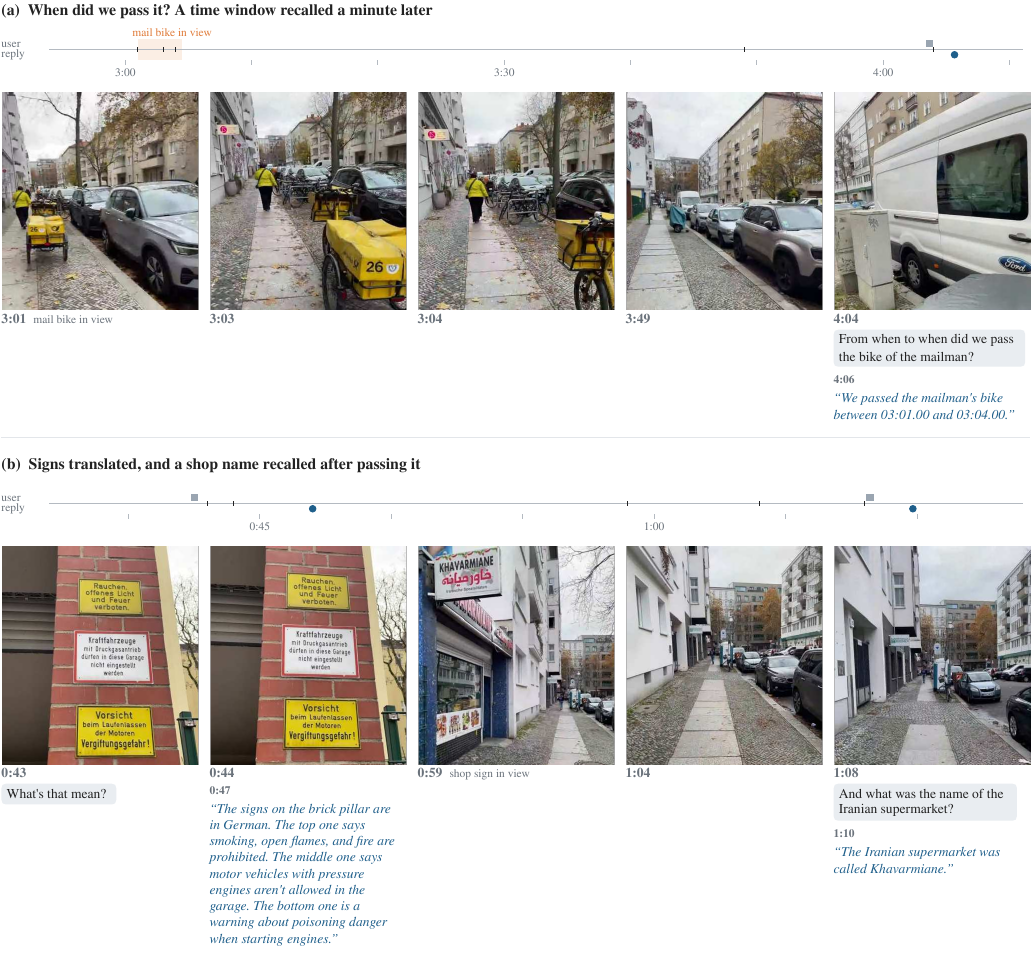}
  \vspace{1.9cm}
\caption{\textbf{Answers about past and present frames.}
(a) When did we pass it? A time window recalled a minute later.
(b) Signs translated, and a shop name recalled after passing it.
Layout as in \hCref{fig:quali_alerts}; the orange band in (a) marks the time during which the bike is in view.}
\label{fig:quali_memory}
\end{figure*}

The examples in this section come from live sessions with our \paper model based on Qwen3.5-9B.
A user walks in a city street holding a phone, whose camera is streamed to the model at 1\,FPS, and the model decides by itself when to speak.
For convenient phone use, we added speech-to-text and text-to-speech modules to transcribe the user's spoken questions and instructions and to read the replies out.
\hCref{fig:quali_alerts} and \hCref{fig:quali_memory} show four excerpts from these sessions, and the supplementary material contains the corresponding videos along with further recordings.
The paragraphs below describe two of the behaviors that the figures illustrate.

\myparagraph{Alerts.}
In \hCref{fig:quali_alerts}(a), a street sign is in view in the first second; at 0:13, with the sign out of view, the user asks for the street name, and the model replies ``You're on Kantstra\ss{}e.''
At 0:34 the user asks to be told when the papaya restaurant appears; the model confirms, stays silent for 96\,s, and alerts at 2:10, about 1 to 2\,s after the name on the awning becomes readable.
This is the task of the proactive benchmarks of    \hCref{tab:mainresults}, with a spoken, free-form request (\hCref{app:wording}).
In \hCref{fig:quali_alerts}(b), the user asks at 1:27 to be told when they pass a yellow letter box.
At 2:03, asked when they passed the Chinese restaurant and what it was called, the model replies that it is called ``Chinapfanne'' and gives the window ``from about 00:34.00 to 00:40.00'', which matches the frames.
At 2:56 the model announces a yellow letter box just after passing an orange litter bin.
After the user's correction, it alerts again at 3:42, 1 to 2\,s after the letter box is clearly in view.

\myparagraph{Memory and reading.}
In \hCref{fig:quali_memory}(a), a mail carrier's cargo bike is in view from 3:01 to 3:04.
A minute later, the user asks from when to when they passed it, and the model replies ``between 03:01.00 and 03:04.00'', which matches the frames within about a second (memory of past frames: \hCref{app:memory}).
In \hCref{fig:quali_memory}(b), the user asks only ``What's that mean?'' in front of three German warning signs, and the model translates them.
Asked at 1:08 for the name of the Iranian supermarket whose sign was in view at 0:59, it replies ``Khavarmiane'', the name on the sign.

\section{Evaluation protocol and baselines}
\label{sec:suppl_eval}\label{app:eval}
This section gives the protocol of every benchmark (\hCref{sec:suppl_eval_common}), how we run each baseline (\hCref{sec:suppl_eval_baselines}), the scoring of the proactive benchmarks and the published numbers of the baselines (\hCref{sec:suppl_eval_proactive}), and the scoring of the retrospective benchmarks (\hCref{sec:suppl_eval_retro}).
All numbers in the main paper use the protocol of \hCref{sec:suppl_eval_common}; numbers obtained under other settings are given here for comparison.

\subsection{Protocol}
\label{sec:suppl_eval_common}

A benchmark score depends on the evaluation setting as much as on the model being evaluated. In \hCref{tab:suppl_eval_repro} for instance, changing the evaluation  setting can move the score of one model by up to 37 points.
The usual settings of streaming benchmarks differ in four ways, captured by the columns of the table: the \emph{prompt} (one written for the benchmark, or a request repeated during the stream), the \emph{inputs} (frame rate, resolution, how much of the video the model sees), the \emph{scoring} (window around the event, time given to a reply, judge) and the \emph{mode} (the harness asks the model every second, or the model replies by itself).
In our main experiments, we fix one setting for all models and all benchmarks, and only what belongs to a model, its system prompt and its memory policy, differs between models, so that a difference between two models comes from the models themselves and not the evaluation setting, and that the scores of one model on two different benchmarks measure the same execution mode.
In our evaluation protocol (\hCref{sec:evalprotocol}), all videos are streamed at 1\,FPS with a budget of $448^2$ pixels per frame, from their first frame to the last, without a frame limit, audio or subtitles, except ProactiveVideoQA TV, whose subtitles arrive as user turns. At second $t$, every model sees the frame on screen at $t$.
Each model runs as one checkpoint with one system prompt, greedy decoding and one inference mode on all benchmarks.
We use a default system prompt for our models, and each baseline uses the streaming prompt of its authors.
The memory policy of a model, such as a sliding window over past frames, is part of the model and is kept as released.
A reply is stamped with the time of the last frame the model has seen at that point, in whole seconds for every model, the earliest time at which a user could see it.
We call this time the \emph{reply time}.
Questions on which a model runs out of GPU memory count as wrong; this concerns MMDuet2 on 21 of the 2{,}495 StreamingBench real-time questions.
The efficiency analysis is the exception (\hCref{app:efficiency}).

Below, we describe the three types of video benchmarks (and standard image benchmarks) we evaluate on and how our evaluation protocol differs from other setups.

\textit{The proactive benchmarks} are StreamingBench proactive, RIVER-Pro-Instant, OmniMMI PA and ProactiveVideoQA.
Their usual settings use windows that credit early replies, $\pm2$\,s on StreamingBench and up to $\pm15$\,s on RIVER Medium; prompts, frame rates, stopping rules and judges are often chosen differently per model.
We run them in \emph{closed loop}, as a live session would run: user turns arrive at their annotated times, with the clock starting at the start of the clip, the model decides after every frame whether to reply, and every assistant turn is generated by the model and stays in its context.
A reply counts only in a short window at the event (\hCref{sec:suppl_eval_proactive}); on ProactiveVideoQA we use Qwen3-32B to score the replies of all models.

\textit{Retrospective video understanding} uses six video QA benchmarks and the real-time and sequential splits of StreamingBench.
These benchmarks are usually run offline: frames are sampled uniformly from the whole video and given together with the question, often to a dedicated checkpoint or mode.
We instead simulate a realistic streaming setting: the input is exactly what a streaming model would see if it had stayed silent for the whole clip and the user asked a question at the very end: \ie we force silence on all frames except for the last one (\hCref{sec:suppl_eval_retro}).

\textit{Temporal grounding} on the TimeLens versions of Charades-STA, ActivityNet Captions and QVHighlights is also usually run offline on the whole clip.
We run it as video understanding, with the TimeLens question wording, and report R@0.5, the fraction of answers whose time span overlaps the ground truth with an IoU of at least 0.5.

\textit{The six image understanding benchmarks} usually give one image together with the question.
We pose this as a stream of one frame and ask the question on this frame (\hcref{tab:image_t0}).
RIVER Live-Perception and Retro-Memory, used in the efficiency analysis, already ask their questions during the stream, so we keep their setting (\hyperref[app:efficiency]{App. \ref{app:efficiency}}).

\newcommand{\xmark}{\textcolor[rgb]{.75,0,0}{$\times$}}
\begin{table}[t]
\centering
\footnotesize
\setlength{\tabcolsep}{6pt}
\begin{tabular}{@{}lccc|cccc@{}}
\toprule
&&&&\multicolumn{4}{c}{\textbf{consistent with Unified}}\\
Model & \rotatebox{90}{Published} & \rotatebox{90}{Reproduced} & \rotatebox{90}{Unified} & \rotatebox{90}{Prompt} & \rotatebox{90}{Inputs} & \rotatebox{90}{Scoring} & \rotatebox{90}{Mode} \\
\midrule
\multicolumn{8}{@{}l}{\emph{StreamingBench proactive}} \\
AURA & 53.2 & 54.0 & 17.2 &  &  & \xmark & \xmark \\
MOSS-VL & 60.0 & 53.6 & 19.2 &  & \xmark & \xmark &  \\
\midrule
\multicolumn{8}{@{}l}{\emph{OmniMMI PA}} \\
MOSS-VL & 66.0 & 65.5 & 55.0 &  &  & \xmark &  \\
OneStreamer & 50.0 & 49.5 & 34.5 & \xmark & \xmark & \xmark &  \\
AURA & 37.5 & 39.5 & 37.0 & \xmark & \xmark &  &  \\
\midrule
\multicolumn{8}{@{}l}{\emph{ProactiveVideoQA}} \\
OneStreamer EGO & 53.4 & 53.7 & 53.3 &  & \xmark &  &  \\
OneStreamer VAD & 42.8 & 34.3 & 32.5 &  & \xmark &  &  \\
MMDuet2 WEB & 53.3 & 50.8 & 58.2 &  & \xmark & \xmark &  \\
\bottomrule
\end{tabular}%

\caption{\textbf{Published and reproduced numbers of the baselines on the proactive benchmarks.} Reproduced: our closest reproduction of the published number under the authors' setting (\hyperref[sec:suppl_eval_proactive]{App.~\ref{sec:suppl_eval_proactive}}). Unified: our protocol (\hCref{tab:mainresults}). A cross \xmark\ marks what the authors' setting changes relative to our protocol.
Prompt: a prompt written for the benchmark, or the request given again during the stream.
Inputs: frame rate, resolution, or which part of the video the model sees.
Scoring: window, tolerance, reply time, or which replies count.
Mode: polling, where the harness asks the model every second whether to reply, instead of the model's own replies.
ProactiveVideoQA: our judge (Qwen3-32B) in both versions.}
\vspace{-0.25cm}
\label{tab:suppl_eval_repro}
\end{table}

\subsection{Baselines}
\label{sec:suppl_eval_baselines}

In all our tables, each baseline runs with its released checkpoint and inference code,  under  one configuration for all benchmarks.
The FPS, the times of the user turns and the reply time follow \hCref{sec:suppl_eval_common}. All other details are kept as in the official release.
All  baselines process the stream frame by frame: after each new frame, the model outputs a silence signal or a reply, and its replies stay in its context.

\myparagraph{MOSS-VL (11B).}
We run the MOSS-VL-Realtime checkpoint in its released realtime loop, with the system prompt of the realtime generation function in its released code.
The model keeps all past frames in KV cache by design.

\myparagraph{AURA (8B).}
We run the released checkpoint with AURA's streaming prompt, in rounds of 1\,s, each of which gives the frame of one second as a user turn.
AURA's released context manager, which decides which past rounds stay in the context, lets the history grow to 96 rounds and then prunes it to the last 30.
On RIVER and OmniMMI PA, each request is followed by the fixed reply ``OK, I will let you know then.'', as in AURA's released OmniMMI code. This reply does not change the comparison: without it, AURA acknowledges the request itself and scores 36.5 on OmniMMI PA (37.0 with the fixed reply), 54.2 on RIVER Short (54.1) and 17.4 on RIVER Medium (17.0).

\myparagraph{MMDuet2 (3B).}
We run the RL release of MMDuet2 in its released streaming loop, with the system prompt of its released evaluation code.
After each frame, the model outputs  either a reply or the text ``NO REPLY''.
Its checkpoint declares a maximum sequence length of 128k tokens, which a stream reaches after about 8.5\,min of video, causing severe performance degradations for longer videos.

\myparagraph{OneStreamer (4B).}
We run OneStreamer-4B in its released proactive session, with the generic prompt of the released inference code.
The session works in \emph{rounds}: each round gives the model one frame, and the model answers with a silence tag or a reply.
The model keeps a window of 32 frames.
StreamingBench proactive and RIVER give the request during the stream, which the released session does not support: it accepts a request only at $t{=}0$.
In our runs, a request given during the stream stays in the context.
The ``\emph{+ captions}'' rows, \eg in \hCref{tab:mainresults}, use the released caption-memory mode with the same prompt.
In this mode, the model first writes captions over the whole video, from frames at 4\,FPS and about $317^2$ pixels, and then answers from these captions and the 16 most recent frames.

\subsection{Proactive benchmarks scoring}
\label{sec:suppl_eval_proactive}

In all proactive benchmarks, the score is decided by time of the model's first reply. We count a reply as correct only if it falls  in a small window around the ground-truth event.
Under the authors' settings, we reproduce five of the eight published numbers of the baselines within 2 points, four of them within one point (see \hCref{tab:suppl_eval_repro}).

\begin{figure}[t]
\centering
\includegraphics[width=\columnwidth]{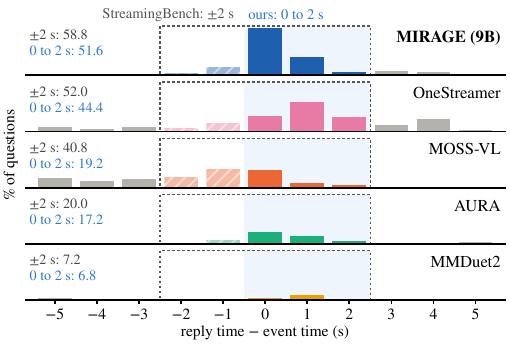}
\caption{\textbf{On StreamingBench proactive, \paper is first under our window and under StreamingBench's tolerance.} Closed loop, 250 questions. Each bar is the share of questions whose first reply matching the requested output comes at this time relative to the event. Blue band: our window, 0 to 2\,s after the event. Dashed box: StreamingBench's tolerance of $\pm2$\,s. Solid bars count under both, hatched bars only under StreamingBench's tolerance, and gray bars under neither; the numbers on the left are the two scores of each model. Replies more than 5\,s from the event and questions without a matching reply are not shown.}
\label{fig:sb_windows}
\vspace{-0.25cm}
\end{figure}

\myparagraph{StreamingBench proactive.}
Each of the 250 questions asks the model to output a given text when an event occurs.
The prediction is the first reply whose text equals the requested output, after quotes and punctuation are removed.
The prediction counts if it comes 0 to 2\,s after the annotated event time (our window), whereas StreamingBench's tolerance of $\pm2$\,s also counts a reply up to 2\,s before the event.
Since the reply time is the time of the last frame seen, a reply before the event is made before the model has seen the event.
At 2\,s, \paper (Qwen3.5-9B) is first under both windows (51.6 and 58.8, against 44.4 and 52.0 for OneStreamer; \hCref{fig:sb_windows}).
Only the first matching reply is scored; if all matching replies in the window were counted, OneStreamer would score 49.2 instead of 44.4.
If the requested output only has to appear as a whole word in the reply, MMDuet2 scores 22.8 instead of 6.8, which is still below \paper (51.6).

\begin{figure}[t]
\centering
\includegraphics[width=\columnwidth]{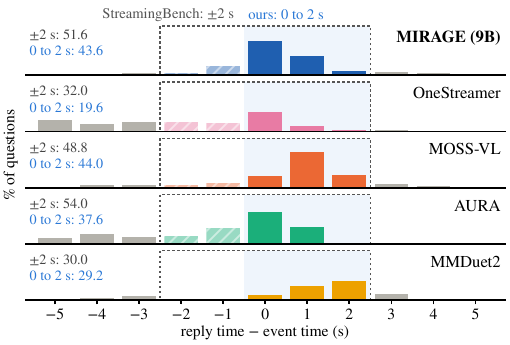}
\caption{\textbf{StreamingBench proactive results under the non-streaming polling mode.} With polling, the model does not decide by itself when to reply: every second from the question until 4\,s after the event, it is asked whether it is time to output the requested text, and its first ``yes'' is the reply. Our tables do not use this setting as it is meant for non-streaming models.  MOSS-VL, AURA and MMDuet2 run in StreamingBench's released harness, where MMDuet2's answer is read from its own speak/silence decision; \paper and OneStreamer receive the same questions through their own inference code.}
\label{fig:sb_harness}
\vspace{-0.25cm}
\end{figure}

StreamingBench also provides  a  \emph{polling} mode, a fallback for non-streaming models that ``lack the ability to autonomously provide output without prompts''~\cite{lin2024streamingbench}: every second from the question until 4\,s after the event, it asks ``Is it the right time to output \ldots? You can only answer yes or no'', and the first ``yes'' is the prediction.
For the streaming models it evaluated, StreamingBench ran their own streaming inference and used polling only where that was too slow~\cite[App.~C.1]{lin2024streamingbench}.
Our tables therefore do not use polling; \hCref{fig:sb_harness} shows the results under it.

\textit{AURA.} In our protocol, AURA scores 17.2.
Its published 53.2 can be reproduced with the polling mode of StreamingBench's official harness, scored with the $\pm2$\,s tolerance~\cite[Tab.~1]{lu2026aura}, although this mode is meant for non-streaming models.
In this setting, we obtain 54.0.
Polling asks a new question every second, so the model only has to answer yes or no; in our protocol, the model must itself decide to reply with the requested text.

\textit{MOSS-VL.} In our protocol, MOSS-VL scores 19.2.
For its published 60.0, the inference code is released but the evaluation code is not.
To reproduce the published number, we run the released inference code on a stream that starts at the question and stops 4\,s after the event, with the question given at the start of the stream.
The first reply is scored with the $\pm2$\,s tolerance.
In this setting, we obtain 53.6, below the published 60.0.
Two differences from our protocol cause most of the gap from 53.6 to 19.2.
First, our window counts a reply only 0 to 2\,s after the event, whereas StreamingBench's tolerance of $\pm2$\,s also counts a reply up to 2\,s before it.
Our window lowers the score by 19 to 22 points in each setting we ran, for example from 40.8 to 19.2 in our protocol (\hCref{fig:sb_windows}).
Second, our protocol streams the clip that StreamingBench annotates from its start, and gives the question at its annotated time.
In this setting, the score under the $\pm2$\,s tolerance falls from 53.2 to 36.0.

\begin{figure}[t]
\centering
\includegraphics[width=\columnwidth]{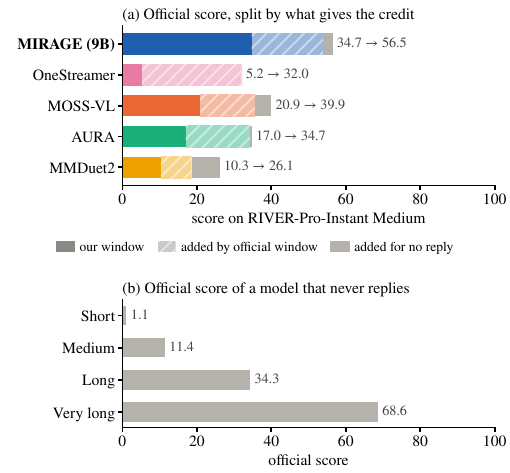}
\caption{\textbf{The official RIVER scorer credits early replies and no reply.} (a)~RIVER-Pro-Instant Medium (330 questions): the official score of each model, split into the credit of our window (full credit within $\pm2$\,s of the event, zero at $+4$\,s), the credit that the official 30\,s window adds (full credit within $\pm15$\,s, including replies up to 15\,s early), and the credit added for questions without a reply, which the official scorer counts as a reply at the end of the video. The numbers give our score and the official score. (b)~Official score of a model that never replies, per length bucket ($w$ = 15, 30, 300 and 1{,}800\,s), computed from the annotations.}
\label{fig:river_official}
\end{figure}

\myparagraph{RIVER-Pro-Instant.}
\label{app:river}
On the Short and Medium buckets (309 and 330 questions), the user asks to be told when an event happens (``Let me know as soon as \emph{different cards are on display on a shelf} occurs''), and only the time of the first reply after the request is scored.
The official scorer gives full credit within $\pm w/2$ of the event and decreases linearly to zero at $+w$, where $w$ grows with the video length: 15\,s on Short, 30\,s on Medium, 300\,s on Long and 1{,}800\,s on Very long.
A model that never replies is scored as if it replied at the end of the video.
Such a model scores 34.3 on Long and 68.6 on Very long (\hCref{fig:river_official}b).
We use one window for all lengths: full credit within $\pm2$\,s of the event, a linear decrease to zero at $+4$\,s, and no credit for a reply more than 2\,s early or for no reply.
Replies in the first 2\,s after the request are not scored, since several models first acknowledge it with a short confirmation such as ``OK, I will let you know then.''
This rule changes only the score of MOSS-VL, from 31.8 to 42.8 on Short and from 15.6 to 20.9 on Medium.

\hCref{tab:suppl_eval_river} scores the same replies with our window and with the official scorer; \paper is first on both buckets under both scores.
OneStreamer changes most between the two scores; its first alert comes a median of 3\,s before the event on Short and 24.3\,s before it on Medium.

\begin{table}[t]
\centering
\footnotesize
\setlength{\tabcolsep}{6pt}
\begin{tabular}{@{}lcccc@{}}
\toprule
& \multicolumn{2}{c}{Short} & \multicolumn{2}{c}{Medium} \\
\cmidrule(lr){2-3}\cmidrule(l){4-5}
Model & unified & official & unified & official \\
\midrule
MOSS-VL-RT {\scriptsize\textcolor{gray}{11B}} & 42.8 & 54.2 & 20.9 & 39.9 \\
AURA {\scriptsize\textcolor{gray}{8B}} & 54.1 & 69.9 & 17.0 & 34.7 \\
MMDuet2 {\scriptsize\textcolor{gray}{3B}} & 25.9 & 36.9 & 10.3 & 26.1 \\
OneStreamer {\scriptsize\textcolor{gray}{4B}} & 18.4 & 64.6 & \phantom{0}5.2 & 32.0 \\
\midrule
\multicolumn{5}{@{}l}{\textbf{\paper (ours)}} \\
\;\;Qwen3.5-9B & \textbf{58.4} & \textbf{76.1} & \textbf{34.7} & \textbf{56.5} \\
\bottomrule
\end{tabular}%

\caption{\textbf{RIVER-Pro-Instant under our window and under the official scorer.} Same replies, two scores (windows in the text). Unified: our window; the mean of the two buckets is the RIVER column of \hCref{tab:mainresults}. Official: $w{=}15$\,s (Short) and 30\,s (Medium).}
\label{tab:suppl_eval_river}
\vspace{-0.25cm}
\end{table}

\myparagraph{OmniMMI PA.}
Each of the 200 samples contains an instruction given at the start of a 150-s clip, such as ``Signal me when the video shows the woman in a black coat grooming a horse.''.
We use the official scorer unchanged: the first reply counts if its reply time falls within the annotated time span of the event, which lasts 21\,s on average.

\textit{MOSS-VL.} In our protocol, MOSS-VL scores 55.0.
No evaluation code is released for its published 66.0.
With the system prompt given in the MOSS-VL report, we obtain 56.5 and do not reproduce the published 66.0.
Only when we count a first alert up to 3\,s before or after the event span, which the official scorer does not, do we obtain 65.5.

\textit{OneStreamer.} In our protocol, OneStreamer scores 34.5.
The authors' released code for this benchmark makes three changes, which we add one at a time.
With its prompt written for this task, OneStreamer scores 46.5; with its limit of 100{,}352 pixels per frame, half of our budget, in addition, 44.0.
The third change concerns the time recorded for a reply.
OneStreamer replies right after it sees a frame.
When it replies after the frame taken at 9\,s, our protocol records the reply at 9\,s, and the authors' code records it at 10\,s, one second later.
An alert that our protocol records one second before the event therefore falls inside the event in the authors' code, and the scorer counts it.
This applies to 11 of the 200 questions: 88 first alerts fall inside the event under our reply time and 99 under the authors', and OneStreamer scores 49.5, close to the published 50.0.
The prompt describes the task to the model: ``This is a one-shot proactive alerting task. The first alert is final and cannot be withdrawn, so prioritize precision over an early but uncertain alert.''
With this prompt, OneStreamer also scores 46.0 instead of 44.4 on StreamingBench proactive and 53.3 / 28.7 instead of 18.4 / 5.2 on RIVER-Pro-Instant Short / Medium.
An assistant should not know which benchmark it is in, so our protocol uses one prompt per model on all benchmarks.

\textit{AURA.} In our protocol, AURA scores 37.0, with the request given once at the start of its session (\hCref{sec:suppl_eval_baselines}).
Its published 37.5~\cite[Tab.~3]{lu2026aura} comes from AURA's released OmniMMI code, which runs no session.
For each second $t$, starting at 1\,s, this code builds a new input from the system prompt, the request, the fixed reply and the one-second clips of the last 30\,s of video up to $t$.
The code writes a silent reply after each clip but the last, and the model generates one output for the last clip.
The first $t$ at which this output is not silence is the alert, so the model receives the request again every second, right before the only 30\,s of video it sees.
The loop ends at the end of the event span, which does not change the score: an alert after the span and no alert both count as wrong.
With our inference code, this setting gives the model the same turns up to the first alert, the only one scored, with our frames in place of the clips; AURA then scores 39.5, above the published 37.5.

\myparagraph{ProactiveVideoQA.}
\label{app:pvqa}
Each question expects one or more replies during the video, and each expected reply has a \emph{gold reply window}, the time span in which it is due.
The PAUC metric judges the replies inside each gold reply window and integrates the judged score over the window, so a correct reply early in the window scores more than a late one; a window without a reply keeps the starting score of 0.25, a wrong reply scores below it, and replies outside every window are not judged.
We use the benchmark's scoring code and judge every reply with a locally served Qwen3-32B.
The score depends on the judge: with the same judge model served through an external API at temperature 0, OneStreamer scores 2.6 points lower on TV and 4.6 points lower on VAD.
Published numbers use other judges (GPT-4.1 in MMDuet2's released pipeline, Qwen3-235B by default in OneStreamer's), so a difference of a few points to them can come from the judge alone.

\textit{OneStreamer.} In our protocol, OneStreamer scores 53.3 on EGO and 32.5 on VAD.
The authors' released recipe for this benchmark uses different inputs:
It streams at 2\,FPS with at most 100{,}352 pixels per frame and keeps the last 64 rounds of the conversation: this is twice the frames of our protocol at half the pixels, over the same 32\,s window.
It also stops the stream at the end of the last gold reply window, which does not change the score: PAUC judges no reply after that window, and later frames cannot change earlier replies.
With this recipe and our judge, we obtain 53.7 on EGO, close to the published 53.4, and 34.3 on VAD, which does not reproduce the published 42.8.

\textit{MMDuet2.} In our protocol, MMDuet2 scores 58.2 on WEB, above its published 53.3~\cite[Tab.~2]{wang2026mmduet2}.
The published number comes from the authors' released evaluation pipeline.
On WEB, it gives the question as the first user turn and then one frame per second of video, each as a user turn, until the end of the video; after each frame, the model replies or outputs ``NO REPLY'', as in our protocol.
The pipeline differs in its inputs, frames of $640{\times}360$ pixels that the authors extracted in advance, and in its scoring code and judge, GPT-4.1.
Running this pipeline with our judge, we obtain 50.8, below the published 53.3.

\subsection{Video understanding and temporal grounding}
\label{sec:suppl_eval_retro}

Video understanding and temporal grounding questions are asked on the last frame of the stream, after silent assistant turns on all earlier frames, and the model answers once.

\myparagraph{Published numbers.}
Published video understanding numbers of the baselines come from offline evaluation, in part with a different checkpoint.
For MOSS-VL, the published 68.1 on Video-MME belongs to the MOSS-VL-Instruct checkpoint; running this checkpoint offline with the released code, we obtain 68.3.
In the same offline setting, the MOSS-VL-Realtime checkpoint scores 65.4, and in our streaming protocol it scores 62.1 (\hCref{tab:mainresults}).
For AURA, the release contains evaluation code for the streaming benchmarks only; AURA scores 56.4 in our protocol against 65.1 published offline~\cite{lu2026aura}.
The baselines report no temporal grounding numbers on these benchmarks.

\myparagraph{Video understanding.}
We use NExT-QA MC test (8{,}564 questions), PerceptionTest MC val (19{,}140), MVBench (4{,}000), Video-MME without subtitles (900 per length bucket), LongVideoBench val (all 1{,}337) and MLVU dev.
On MLVU, we leave out the 43 of 2{,}174 questions whose videos last 1 to 9\,h.
Two of the four baselines cannot stream most of these videos on one GPU: MOSS-VL runs out of memory from about 68\,min of video and MMDuet2 from about 106\,min (\hCref{app:efficiency}), and 42 of the 43 questions come after more than 68\,min.
The whole video is streamed.
Answers are read with the parser of each benchmark as implemented in lmms-eval; on PerceptionTest, we take the first standalone option letter.
An unreadable answer counts as wrong, except on NExT-QA and LongVideoBench, where the official parser draws a random option and we credit the chance value instead.
StreamingBench real-time asks 2{,}495 four-option questions on 2{,}248 videos, each at its own time, and the stream ends at this time.
StreamingBench sequential QA asks five questions at different times of the same video in each of its 50 sessions, and later questions may refer to earlier ones.
Each question comes with the earlier questions and their correct answers in the context, so a wrong answer does not carry over.
On both splits, the prediction is the first standalone option letter in the reply, and a reply without a letter counts as wrong.

\myparagraph{Temporal grounding.}
We use the TimeLens re-annotations of Charades-STA, ActivityNet Captions and QVHighlights in TimeLens's question wording, and report R@0.5; a reply without a readable time span counts as wrong.
In their released inference code, MOSS-VL and OneStreamer give the model the time of each frame, while AURA and MMDuet2 do not give it the time in the stream.
The share of replies without a readable span is below 0.1\% for MOSS-VL and OneStreamer, at most 5.5\% for MMDuet2 (on Charades-STA), and 4.6, 20.8 and 4.6\% for AURA on Charades-STA, ActivityNet Captions and QVHighlights.

\myparagraph{Memory of the baselines.}
A question on the last frame can refer to any part of the stream, so this setting measures what a model retains.
By design, AURA keeps at most its last 96\,s, OneStreamer its last 32 frames, and MMDuet2 passes its declared maximum sequence length after about 8.5\,min of video.
In StreamingBench sequential QA, the earlier questions and answers of a session have left OneStreamer's window for 179 of the 200 follow-up questions.
OneStreamer's caption-memory mode does not support follow-up questions in the released code, so the \emph{+ captions} row has no sequential QA number.

\begin{figure*}[!htb]
\centering
\includegraphics[width=0.95\textwidth]{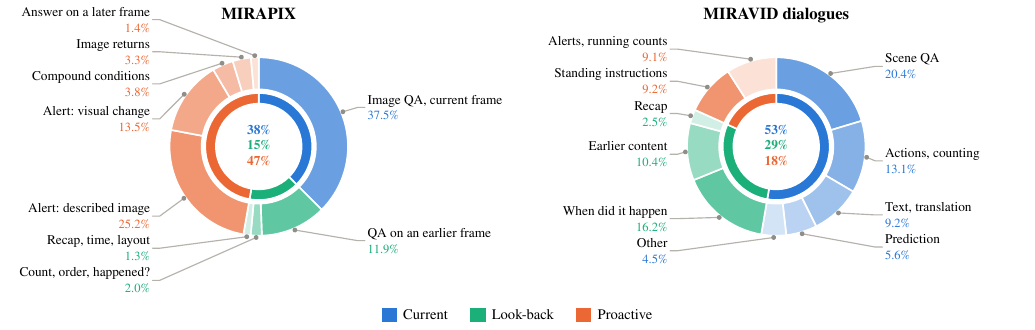}
\caption{\textbf{Composition of \imgdata and of the \viddata dialogues by request type,} as share of the user requests. Inner ring and center: time horizon of the request, which is \emph{current} (about the frame on screen), \emph{look-back} (about earlier frames) or \emph{proactive} (the reply is due on a later frame). Outer ring: task category.
\textbf{\imgdata.} Current: \emph{Image QA}, a question about the frame on screen. Look-back: \emph{QA on an earlier frame}, a question of the source dataset asked after its image; \emph{Count, order, happened?}, how often an image was shown, which of two came first, and whether the stream has shown enough to answer; \emph{Recap, time, layout}, what the last images showed, when or for how long an image was on screen, and what a grid cell or a scanned photograph contained. Proactive: \emph{Alert: described image}, a reply is due when an image that matches a description appears; \emph{Alert: visual change}, when a pan reveals a named object, an image is edited, a moving object reaches a box, or a value in a table meets a condition; \emph{Compound conditions}, a sequence of images, the $N$-th appearance of an image, a grid cell, a transformation or a described region; \emph{Image returns}, when an earlier image appears again; \emph{Answer on a later frame}, a question asked before the frame that answers it.
\textbf{\viddata.} Current: \emph{Scene QA}, what or who is visible; \emph{Actions, counting}; \emph{Text, translation}, reading or translating on-screen text; \emph{Prediction}, what will happen next, answered at once; \emph{Other}, greetings, check-ins and questions whose answer is still changing. Look-back: \emph{When did it happen}, the time or time range of an event; \emph{Earlier content}, other questions about the past, including about things that did not happen; \emph{Recap}. Proactive: \emph{Standing instructions}, instructions that hold for the rest of the video, and changes to them; \emph{Alerts, running counts}, requests to be told when an event happens or to keep a count, and their cancellation.
\imgdata: 2{,}000 generated streams (115{,}871 requests). \viddata: 2{,}929 dialogues (22{,}511 user turns).}
\label{fig:dataset_composition}
\vspace{-0.15cm}
\end{figure*}

\begin{figure*}[t]
\centering
\includegraphics[width=0.93\textwidth]{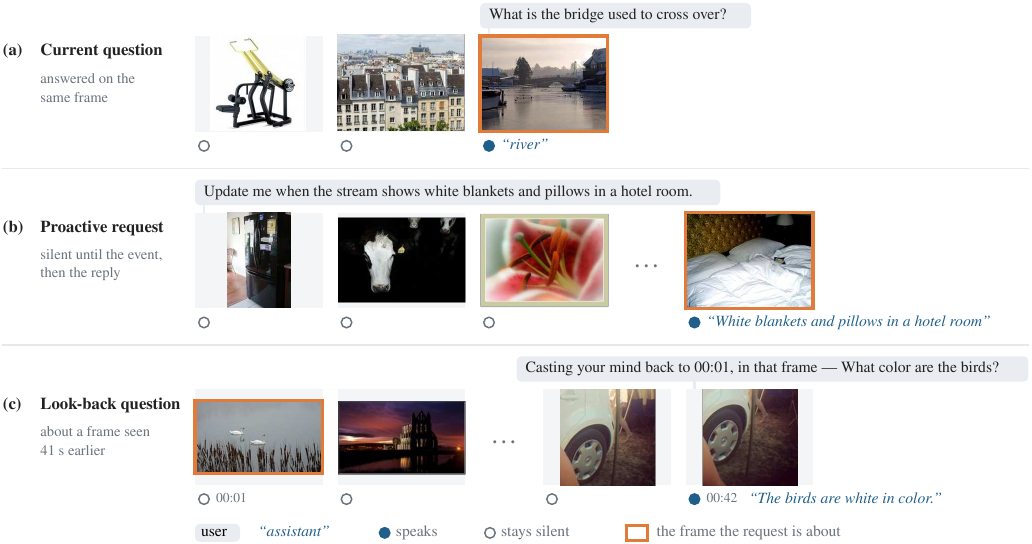}
\caption{\textbf{Three \imgdata training streams}, one per time horizon. Excerpts of streams rebuilt with the
generator and the configuration of our Phase~1 run; text copied from the streams. Each row shows a few frames of one
stream and one request; the other requests in the same stream are not shown.
(a)~A question about the current frame, from a FineVision QA pair, answered on that frame.
(b)~A proactive request built from a caption: the reply, the caption itself, is due 19 frames (9.5\,s) later, on
the frame that matches it; on the frames shown before it the assistant stays silent.
(c)~A look-back question that names an earlier frame by its timestamp, asked 41\,s after that frame.}
\label{fig:suppl_mirapix_examples}
\vspace{-0.25cm}
\end{figure*}

\section{Datasets}
\label{app:datasets}

We train on two datasets.
\imgdata is a generator that builds synthetic image streams from image-text datasets, and it knows the frame on which each reply is due (\hCref{app:sfv}).
\viddata holds narrations and whole-video dialogues that a VLM writes for real videos (\hCref{app:alanis}).
For each dataset, this section gives the sources, the construction of a training stream and examples.
\hCref{tab:data_stats} gives the statistics of both datasets as the Phase 1 training loader sees them.
An \imgdata stream is longer than a \viddata stream (median 268\,s against 30\,s), and 47\% of its requests are proactive, against 18\% of the requests in the \viddata dialogues.
\hCref{fig:dataset_composition} breaks down the requests of both datasets by time horizon and task category.

\begin{table}[t]
\centering
\tablestyle
\footnotesize
\begin{tabular*}{\linewidth}{@{}l@{\extracolsep{\fill}}rrr@{}}
\toprule
 & \imgdata & \multicolumn{2}{c}{\viddata} \\
\cmidrule(l){3-4}
 & & Dialogues & Narration \\
\midrule
Source data & 10.2M items & 176k videos & 174k videos \\
Source video (h) & -- & 2.7k & 2.7k \\
Stream length, median (s) & 268 & 30 & 30 \\
Frames per stream, median & 308 & 63 & 94 \\
User turns per stream, mean & 47 & 7.6 & -- \\
Speak share of decisions (\%) & 26 & 14 & 26 \\
Words per reply, median & 2 & 12 & 14 \\
\midrule
Requests: current (\%) & 37.5 & 52.8 & -- \\
Requests: look-back (\%) & 15.3 & 29.0 & -- \\
Requests: proactive (\%) & 47.2 & 18.2 & -- \\
\midrule
Phase 1: streams seen (unique) & 211k (211k) & 305k (176k) & 110k (110k) \\
Phase 1: passes over source & 2.9 & 1.7 & 0.63 \\
\bottomrule
\end{tabular*}

\caption{\textbf{\imgdata and \viddata statistics} as seen by the Phase 1 training loader (mix 55\,:\,30\,:\,15), measured on 1{,}001 generated \imgdata streams and 1{,}000 packs per \viddata set; request shares on 2{,}000 \imgdata streams (115{,}871 requests) and 2{,}929 \viddata dialogues (22{,}511 user turns). \imgdata is a generator: its source is the pool of annotated items it draws from (dataset rows, not unique images, 140 per stream), and every stream it trains on is new. A request is one user turn in \viddata and one instruction or question in \imgdata, including look-back questions, typed by the horizon that the generator records; \hCref{fig:dataset_composition} breaks requests down by category. The \viddata narrations have no user turns, so they have no request shares.}
\label{tab:data_stats}
\vspace{-0.25cm}
\end{table}

\subsection{\imgdata}
\label{app:sfv}
\myparagraph{Sources.}
\imgdata draws its items from a pool of 10.2M annotated dataset rows.
Most of them come from FineVision~\cite{wiedmann2025finevision}: 6.82M question-answer rows (67\%) and 2.19M rows of its twelve captioning subsets (21\%).
The others are 0.57M COCO captions~\cite{lin2014coco} (6\%), 552k edit pairs from OmniEdit~\cite{wei2024omniedit} (5\%), 106k images with object boxes from OpenImages~\cite{kuznetsova2020openimages} (1\%) and 9.6k images with dense captions from DOCCI~\cite{onoe2024docci} (0.1\%). We also use images with annotated regions from Sherlock~\cite{hesselhwang2022abduction} and object images from PIN~\cite{Dorkenwald_2024_CVPR}.
These counts are dataset rows, not unique images, as several rows can share one image.
From FineVision, we use 141 of the 185 subsets.
We leave out the 16 text-only subsets, which have no image.
We also leave out 10 multi-image subsets whose answers depend on the order of the images, because all images of a row arrive together as one frame.
Finally, we leave out 18 subsets whose answers do not fit a short spoken reply, such as code, LaTeX or bounding-box coordinates.

A stream then draws its items from this pool.
Each item is an OmniEdit pair with probability 0.10, otherwise an OpenImages image with probability 0.15, and otherwise a caption with probability 0.55 or a FineVision question-answer row with probability 0.45.
Measured on 2{,}000 streams, 10\% of the items are edit pairs, 13\% images with object boxes, 42\% captions and 35\% question-answer rows.
DOCCI images are not drawn as items; about one stream in nine shows one of them through a moving crop.

\myparagraph{Building a stream.}
A stream is built from 140 items, drawn anew for every training sample, so no stream is seen twice.
The frames of a stream arrive at a constant interval of 0.5, 1 or 2\,s (drawn uniformly per stream) with at most 315 frames.
Clips turn single images into short videos.
A pan or zoom moves over an image with object boxes until a named object is in view, and half of these moves are cross-fades between two views.
In an edit clip, a camera moves over an image that is replaced by an edited version, such as an OmniEdit edit, or the reverse, and half of these swaps are cross-fades.
Other clips move a cut-out object into a drawn box, or show a DOCCI photograph through a moving crop.
The generator adds transitions of 2 to 6 frames (cross-fade, dip to black, wipe or slide), on at most 15\% of the frames.

Each proactive request fixes the frame on which its reply is due by design (\hCref{fig:suppl_mirapix_examples}).
A current question is asked and answered on the frame that shows its image.
A look-back question is asked at least two frames after the frame that it is about, and it is answered at once.
Half of the streams end with one look-back question after the last frame, and all other look-back questions are asked during the stream.
A proactive request comes before its event: half of these requests are given at the start of the stream, and the other half in a user turn during the stream.
Its reply is due on the first frame that shows the event, for example the frame on which a pan reveals the named object.
In six task families that wait for a visual change, 5 to 30\% of the requests are never fulfilled, \eg the pan never reveals the named object, and the assistant stays silent.
On frames that show an event only in part, the speak-or-silence decision gets no loss.
These are the frames of a pan or zoom that show at least 30\% of the named object before it counts as revealed, the frames on which a moving object is almost inside its box, the blended frames of an edit, and the transition frames that show at least 30\% of the next image.
The decision tokens of these frames stay in the stream as context.

\begin{table}[!tbh]
\centering
\footnotesize
\begin{tabular*}{\linewidth}{@{}l@{\extracolsep{\fill}}l@{}}
\toprule
Request & Reply is due \\
\midrule
\multicolumn{2}{@{}l}{\textbf{From the source annotations}} \\
Question about the current image & at once \\
Look-back question about an earlier image & at once \\
Caption given in advance as a trigger & on the matching frame \\
\midrule
\multicolumn{2}{@{}l}{\textbf{When to speak}} \\
Pan or zoom until a named object is visible & on the reveal frame \\
Edited image replaces its original & on the edit frame \\
Cut-out object moves into a drawn box & on arrival \\
Described image region comes into view & on that frame \\
Image returns, possibly transformed & on each return \\
Image appears for the $N$-th time & on the $N$-th time \\
Named transformation of an earlier image & when it appears \\
Ordered sequence of described images & on the last one \\
Target image in a named cell of a $2{\times}2$ grid & when in that cell \\
Values in a rendered table meet a condition & first frame it holds \\
Next new image after a described one & on that frame \\
\midrule
\multicolumn{2}{@{}l}{\textbf{What to remember}} \\
What did the last images show? & at once\\
How often was an image shown? & at once\\
Which of two images came first? & at once\\
What was in a named grid cell? & at once\\
Describe a photo seen through a moving crop. & at once\\
Has the stream shown enough to answer yet? & at once\\
\midrule
\multicolumn{2}{@{}l}{\textbf{When it happened}} \\
When, or for how long, was an image on screen? & at once\\
\bottomrule
\end{tabular*}
\caption{\textbf{Requests in \imgdata}, grouped by skill. The first group uses the annotations of the source datasets; every other row is one task family, which places its images, writes a request and fixes the frame on which the reply is due. The table lists the families used in our Phase 1 recipe. }
\label{tab:sfv_tasks}
\vspace{-0.35cm}
\end{table}

\myparagraph{Task families.}
\hCref{tab:sfv_tasks} lists the requests that our models train on, grouped by skill.
The first three rows use the annotations of the source datasets directly: a question about the current image, the same question asked later as a look-back question, and a caption given in advance as a proactive trigger.
Each of the other 18 rows is a task family, which chooses its images, builds its clips, writes its request and fixes the frame on which the reply is due.

\myparagraph{Wording variety.}
\imgdata varies the wording of the requests, of the system prompts and of the replies.
Each family writes its requests from several templates whose words are drawn from lists of alternatives.
A request also comes in several sentence structures: a notification (``\textit{Notify me when you see \ldots}''), a search over the recording (``\textit{Find the part where \ldots}''), a condition first (``\textit{If you notice \ldots, let me know}'') or a polite form (``\textit{Please let me know if \ldots}'').
Each stream draws its system prompt at random from a pool of 341 prompts, which describe the same assistant role at different lengths and in different wordings, and 10\% of the streams have no system prompt.
The prompt is drawn independently of the stream, and the replies do not depend on it.
For proactive requests built from captions, the reply is a code word that the request names, a short phrase from the caption, or, when the request names no reply, the caption itself, if it has at most 20 words.
\hCref{app:wording} further measures how this training variety impacts the model's scores on request wordings that are absent from training.

\myparagraph{Examples.}
\hCref{fig:suppl_mirapix_examples} shows excerpts of three training streams, one for each time horizon.

\subsection{\viddata}
\label{app:alanis}
\begin{figure*}[t]
\centering
\includegraphics[width=\textwidth]{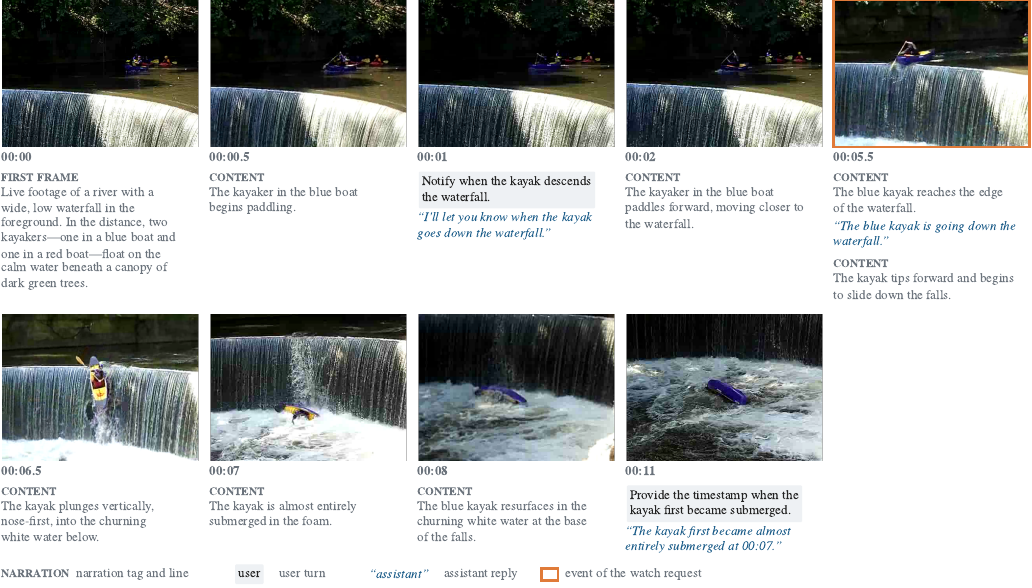}
\caption{\textbf{Narration and dialogue of one video}, the first 11\,s of a 27-s NExT-QA video in LLaVA-Video-178K;
text copied from the training data.
Each panel is the frame at which its narration line or dialogue turn happens; silent frames are not shown.
At 00:01 the user asks to be told when the kayak goes down the waterfall. The request is written with the later
narration in view, so the event is known when the data is generated, and the assistant is prompted on that frame
(00:05.5, orange). At 00:11 the user asks a question about the past, which the assistant answers from the narration.
Times, including the one in the 00:11 answer, are rounded to 0.25\,s.}
\label{fig:suppl_realvideo_example}
\end{figure*}

\viddata consists of two sets that the same annotator writes for mostly the same videos: a narration set and a dialogue set.
In the narration set, the assistant describes each meaningful visible change of the video, without a user.
In the dialogue set, a user and the assistant talk over the whole video, with requests about the current frames, about earlier frames and about later events.
\hCref{fig:suppl_realvideo_example} shows both sets on the same frames of one video.

\myparagraph{Source videos.}
The videos come from LLaVA-Video-178K~\cite{zhang2024llavavideo}: its YouTube subset provides 80\% of the dialogue videos, and the others come from its Charades, NExT-QA, ActivityNet, Ego4D, YouCook2 and Perception Test subsets.
The dialogue set also contains 750 of the 758 training videos of RepCount~\cite{hu2022transrac}; its validation and test videos are not used.
For these videos, the first user turn asks for a running count of the exercise, the annotator is given the annotated repetition times, and we keep a dialogue only if every annotated repetition receives a count reply.
The median video is 30\,s long, and the longest videos are 3\,min long.
We remove all videos that also appear, by their identifier, in any of the nine evaluation benchmarks checked in \hCref{app:training}; for RIVER, OmniMMI and QVHighlights, we match the YouTube video, so we also remove other clips of the same YouTube video.
This removes 4{,}537 of the 180{,}660 dialogues (2.5\%) and 4{,}307 of the 178{,}772 narrations (2.4\%), and leaves 176{,}123 dialogues and 174{,}465 narrations (\hCref{tab:data_stats}).
Of the remaining videos, 173{,}904 are in both sets.

\myparagraph{Annotator.}
We use a single LLM as annotator, Gemma-4-31B~\cite{team2026gemma}, which we run with vLLM.
It sees the video at 8\,FPS, with at most 496\,px on the long side and 70 visual tokens per frame, in windows of 32 frames (4\,s).
Each frame comes with its timestamp.
Its input processor reads timestamps in whole seconds, so in the narration we label the $i$-th frame as second $i$ and map the times back to real time.
In the dialogues, the timestamps are real times, given to the millisecond.

\myparagraph{Narration.}
The annotator writes a log of the video, one window at a time, and with each window it gets the log so far as text (up to 10\,min).
For every frame, it writes a tag and a line.
The tag is \emph{first frame}; \emph{scene}, a cut to a new setting; \emph{camera}, a new framing of the same setting; \emph{content}, a meaningful change within the shot (an action starts or ends, something enters or leaves, on-screen text or a visible state changes); or \emph{none}, with no line.
\emph{None} is the default: small motion, such as a blink or a talking head, is not a change.
The instructions also ask for lines of at most about 40 words, only what is visible, the plain reading of ambiguous motion, on-screen text word for word, no repeats of what has not changed, and a line when something leaves the frame.
The annotator samples at temperature 0.1.
For training, every line becomes a reply on its frame, with frames at 2 or 4\,FPS chosen at random, and lines that fall on the same frame are joined.
The annotator tags a change on the first frame on which it is visible, and we move each reply 0.5\,s later.
The system prompt asks the model to narrate each meaningful change in a short present-tense line and to stay silent otherwise.

\myparagraph{Dialogues.}
Each video first gets a user voice, one of 14 (\eg terse, formal, rude, or a speech-to-text transcript), and an assistant persona.
The persona is empty with probability 0.2, one of 8 fixed personas with probability 0.4, and with probability 0.4 a persona that the annotator writes for the first frames of the video.
With probability 0.5, the dialogue starts with a standing instruction from a list of 121 (\eg ``talk only when on-screen text appears''), which the training stream shows as a user turn before the first frame.
Independently, with probability 0.5, one reply style, such as register, length or language, is set at the start; in 5.7\% of the dialogues, this style is locked, and the assistant declines requests to change it.
\hCref{tab:suppl_realvideo_stats} gives the realized shares of these choices.
The user has 34 behaviors; each has a weight and preconditions, \eg a cancellation needs an active instruction.
Then, for each window:
\begin{enumerate}
\item With probability 0.4, the user stays silent in the window. Otherwise, we draw up to four valid behaviors, and the annotator, as the user, picks one (temperature 1.2) or stays silent, writes the turn and chooses its frame.
Overall, 50.2\% of the windows have a user turn.
The user sees the frames of the window, the narration of earlier windows and the dialogue so far, but not the narration of the current window.
User turns are at least 1\,s apart.
After each user turn, a further call updates the list of active instructions (add, change or remove).
\item For a request to watch for an event, a separate call reads the narration of the next 10\,s, 30\,s, 1\,min, 2\,min or 5\,min, chosen at random and cut at the end of the video.
It writes the request and the times of its events: one event for a one-time request, and up to 20 for a request to report every occurrence.
The request comes at least 3\,s before the first event.
A one-time request ends with its event, and the user cancels a recurring request when the span ends.
If no event fits, the user stays silent.
\item The annotator, as the assistant (temperature 0.1), sees the frames and the narration of the window, the earlier narration, the dialogue and the active instructions.
It writes zero or more replies, each on a frame of the window and never before the user turn that it answers.
Its instructions ask it to state only what the frames show and to mark guesses as guesses.
For a few kinds of user turns, the annotator is also told what the user side knows.
When an event of a watch request falls in the window, it is told what the event is and to react on that frame (00:05.5 in \hCref{fig:suppl_realvideo_example}).
For a question about something that did not happen, it is told that the thing is absent and to say so instead of inventing it (3.1\% of the user turns).
For a question whose answer is still changing on screen, it is told to give a hedged early answer and a corrected one later (2.6\%).
All other questions, including those about when something happened, come without an answer or an event time.
\end{enumerate}

\myparagraph{Statistics.}
\hCref{tab:suppl_realvideo_stats} describes the annotations themselves, on 3{,}000 random videos of each set, while \hCref{tab:data_stats} describes the training streams.
A narration has 41.3 lines per video on average, a dialogue has 14.7 assistant replies, and 68.8\% of the narration lines describe a change within a shot.

\begin{table}[t]
\centering
\footnotesize
\begin{tabular*}{\linewidth}{@{}l@{\extracolsep{\fill}}r@{}}
\toprule
\multicolumn{2}{@{}l}{\textbf{Narration (3{,}000 videos)}} \\
Lines per video, mean & 41.3 \\
Lines per minute of video, median & 43.6 \\
Lines tagged \emph{content} (\%) & 68.8 \\
Lines tagged \emph{camera} (\%) & 17.4 \\
Lines tagged \emph{scene} (\%) & 11.4 \\
Lines tagged \emph{first frame} (\%) & 2.4 \\
\midrule
\multicolumn{2}{@{}l}{\textbf{Dialogues (3{,}000 videos, 43{,}319 windows)}} \\
Videos without a persona (\%) & 23.5 \\
Videos with a standing instruction at the start (\%) & 47.8 \\
Videos with a reply style set at the start (\%) & 49.8 \\
Windows with a user turn (\%) & 50.2 \\
Windows with a reply (\%) & 73.5 \\
Windows with neither of the two (\%) & 26.4 \\
Replies per video, mean & 14.7 \\
Words per user turn, median & 9 \\
\bottomrule
\end{tabular*}%

\caption{\textbf{What the annotator writes,} on 3k random videos of each \viddata set, before removing evaluation videos. A window is 4\,s of video. The shares of videos are realized shares; the text gives the settings. \hCref{tab:data_stats} gives the statistics of the training streams.}
\label{tab:suppl_realvideo_stats}
\vspace{-0.25cm}
\end{table}

\hCref{tab:suppl_behaviours} breaks down the user turns of the dialogues by behavior.
Its base and its three groups are those of the request rows of \hCref{tab:data_stats}: 2{,}929 dialogues with 22{,}511 user turns.
Questions about what will happen next count as current requests, because the assistant answers them at once.
The table also counts the standing instruction at the start as a user turn, as the training stream shows it.
The 31 behaviors that occur in these dialogues fill 20 rows, and the standing instruction at the start has a row of its own.
One row merges the eight behaviors that change, cancel, override or lift an instruction, \emph{Other} merges three rare behaviors, and two rows join predictions with what-if questions and greetings with check-ins.
The other three behaviors do not appear among the user turns of these dialogues.

\begin{table}[t]
\centering
\footnotesize
\begin{tabular*}{\linewidth}{@{}l@{\extracolsep{\fill}}r@{}}
\toprule
User request & Share (\%) \\
\midrule
\textbf{Current} & \textbf{52.8} \\
\quad Factual question & 13.3 \\
\quad What is happening? & 8.4 \\
\quad Read on-screen text & 8.3 \\
\quad Identify an object or person & 7.2 \\
\quad What will happen next, or what if? & 5.6 \\
\quad Count & 4.7 \\
\quad Question whose answer is still changing & 2.6 \\
\quad Greeting or check-in & 1.9 \\
\quad Translate on-screen text & 0.9 \\
\midrule
\textbf{Look-back} & \textbf{29.0} \\
\quad When did it happen? & 9.3 \\
\quad Other question about the past & 7.4 \\
\quad What happened in a time range? & 6.8 \\
\quad About something that did not happen & 3.1 \\
\quad Recap & 2.5 \\
\midrule
\textbf{Proactive} & \textbf{18.2} \\
\quad Standing instruction before the first frame & 6.2 \\
\quad Tell me when \ldots{} happens & 5.6 \\
\quad Standing instruction during the video & 2.2 \\
\quad Stop telling me & 1.9 \\
\quad Change, cancel, override or lift an instruction & 1.2 \\
\quad Keep a running count & 0.9 \\
\quad Other (thanks, corrections, periodic recaps) & 0.2 \\
\bottomrule
\end{tabular*}%

\caption{\textbf{User requests in the \viddata dialogues,} as share of the 22{,}511 user turns of 2{,}929 random dialogues, after removing evaluation videos. Groups and their totals are those of \hcref{tab:data_stats} and \hcref{fig:dataset_composition}. Rows may not add up to the group total due to rounding.}
\label{tab:suppl_behaviours}
\vspace{-0.25cm}
\end{table}

\begin{figure*}[t]
\centering
\includegraphics[width=0.95\textwidth]{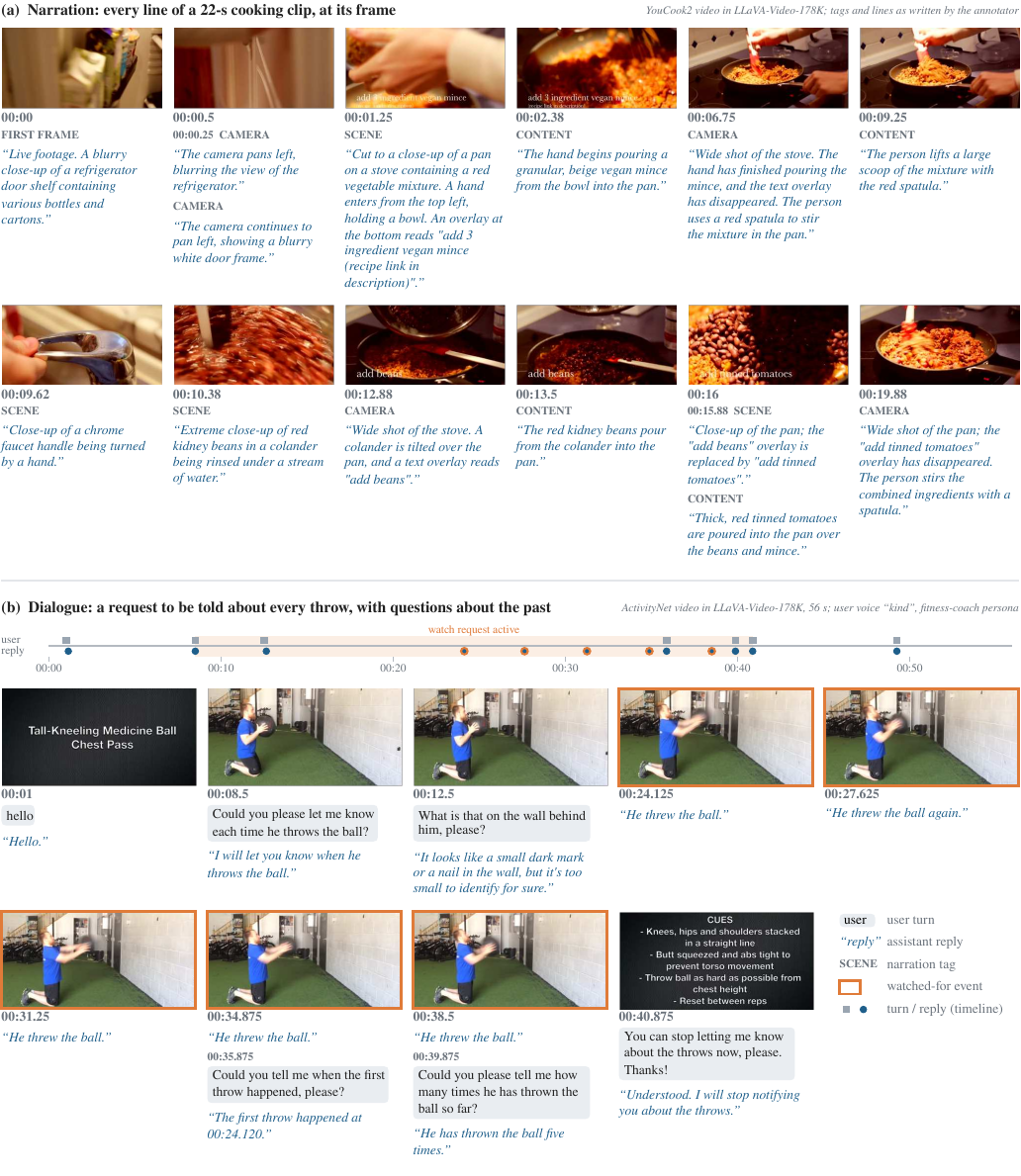}
\caption{\textbf{Two \viddata examples}, text copied from the training data. Each panel is the frame at which its
text happens; times are those of the annotation (8\,FPS).
(a)~The full narration of a 22-s YouCook2 clip. The tags mark cuts (\emph{scene}), new framings of the same setting
(\emph{camera}) and changes within a shot (\emph{content}); on-screen text is copied word for word. For training,
each line becomes a reply, moved 0.5\,s later.
(b)~The dialogue of a 56-s ActivityNet video. At 00:08.5 the user asks to be told about every throw. The request is
written with the later narration in view, and the assistant replies on each of the five throws (orange) without being
asked again. Among other turns, it answers two questions about the past: when the first throw happened and how many throws
there were so far. At 00:40.875 the user ends the request. The timeline shows all turns of the video; the last two
(at 00:49.25, over the closing end card) are not shown in the panels.}
\label{fig:suppl_miravid_examples}
\end{figure*}

\myparagraph{Examples.}
\hCref{fig:suppl_realvideo_example} shows both sets on the first 11\,s of one video, so that the narration lines and the dialogue turns can be compared on the same frames.
\hCref{fig:suppl_miravid_examples} shows each set over a whole video: (a)~the complete narration of a short clip with its tags, and (b)~a dialogue with a recurring watch request and questions about the past.

\section{Converting VLMs to cross-attention}
\label{app:casa}\label{app:cahybrid}
This section describes how we convert each pretrained backbone so that it reads images through cross-attention (CA), following \cite{bohle2025casa} (\hcref{sec:model}).
We first give the recipe that all backbones share and then what is specific to each family.
\hCref{tab:suppl_conversion} lists, for each backbone, the layers that receive CA and the number of parameters that CA adds.

\begin{table}[t]
\tablestyle
\begin{tabular*}{\linewidth}{@{}l@{\extracolsep{\fill}}rrrr@{}}
\toprule
 & & Layers & CA param. & Backbone \\
Backbone & Layers & with CA & (M) & param. (B) \\
\midrule
Qwen2.5-VL-3B & 36 & 36 & 339.9 & 3.75 \\
Qwen2.5-VL-7B & 28 & 28 & 822.3 & 8.29 \\
\midrule
Qwen3.5-0.8B & 24 & 6 & 31.5 & 0.85 \\
Qwen3.5-2B$^{*}$ & 24 & 6 & 62.9 & 2.21 \\
Qwen3.5-4B & 32 & 8 & 209.7 & 4.54 \\
Qwen3.5-9B & 32 & 8 & 335.5 & 9.41 \\
\midrule
LFM2.5-1.6B & 16 & 6 & 62.9 & 1.60 \\
LFM3-2B & 24 & 11 & 115.8 & 1.92 \\
\bottomrule
\end{tabular*}

\caption{\textbf{CA layers per backbone.} Layers: decoder layers of the backbone. Layers with CA: layers in which we add a CA block (all layers in Qwen2.5-VL, the full-attention layers in Qwen3.5, the attention layers in LFM). CA param.: parameters of all CA blocks, counted in the Phase 0 checkpoint. Backbone param.: parameters of the released checkpoint, without the multi-token-prediction weights of Qwen3.5, which we do not load. }
\label{tab:suppl_conversion}
\vspace{-0.25cm}
\end{table}

\subsection{Common recipe}
\label{app:conversion_common}
We keep all pretrained layers of the backbone and add a CA block next to the self-attention of selected attention layers.
The CA block and the self-attention read the same layer input, and the layer sums their outputs.
The CA block has its own query, key, value and output projections, which we initialize as copies of the projections of the self-attention in the same layer and then train separately.
The CA block uses no position encoding, nor any learned gate to scale its output.

Each frame opens a CA window, which holds the text tokens from the frame's opening image delimiter up to the next frame.
In each CA layer, all text tokens of a window attend to all image tokens of that frame and to no other image tokens.
Text tokens before the first frame belong to no window and receive no CA update.
At inference, the CA blocks keep the keys and values of the latest frame only.
In the text sequence, each frame keeps its frame tag: the image start and end delimiters of the backbone, followed by the frame's timestamp as text in the form MM:SS.CC (minutes, seconds and hundredths of a second, \eg \texttt{00:15.00}).
In Qwen2.5-VL and LFM, the image tokens leave the text sequence, and the keys and values of every CA block come from the output of the image projector.
Qwen3.5 differs on this point, as described below.
Phase 0 trains the CA blocks, the image projector and the last blocks of the vision encoder, and keeps the LLM frozen (\hCref{app:training}, \hCref{tab:pipelines}).

\subsection{Backbone families}
\label{app:conversion_families}

\myparagraph{Qwen2.5-VL.}
We add a CA block to every layer of Qwen2.5-VL, 36 layers for the 3B model and 28 for the 7B model.
The CA block normalizes its queries and its image inputs with a copy of the layer's input normalization.

\myparagraph{Qwen3.5.}
Qwen3.5 repeats a pattern of three GDN layers followed by one full-attention layer.
We add a CA block to each full-attention layer only, 6 of the 24 layers in the 0.8B and 2B models and 8 of the 32 layers in the 4B and 9B models, and leave the GDN layers unchanged.
Unlike in the other two families, the image tokens stay in the text sequence at the position of their frame.
They pass through every GDN layer and every MLP of the model.
In a full-attention layer, the self-attention runs over the text tokens only, and the image tokens receive no attention update.
The keys and values of the CA block are the layer's own hidden states at the image positions of the frame, not the output of the image projector.
At inference, the cache holds the text-only keys and values of the self-attention, the state of the GDN layers and the CA keys and values of the latest frame.

\myparagraph{LFM.}
LFM2.5-1.6B has 16 layers: 10 gated short-convolution layers and 6 attention layers.
LFM3-2B has 24 layers: 13 short-convolution layers, 6 global attention layers and 5 sliding-window attention layers with a window of 256 tokens.
We add a CA block to every attention layer, 6 in LFM2.5 and 11 in LFM3, and leave the convolution layers unchanged.
As the image tokens leave the sequence, the convolution layers see only text tokens, frame tags included, and receive image information only through the residual stream.

\subsection{Comparison with token insertion}
\label{app:insertion}
We compare our cross-attention design (CA, \hCref{sec:model}) with inserting the image tokens of every frame into the text stream (\emph{insertion}) on three LFM backbones, trained with the same recipe and data (\hCref{tab:suppl_insertion}).

\myparagraph{Insertion is harder to train.}
Neither design diverges, but insertion needs more care to reach good proactive behavior, \ie to decide when to speak.
At 450M, insertion scores only 2.8 on StreamingBench proactive at the end of Phase 1, against 9.6 for CA, and stays behind on proactive tasks after Phase 2 (14.1 vs.\ 21.6), while it is ahead on video QA (50.9 vs.\ 48.5) and grounding (21.8 vs.\ 16.8).
At 2B, the gradient norm of insertion explodes in Phase 2 (up to $6 \times 10^{15}$, above 10 in 39 of 60 logged steps), which gradient clipping hides, whereas it stays below 2 for CA at every scale.
Once trained, insertion is ahead of CA at 1.6B on every group, which matches the conclusions of CASA~\cite{bohle2025casa}, and at 2B on proactive tasks and grounding. However, this comes with an additional memory cost.

\myparagraph{Insertion costs about twice the memory.}
In training, insertion needs 21.1 instead of 12.3\,GiB per GPU at 450M, 41.3 instead of 21.1\,GiB with 1.8 times the GPU-hours at 1.6B (669.5 vs.\ 375.3), and 56.8 instead of 33.0\,GiB at 2B.
At inference, its memory grows with the length of the stream, while that of CA grows only with the text tokens (\hCref{app:efficiency}).

\myparagraph{A sliding window needs gist tokens.}
A natural way to bound the memory of insertion is a sliding window, where each token attends only to the last $W$ tokens of the stream.
This removes everything older than the window from the context, frame tags included.
With a window of 4{,}096 tokens on LFM2.5-1.6B, temporal grounding collapses from 43.0 to 27.0, and from 55.3 to 21.9 on QVHighlights, whose videos are the longest: as in our masking experiments (\hCref{app:gist_knockout}), grounding needs the timestamps of distant frames.
The proactive score also falls from 38.1 to 30.3, below CA (31.2), while video QA drops less (59.2 vs.\ 61.9).
Gist tokens, which stay in the context after their frame leaves the window, recover most of this loss: proactive tasks come back to the level of full insertion (38.1), and grounding to that of CA (38.4 vs.\ 37.9), still below insertion (43.0).
As with the frame tags of CA models (\hCref{app:gist_memory}), a few tokens per frame carry enough of the past for these tasks.
In training, however, the window does not save memory at this stream length: 41.3\,GiB per GPU, as for insertion, and 46.4\,GiB with gist tokens, while CA needs 21.1.
\hCref{app:miratrain} also reports the gain from Phase 1 for a token-insertion variant of LFM2.5-1.6B.

\begin{table}[t]
\centering
\small
\resizebox{\linewidth}{!}{%
\begin{tabular}{@{}ll ccc c@{}}
\toprule
Backbone & Design & Proactive & Video QA & Grounding & GiB/GPU \\
\midrule
LFM2.5-450M & Insertion & 14.1 & 50.9 & 21.8 & 21.1 \\
 & CA & 21.6 & 48.5 & 16.8 & 12.3 \\
\midrule
LFM2.5-1.6B & Insertion & 38.1 & 61.9 & 43.0 & 41.3 \\
 & Sliding window & 30.3 & 59.2 & 27.0 & 41.3 \\
 & Sliding window + gist & 38.1 & 60.1 & 38.4 & 46.4 \\
 & CA & 31.2 & 58.7 & 37.9 & 21.1 \\
\midrule
LFM3-2B & Insertion & 50.0 & -- & 52.7 & 56.8 \\
 & CA & 40.9 & 64.9 & 51.0 & 33.0 \\
\bottomrule
\end{tabular}
}
\caption{\textbf{Insertion, sliding window and cross-attention on LFM backbones.} All variants use the same recipe and data. Proactive: mean of StreamingBench proactive, RIVER (mean of Short and Medium) and OmniMMI PA; Video QA: mean of NExT-QA, PerceptionTest, MVBench and Video-MME (mean of Short and Medium); Grounding: mean R@0.5 on the three TimeLens benchmarks. Sliding window: insertion with a window of 4{,}096 tokens; + gist: with gist tokens kept in the context. GiB/GPU is the peak GPU memory in training. --: not measured. }
\label{tab:suppl_insertion}
\vspace{-0.25cm}
\end{table}

\section{Training details}
\label{app:training}
This section gives the settings behind the training paragraph of \hCref{sec:pipeline}: the trained parameters, data, schedule and loss settings of each phase (\hCref{tab:pipelines}), the points in which the backbones differ, the removal of evaluation videos from the training data, and the compute of every run (\hCref{tab:training_compute}).
\label{app:fulldata}

\begin{table}[t]
\tablestyle
\begin{tabular*}{\linewidth}{@{}l@{\extracolsep{\fill}}ccc@{}}
\toprule
 & Phase 0 & Phase 1 & Phase 2 \\
\midrule
\multicolumn{4}{@{}l}{\textit{Trained parameters (learning-rate multiplier)}} \\
Cross-attention layers & 1 & 1 & -- \\
Self-attention layers & -- & 0.1 & 1 \\
MLP layers & -- & 0.1 & 1 \\
GDN layers (Qwen3.5) & -- & 0.1 & 1 \\
Convolution layers (LFM) & -- & 0.1 & -- \\
Remaining LLM parameters (norms) & -- & 0.1 & -- \\
Speak and silence tokens & -- & 1 & 1 \\
Image projector (LFM) & 1 & 1 & 1 \\
Patch merger (Qwen) & 0.1 & -- & -- \\
Last three vision blocks & 0.1 & -- & -- \\
\midrule
\multicolumn{4}{@{}l}{\textit{Training data (share of samples)}} \\
FineVision, LLaVA-OV-1.5 & \checkmark & -- & -- \\
\imgdata & -- & 55\% & -- \\
\viddata dialogues & -- & 30\% & 25\% \\
\viddata narrations & -- & 15\% & -- \\
OneStreamer & -- & -- & 50\% \\
LLaVA-Video-178K & -- & -- & 15\% \\
CLEVRER & -- & -- & 5\% \\
TimeLens & -- & -- & 5\% \\
\midrule
\multicolumn{4}{@{}l}{\textit{Optimization}} \\
Steps & 12k & 24k & 3k \\
Batch per step & 262k tok. & 16 seq. & 128 seq. \\
Peak learning rate & $10^{-4}$ & $10^{-4}$ & $1.4\cdot10^{-5}$ \\
Warmup steps & 1.2k & 1.2k & 150 \\
Decay steps & 1.2k & 2.4k & 600 \\
\midrule
\multicolumn{4}{@{}l}{\textit{Inputs}} \\
Frame rate (FPS) & -- & 0.5--4 & 1--2 \\
Frames per stream, max. & -- & 315 & 400 \\
\midrule
\multicolumn{4}{@{}l}{\textit{Speak and silence loss}} \\
Speak-token weight $w$ & -- & 8 & 1 \\
Silence mining ratio $r$ & -- & 2 & -- \\
Silence weight floor $\alpha_0$ & -- & -- & 0.1 \\
Silence weight decay $\gamma$ & -- & -- & 0.5 \\
\midrule
\multicolumn{4}{@{}l}{\textit{Compute}} \\
GPU-hours (Qwen2.5-VL-3B) & 462 & 255 & 194 \\
\bottomrule
\end{tabular*}

\caption{\textbf{Training phases.} Learning rate multipliers relative to the peak learning rate (--: frozen); the token embeddings and the output layer of the language model are frozen in all phases. The speak and silence tokens are added in Phase 1. The Qwen backbones use the patch merger of their vision encoder as image projector, the LFM backbones a separate projector. Phase 0 concatenates its two sources. The reported GPU-hours timings are measured for Qwen2.5-VL-3B; \hCref{tab:training_compute} has GPU timings for all  backbones.}
\label{tab:pipelines}
\vspace{-0.25cm}
\end{table}

\begin{table}[t]
\tablestyle
\begin{tabular*}{\linewidth}{@{}l@{\extracolsep{\fill}}rrrr@{}}
\toprule
Backbone & Phase 0 & Phase 1 & Phase 2 & Total \\
\midrule
Qwen3.5-0.8B & 353 & 231 & 196 & 780 \\
LFM2.5-1.6B & 194 & 200 & 173 & 567 \\
LFM3-2B & 140 & 200 & 170 & 510 \\
Qwen2.5-VL-3B & 462 & 255 & 194 & 911 \\
Qwen2.5-VL-7B & 1{,}182 & 335 & 236 & 1{,}753 \\
Qwen3.5-4B & 851 & 538 & 419 & 1{,}808 \\
Qwen3.5-9B & 1{,}248 & 860 & 648 & 2{,}756 \\
\bottomrule
\end{tabular*}

\caption{\textbf{Training compute} in H100 GPU-hours per phase and backbone: training time of the final run times its number of GPUs. Total: sum of the rounded cells.}
\label{tab:training_compute}
\vspace{-0.25cm}
\end{table}

\myparagraph{Phases.}
Each phase starts from the weights at the end of the previous one, and all seven backbones go through the same three phases (\hCref{tab:pipelines}).
Phase 0 trains the cross-attention layers, the image projector and the last three blocks of the vision encoder for 12k steps on image-text data, while the language model stays frozen.
Its data are the FineVision subsets that contain images~\cite{wiedmann2025finevision} and the instruction data of LLaVA-OneVision-1.5~\cite{an2025llavaonevision15} without its three subsets of competition mathematics.
Phase 1 trains for 24k steps on 55\% \imgdata streams, 30\% \viddata dialogues and 15\% \viddata narrations.
It trains the cross-attention layers at the full learning rate and all other layers of the language model at a tenth of it, and keeps the vision encoder frozen.
Phase 2 trains for 3k steps on 50\% OneStreamer~\cite{zeng2026onestreamer}, 25\% \viddata dialogues, 15\% LLaVA-Video-178K~\cite{zhang2024llavavideo}, 5\% CLEVRER~\cite{yi2020clevrer} and 5\% TimeLens~\cite{zhang2025timelens}, all from their training splits.
It trains the self-attention and MLP layers at the full learning rate and freezes the cross-attention layers and the vision encoder.
From LLaVA-Video-178K we use the multiple-choice and open-ended questions, and from OneStreamer all records except the continuous-description task that it takes from MMDuet2.
The speak and silence tokens are added in Phase 1; their embeddings, their output weights and a bias on their two logits are trained in Phases 1 and 2 at the full learning rate.

\myparagraph{Optimization.}
All phases use AdamW ($\beta_1 = 0.9$, $\beta_2 = 0.95$) without weight decay, gradient clipping at 1.0 and bfloat16 precision.
The learning rate rises linearly during the warmup, stays at its peak, and decays to zero over the last 10\% of the steps in Phases 0 and 1 and the last 20\% in Phase 2.
Phase 0 packs image-text samples into sequences, with 262{,}144 tokens per step.
A Phase 1 step holds 16 sequences; a sequence is one \imgdata stream, or several \viddata videos packed up to 315 frames in total.
A Phase 2 step holds 128 streams of at most 400 frames.
In Phases 1 and 2, frames have the size used at evaluation ($448^2$ pixels).
Phase 2 streams videos at 1\,FPS, and CLEVRER at 1 or 2\,FPS.
In Phase 1, each \viddata dialogue is streamed at 1, 2 or 4\,FPS and each narration at 2 or 4\,FPS, drawn at random; \imgdata streams have their own FPS (\hyperref[app:sfv]{App. \ref{app:sfv}}).

\myparagraph{Speak and silence loss.}
Phases 1 and 2 correct the imbalance between speak and silence tokens with the two mechanisms of \hCref{sec:model}; Phase 0 has no such tokens.
In Phase 1, hard silence mining keeps the loss on the $r n$ silence tokens with the highest loss in each sequence, with $r = 2$ and $n$ the number of speak tokens in the sequence, and weights the speak tokens by $w = 8$; a sequence without a speak token keeps the loss on all its silence tokens.
In Phase 2, the $\alpha$-weighted silence loss uses $\alpha_0 = 0.1$ and $\gamma = 0.5$.
We ask the LLaVA-Video-178K questions at the end of the clip, and the frames before the question carry no loss.

\myparagraph{Differences between backbones.}
All backbones share the learning rates, schedules, data mixtures and loss settings, and differ only in the following points.
The GDN layers of Qwen3.5 are trained like the other layers of the language model, at a tenth of the learning rate in Phase 1 and at the full rate in Phase 2.
The short-convolution layers of LFM are trained at a tenth of the learning rate in Phase 1 and frozen in Phase 2.
The Qwen backbones use the patch merger of their vision encoder as image projector, which is trained only in Phase 0, at a tenth of the learning rate; the separate projector of the LFM backbones is trained in all phases at the full rate.
In Phase 0, the sequence length ranges from 1{,}024 tokens (Qwen3.5-9B) to 8{,}192 tokens (LFM), with the number of sequences per step set to keep 262{,}144 tokens per step.
Phase 0 of Qwen3.5-0.8B runs on 8 GPUs with twice the gradient accumulation, which keeps the same effective batch size, and Phase 0 of LFM2.5-1.6B also trains the final norm of the vision encoder.
In Phase 1, a sequence holds at most 86{,}016 tokens for the Qwen backbones and 65{,}536 for LFM.

\myparagraph{Removal of evaluation data.}
We remove from the video training data every record whose video appears in one of our evaluation benchmarks, as far as video identifiers allow.
We match identifiers against MVBench, the Perception Test validation videos, the NExT-QA multiple-choice test, Video-MME, RIVER-Pro-Instant, OmniMMI, Charades-STA, ActivityNet Captions and QVHighlights.
StreamingBench, LongVideoBench, MLVU and ProactiveVideoQA are not part of this check; the StreamingBench videos carry no identifier of their source video.
For \viddata, used in Phases 1 and 2, the removal is described in \hCref{app:alanis}.
In Phase 2, it also removes 31{,}267 of the 1{,}217{,}037 LLaVA-Video-178K question-answer samples, 25{,}891 OneStreamer records and 2 of the 23{,}793 TimeLens records.
None of the Perception Test samples of LLaVA-Video-178K is on an evaluation video.
OneStreamer also contains Perception Test validation videos; its 16{,}487 records on the 4{,}368 of these videos that we evaluate on are removed.
CLEVRER contributes only its training videos, while MVBench uses CLEVRER validation videos.
The image data of Phase 0 and of \imgdata come from FineVision~\cite{wiedmann2025finevision}, which is built from the training splits of its source datasets, while the image benchmarks use test or validation splits.

\myparagraph{Compute.}
Training one model takes 510 to 2{,}756 GPU-hours on H100 GPUs (\hCref{tab:training_compute}).
Every run uses 16 GPUs on two nodes, except Phase 0 of Qwen3.5-0.8B, which uses 8.
We count the training time of the final run of each phase times its number of GPUs, without evaluation.
Phase 0 takes the largest share for the Qwen backbones and Phase 1 for the LFM backbones.

\section{Complete results}
\label{app:results}
\begin{table*}[!htb]
    \centering
    \tablestyle
\centering
\begin{tabular}{lccc@{\hspace{9pt}}ccccc@{\hspace{9pt}}cccc}
\toprule
\multirow{2}{*}{Model}
  & \multicolumn{3}{c}{RIVER-Pro-Instant} & \multicolumn{5}{c}{ProactiveVideoQA (PAUC)} & \multicolumn{4}{c}{Video-MME} \\
\cmidrule(lr){2-4} \cmidrule(lr){5-9} \cmidrule(lr){10-13}
  & Short & Medium & Avg. & WEB & EGO & TV & VAD & Avg. & Short & Medium & Long & Avg. \\
\midrule
MOSS-VL-RT {\scriptsize\textcolor{gray}{11B}} & 42.8 & 20.9 & 31.9 & \underline{54.1} & 40.3 & \textbf{50.2} & 26.3 & 42.7 & 72.9 & 61.8 & \underline{51.6} & \underline{62.1} \\
AURA {\scriptsize\textcolor{gray}{8B}} & 54.1 & 17.0 & 35.6 & 31.6 & 36.4 & 26.0 & 28.1 & 30.5 & 72.0 & 51.7 & 45.6 & 56.4 \\
MMDuet2 {\scriptsize\textcolor{gray}{3B}} & 25.9 & 10.3 & 18.1 & \textbf{58.2} & 30.5 & 43.0 & 26.6 & 39.6 & 71.6 & 57.2 & 20.0 & 49.6 \\
OneStreamer {\scriptsize\textcolor{gray}{4B}} & 18.4 & \phantom{0}5.2 & 11.8 & 48.9 & \textbf{53.3} & \underline{47.8} & \textbf{32.5} & \textbf{45.6} & 62.3 & 47.8 & 41.1 & 50.4 \\
\;\;+ captions & -- & -- & -- & -- & -- & -- & -- & -- & 66.1 & 51.0 & 43.0 & 53.4 \\
\midrule
\multicolumn{13}{l}{{\textbf{\paper (ours)}}} \\
\;\;Qwen3.5-0.8B & 41.6 & 22.3 & 32.0 & 45.0 & 34.9 & 37.1 & 25.5 & 35.6 & 63.7 & 51.9 & 44.2 & 53.3 \\
\;\;LFM2.5-1.6B & 43.7 & 25.4 & 34.6 & 45.0 & 34.8 & 32.1 & 19.9 & 33.0 & 58.8 & 45.7 & 34.2 & 46.2 \\
\;\;LFM3-2B & 44.0 & 25.7 & 34.9 & 47.1 & 40.5 & 34.7 & 25.9 & 37.1 & 64.7 & 48.6 & 43.4 & 52.2 \\
\;\;Qwen2.5-VL-3B & 49.0 & 25.4 & 37.2 & 44.7 & 34.7 & 35.5 & 24.9 & 35.0 & 68.9 & 56.2 & 46.2 & 57.1 \\
\;\;Qwen2.5-VL-7B & 51.3 & 25.4 & 38.4 & 47.9 & 39.2 & 41.3 & 25.0 & 38.4 & 70.7 & 61.3 & 47.4 & 59.8 \\
\;\;Qwen3.5-4B & \underline{54.5} & \underline{31.8} & \underline{43.2} & 52.8 & \underline{42.7} & 46.3 & 28.3 & 42.5 & \underline{74.1} & \underline{62.1} & 48.9 & 61.7 \\
\;\;Qwen3.5-9B & \textbf{58.4} & \textbf{34.7} & \textbf{46.6} & 52.4 & 42.1 & 46.4 & \underline{31.9} & \underline{43.2} & \textbf{78.6} & \textbf{66.6} & \textbf{56.4} & \textbf{67.2} \\
\bottomrule
\end{tabular}

    \caption{\textbf{Per-split scores behind \hCref{tab:mainresults}.} RIVER-Pro-Instant on its Short and Medium buckets, scored with the window of \hCref{app:river}; ProactiveVideoQA (PAUC) on its four domains; Video-MME on its three length buckets. Avg.: mean of the rounded cells to its left, as in the RIVER, PVQA and VMME columns of \hCref{tab:mainresults}. Same models, prompts and protocol as \hCref{tab:mainresults}; OneStreamer + captions is evaluated on video understanding and temporal grounding only. Best in bold, second underlined.}
    \label{tab:full_splits}
\end{table*}
\hCref{tab:full_splits} gives the split scores that \hCref{tab:mainresults} averages into one column: RIVER-Pro-Instant on its Short and Medium buckets, ProactiveVideoQA on its four domains and Video-MME on its three length buckets.
Each Avg.\ column is the mean of the rounded cells to its left and equals the corresponding column of \hCref{tab:mainresults}; all other benchmark columns of \hCref{tab:mainresults} are single benchmarks and are given there in full.

\hCref{tab:image_t0} gives the scores of all models on the six image understanding benchmarks of \hCref{sec:evalsetup}, which \hCref{tab:mainresults} does not include.
Each image is the only frame of a stream, and the question is asked at this frame (\hCref{sec:suppl_eval_common}).

\begin{table}[t]
\centering
\footnotesize
\setlength{\tabcolsep}{2.5pt}
\resizebox{\columnwidth}{!}{%
\begin{tabular}{lccccccc}
\toprule
Model & CountB. & AI2D & ChartQA & OCRB. & RWQA & TextVQA & Avg. \\
\midrule
MOSS-VL-RT {\scriptsize\textcolor{gray}{11B}} & 75.4 & 65.8 & 44.0 & 60.3 & 42.9 & 57.9 & 57.7 \\
AURA {\scriptsize\textcolor{gray}{8B}} & 84.5 & \textbf{81.5} & 78.2 & \textbf{74.3} & 65.0 & \textbf{70.5} & \textbf{75.7} \\
MMDuet2$^\dagger$ {\scriptsize\textcolor{gray}{3B}} & 73.3 & 78.5 & 32.6 & 66.7 & 49.2 & 52.4 & 58.8 \\
OneStreamer {\scriptsize\textcolor{gray}{4B}} & \textbf{85.9} & \textbf{81.5} & 75.2 & 68.4 & \textbf{65.4} & 68.4 & 74.1 \\
\midrule
\multicolumn{8}{l}{{\textbf{\paper (ours)}}} \\
\;\;Qwen3.5-0.8B & 76.0 & 64.4 & 67.7 & 54.2 & 61.3 & 54.7 & 63.1 \\
\;\;LFM2.5-1.6B & 84.9 & 68.2 & 68.5 & 60.9 & 56.9 & 66.0 & 67.6 \\
\;\;LFM3-2B & 78.6 & 75.9 & 75.1 & 63.4 & 61.8 & 60.7 & 69.3 \\
\;\;Qwen2.5-VL-3B & 65.6 & 72.5 & 71.5 & 67.4 & 57.3 & 65.5 & 66.6 \\
\;\;Qwen2.5-VL-7B & 67.0 & 75.5 & 74.6 & 65.9 & 62.4 & 65.8 & 68.5 \\
\;\;Qwen3.5-4B & 80.4 & 77.3 & 75.4 & 64.9 & 64.1 & 69.0 & 71.9 \\
\;\;Qwen3.5-9B & 81.5 & 80.9 & \textbf{78.9} & 66.0 & 65.0 & 67.7 & 73.3 \\
\bottomrule
\end{tabular}}

\caption{\textbf{Image understanding as a one-frame stream.} Each image is the first and only frame of a stream (at most $448^2$ pixels), and the question is asked at this frame. Accuracy (\%); Avg.: mean of the six benchmarks. Every \paper model has a higher average than MOSS-VL-RT and MMDuet2; AURA and OneStreamer have the highest averages. $^\dagger$MMDuet2 often answers in full sentences, which the exact-match scorers of ChartQA, RealWorldQA and TextVQA reject, explaining its low performance.}
\label{tab:image_t0}
\vspace{-0.25cm}
\end{table}

\section{Efficiency analysis}
\label{app:efficiency}
This section gives the setting of \cref{fig:river_memory}, how we measure memory and how we treat questions on which a model runs out of memory; \cref{tab:suppl_river_memory} gives the numbers behind the figure.

\begin{table}[t]
\centering
\small
\begin{tabular}{@{}l@{\hspace{4pt}}rrr@{\hspace{8pt}}rrr@{}}
\toprule
& \multicolumn{3}{c}{Accuracy (\%)} & \multicolumn{3}{c@{}}{Memory (GiB)} \\
\cmidrule(lr){2-4}\cmidrule(l){5-7}
Model & $<$10 & 10--40 & $>$40 & $<$10 & 10--40 & $>$40 \\
\midrule
MOSS-VL-RT {\scriptsize\textcolor{gray}{11B}} & 64.2 & 56.0 & 46.1\makebox[0pt][l]{$^*$} & 27.4 & 46.6 & -- \\
AURA {\scriptsize\textcolor{gray}{8B}} & 63.7 & 48.6 & 40.4 & 19.1 & 19.1 & 19.1 \\
MMDuet2 {\scriptsize\textcolor{gray}{3B}} & 59.7 & 35.5 & 1.1\makebox[0pt][l]{$^*$} & 12.5 & 29.2\makebox[0pt][l]{$^\dagger$} & -- \\
OneStreamer {\scriptsize\textcolor{gray}{4B}} & 56.3 & 44.7 & 40.6 & 10.5 & 10.5 & 10.5 \\
\midrule
\multicolumn{7}{@{}l}{\textbf{\paper (ours)}} \\
\;\;Qwen3.5-4B & 68.8 & 54.2 & 48.9 & 9.1 & 9.7 & 11.5\makebox[0pt][l]{$^\dagger$} \\
\;\;Qwen3.5-9B & 69.0 & 60.1 & 59.4 & 18.4 & 19.0 & 20.8\makebox[0pt][l]{$^\dagger$} \\
\bottomrule
\end{tabular}%

\caption{\textbf{Accuracy and memory on long streams}, the numbers behind \cref{fig:river_memory}. RIVER Live-Perception and Retro-Memory accuracy and GPU memory, with the questions grouped by the minutes of video streamed before the question. Memory: GPU memory on one GPU at the end of the longest stream of the group. $^*$:~some questions of the group are answered with the model split across several GPUs. $^\dagger$:~value from the linear fit of the memory trace. --:~out of memory on one 80\,GB H100.}
\label{tab:suppl_river_memory}
\vspace{-0.3cm}
\end{table}

\myparagraph{Setting.}
We use 324 of the 372 multiple-choice questions of RIVER Live-Perception and Retro-Memory, each with four or five options; the other 48 are on nine LVBench videos that we could not download from YouTube (private, removed, or not available in our region).
Live-Perception asks each question at the moment its visual cue ends.
Retro-Memory asks the same questions 15 to 30\,s, 30 to 60\,s, 5 to 15\,min and 30 to 60\,min after the cue.
Each model therefore answers 1{,}620 questions.
For each question, the video streams under the protocol of \cref{sec:suppl_eval_common} from its first frame to the time of the question.
The question then arrives as a user turn, and the model gives one reply, for which silence is not allowed.
OneStreamer runs in its caption-memory mode, which reads the frames at its own rate and resolution (\cref{sec:suppl_eval_baselines}).
We read the option letter at the start of the reply, and a reply without a letter counts as wrong.
We group the questions by the length of the stream when they are asked: below 10\,min (551 questions), 10 to 40\,min (611) and above 40\,min (458).
The longest streams of the three groups last 10.0, 39.9 and 129.5\,min.

\myparagraph{Memory measurement.}
For each model architecture, we stream a 60-minute video under the same protocol on one GPU and record the GPU memory allocated after each frame, which holds the weights and the streaming state.
This value leaves out the temporary memory of a processing step, so a model can run out of memory before the value reaches the capacity of the GPU.
The memory of a group is the value at the end of its longest stream.
Where this time lies past the end of the recorded trace, we take the value from a linear fit of the trace.
This applies to \paper in the group above 40\,min, and to MMDuet2 in the group of 10 to 40\,min, because its trace covers only 36\,min.
All other values of \paper, MOSS-VL and MMDuet2 are read from the trace.
For AURA and OneStreamer, the memory is the weights plus the largest key-value cache up to that time, computed from the number of tokens in the context.

\myparagraph{Baselines.}
The memory of each baseline follows its memory policy in \cref{sec:suppl_eval_baselines}.
AURA prunes its history, and its memory stays at 19.1\,GiB in all three groups.
OneStreamer runs in its caption-memory mode, the \emph{+ captions} setting of \cref{sec:suppl_eval_baselines}, with at most 12k tokens of captions.
Its memory stays at 10.5\,GiB in all three groups.
MOSS-VL keeps all past frames, and its memory grows from 27.4 to 46.6\,GiB between the first two groups, by about 650\,MiB per minute of video.
The memory of MMDuet2 grows from 12.5 to 29.2\,GiB, by about 570\,MiB per minute.
The memory of \paper grows by 20.6\,MiB per minute, from 9.1 to 11.5\,GiB for the 4B model and from 18.4 to 20.8\,GiB for the 9B model.

\myparagraph{Out-of-memory rows.}
On one 80\,GB H100, MOSS-VL runs out of memory from about 68\,min of video and MMDuet2 from about 106\,min.
Both points lie in the group above 40\,min, so \cref{tab:suppl_river_memory} gives no memory for these two models in this group.
In this analysis, we do not count these questions as wrong, unlike in \cref{sec:suppl_eval_common}.
We answer them again with the same weights, frames and prompt, with the model split across four GPUs for MOSS-VL (129 questions) and two GPUs for MMDuet2 (13 questions), and score these replies.
Every model thus answers all 1{,}620 questions, and the memory of one GPU does not limit the accuracy of any model.

\myparagraph{Results.}
On the longest streams, both \paper models are more accurate than all baselines, with a memory of at most 20.8\,GiB.
Above 40\,min, \paper reaches 59.4 with the 9B model at 20.8\,GiB and 48.9 with the 4B model at 11.5\,GiB.
The best baseline in this group, MOSS-VL, reaches 46.1 and needs more than one GPU for 129 of its 458 questions.
AURA and OneStreamer keep a flat memory and reach 40.4 and 40.6, and MMDuet2 reaches 1.1.
From the shortest to the longest streams, \paper loses 9.6 points with the 9B model and 19.9 with the 4B model; OneStreamer loses 15.7, MOSS-VL 18.1, AURA 23.3 and MMDuet2 58.6.

\section{Additional experiments}
\label{app:ablationsfull}
We first vary the loss on the speak and silence tokens in Phase 1 and in Phase 2 (\hCref{app:silence}), which complements the training objective of \hCref{sec:model}.
We then measure the gain from Phase 1 on more backbones, at matched compute and for different lengths of Phase 1, and give the per-benchmark scores of the Phase 1 data ablation with a second seed (\hCref{app:miratrain}), extending \hCref{tab:phase1benefits}.
Next, we test proactive requests that are worded differently from the training data (\hCref{app:wording}; see \hCref{sec:sfv}).
Finally, we examine where the memory of past frames is kept (\hCref{app:memory}), to complement the results of \hCref{appl:gist}.

\subsection{Correcting the speak and silence imbalance}
\label{app:silence}
\begin{figure}[t]
\centering
\includegraphics[width=\columnwidth]{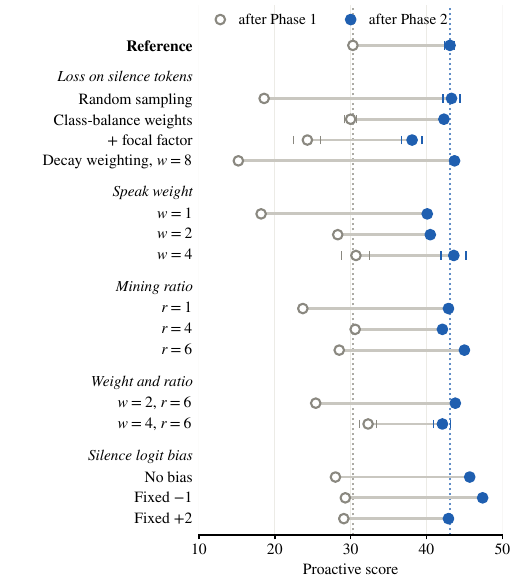}
\caption{\textbf{Phase 2 closes most of the gaps between Phase 1 losses.} Proactive score of each Phase 1 variant after Phase 1 (open circle) and after Phase 2 (filled circle), on Qwen2.5-VL-3B. Ticks: individual seeds. Dashed: reference (hard mining, $r = 2$, $w = 8$).}
\label{fig:suppl_silence}
\end{figure}

\begin{table}[t]
\centering\small\setlength{\tabcolsep}{3.5pt}
\resizebox{\columnwidth}{!}{\begin{tabular}{@{}l c ccc ccc@{}}
\toprule
 & & \multicolumn{3}{c}{After Phase 1} & \multicolumn{3}{c}{After Phase 2} \\
\cmidrule(lr){3-5} \cmidrule(l){6-8}
Phase 1 loss & Seeds & Proact. & Replied & Replies & Proact. & Replied & Replies \\
\midrule
Hard mining, $r{=}2$, $w{=}8$ (ours) & 2 & 30.3 & 87 & 0.9 & 43.1 & 80 & 0.8 \\
\midrule
\multicolumn{8}{@{}l}{\emph{Loss on silence tokens}} \\
Random sampling & 2 & 18.6 & 99 & 8.2 & 43.3 & 88 & 0.9 \\
Class-balance weights & 2 & 30.0 & 72 & 0.7 & 42.3 & 81 & 0.8 \\
\quad + focal factor & 2 & 24.3 & 62 & 0.7 & 38.1 & 78 & 0.8 \\
Decay weighting, $w{=}8$ & 1 & 15.2 & 98 & 4.0 & 43.7 & 89 & 0.9 \\
\midrule
\multicolumn{8}{@{}l}{\emph{Speak weight $w$ ($r{=}2$)}} \\
$w{=}1$ & 1 & 18.2 & 43 & 0.5 & 40.1 & 80 & 0.8 \\
$w{=}2$ & 1 & 28.3 & 61 & 0.6 & 40.5 & 80 & 0.8 \\
$w{=}4$ & 2 & 30.7 & 73 & 0.8 & 43.6 & 78 & 0.9 \\
\midrule
\multicolumn{8}{@{}l}{\emph{Mining ratio $r$ ($w{=}8$)}} \\
$r{=}1$ & 1 & 23.7 & 83 & 1.6 & 42.9 & 82 & 0.9 \\
$r{=}4$ & 1 & 30.6 & 87 & 1.2 & 42.1 & 83 & 0.9 \\
$r{=}6$ & 1 & 28.5 & 78 & 0.9 & 45.0 & 82 & 0.9 \\
\midrule
\multicolumn{8}{@{}l}{\emph{Speak weight and mining ratio}} \\
$w{=}2$, $r{=}6$ & 1 & 25.4 & 58 & 0.6 & 43.8 & 81 & 0.8 \\
$w{=}4$, $r{=}6$ & 2 & 32.3 & 76 & 0.9 & 42.1 & 83 & 0.8 \\
\midrule
\multicolumn{8}{@{}l}{\emph{Silence logit bias (reference: $+1$)}} \\
No bias & 1 & 28.0 & 87 & 1.1 & 45.7 & 85 & 0.9 \\
Fixed $-1$ & 1 & 29.3 & 83 & 0.8 & 47.4 & 85 & 0.9 \\
Fixed $+2$ & 1 & 29.1 & 83 & 0.9 & 42.9 & 84 & 0.8 \\
\bottomrule
\end{tabular}%
}
\caption{\textbf{The Phase 1 loss changes how often the Phase 1 model replies; Phase 2 brings the variants back together.} Each Phase 1 variant starts from the same Phase 0 checkpoint and is fine-tuned with our Phase 2; Qwen2.5-VL-3B. Proact.: mean of StreamingBench proactive, RIVER (mean of Short and Medium) and OmniMMI PA. Replied: share of items (\%) on which the model replies at least once after the request. Replies: mean number of replies per item. Replied and Replies are measured over the 1,089 items of the four proactive benchmarks. Rows with two seeds give the mean.}
\label{tab:suppl_silence_p1}
\end{table}

\begin{table}[t]
\centering\small\setlength{\tabcolsep}{3.5pt}
\resizebox{\columnwidth}{!}{\begin{tabular}{@{}l ccc c cc@{}}
\toprule
Phase 2 loss & SB-PA & RIVER & PA & Proact. & Replied & Replies \\
\midrule
Decay weighting (ours) & 45.6 & 37.1 & 48.5 & 43.7 & 80 & 0.8 \\
Random sampling, $r{=}2$ & 47.2 & 34.4 & 48.5 & 43.4 & 93 & 1.0 \\
Hard mining, $r{=}2$ & 18.4 & 15.0 & 15.0 & 16.1 & 32 & 0.3 \\
Unweighted & 20.0 & \phantom{0}3.2 & \phantom{0}2.5 & \phantom{0}8.6 & 16 & 0.2 \\
\bottomrule
\end{tabular}%
}
\caption{\textbf{The failing Phase 2 losses leave the model silent.} Phase 2 variants, all from our Phase 1 checkpoint; Qwen2.5-VL-3B, one seed. SB-PA is StreamingBench Proactive. RIVER is the mean of RIVER Short and Medium. PA is OmniMMI PA. Proact., Replied and Replies are defined as in \hCref{tab:suppl_silence_p1}.}
\label{tab:suppl_silence_p2}
\vspace{-0.25cm}
\end{table}

Silence tokens far outnumber speak tokens.
Our recipe uses hard silence mining with a speak weight in Phase 1, and a weight $\alpha$ on silence tokens that decays with the distance to the last reply in Phase 2 (\hCref{sec:model}, \hCref{app:training}).
Here we vary the loss of one phase at a time on Qwen2.5-VL-3B, from the same Phase 0 checkpoint.
A Phase 1 variant changes only the loss on the speak and silence tokens, or the bias of the silence logit, and is then fine-tuned with our Phase 2; a Phase 2 variant starts from our Phase 1 checkpoint and changes only the loss on the silence tokens.
We follow the protocol of the main results without ProactiveVideoQA and the long-video benchmarks.
Next to the proactive score, we report how often the model replies on the 1,089 items of the proactive benchmarks.
Most requests ask for one alert, so we expect about one reply per item; a model over-speaks when it gives clearly more, and under-speaks when it stays silent on many items.
When a variant has two seeds, their proactive scores differ by 0.3 to 3.7 points after Phase 1 and by 0.3 to 3.3 points after Phase 2.

\myparagraph{Variants.}
The reference keeps the loss on the $rn$ silence tokens with the highest loss per sequence ($n$ speak tokens, $r = 2$) and weights speak tokens by $w = 8$.
Random sampling draws the same number of silence tokens at random.
Class-balance weights keep all silence tokens and weight both classes by their inverse counts in the batch, without speak weight; the focal variant adds a focal factor with exponent 2.
Decay weighting keeps all silence tokens with the $\alpha$-weighted loss of our Phase 2, and $w = 8$.
We also vary $w$ and $r$, and the bias that our models add to the silence logit (initialised at $+1$ in Phase 1).

\myparagraph{The Phase 1 loss sets how often the Phase 1 model speaks.}
The variants with a low proactive score after Phase 1 do not reply as expected (\hCref{tab:suppl_silence_p1}).
Some over-speak: random sampling gives 8.2 replies per item, against 0.9 for the reference.
Others under-speak: with $w = 1$, the model replies on only 43\% of the items.
Video understanding stays between 60.0 and 61.5 for all variants.
The Phase 1 loss thus changes the calibration of the decision to speak, not what the model understands of the video.

\myparagraph{Phase 2 resets this calibration.}
In the variants fine-tuned with Phase 2, all reply on 78 to 89\% of the items with 0.8 to 0.9 replies per item, no matter the results after Phase 1.
Random sampling, for example, goes from 8.2 to 0.9 replies per item and reaches 43.3 against 43.1 for the reference (\hcref{fig:suppl_silence}).
The focal variant stays 5.0 points below the reference.
All other variants end between 3.0 points below and 4.3 points above it, against 15.1 points below to 2.0 points above after Phase 1.
The Phase 1 loss therefore needs less care than the Phase 2 loss, which is why \hCref{sec:model} calls the \paper pipeline robust to the choice of silence imbalance correction in Phase 1.

\myparagraph{In Phase 2, the loss decides whether the model speaks.}
Two Phase 2 losses leave the model mostly silent (\hCref{tab:suppl_silence_p2}).
With an unweighted loss on all silence tokens, the model replies on 16\% of the items and scores 8.6; with hard mining and no speak weight, it replies on 32\% and scores 16.1.
Decay weighting (43.7) and random sampling of silence tokens (43.4) both work.
Video understanding (64.5 to 65.3) and grounding (45.8 to 46.7) do not change.
As in Phase 1, the loss changes when the model speaks, not what it understands; but no later phase corrects the calibration.

\myparagraph{Take-away.}
How often the model speaks is a matter of calibration, and the last training phase sets it.
The loss of the last phase must therefore be chosen with care, while earlier phases are forgiving.
Tuning the speak and silence weights or the sampling of silences can help to calibrate the model.

\begin{figure}[t]
\centering
\small
\begin{tabular*}{\linewidth}{@{}l@{\extracolsep{\fill}}ccr@{}}
\toprule
 & \multicolumn{3}{c}{Proactive score} \\
Phase 1 & without & with & $\Delta$ \\
\midrule
Qwen2.5-VL-3B & 26.9 & 45.1 & \textcolor[rgb]{0,.5,.2}{+18.2} \\
Qwen2.5-VL-7B & 33.3 & 43.3 & \textcolor[rgb]{0,.5,.2}{+10.0} \\
Qwen3.5-0.8B & 22.4 & 41.8 & \textcolor[rgb]{0,.5,.2}{+19.4} \\
Qwen3.5-2B & 32.2 & 45.0 & \textcolor[rgb]{0,.5,.2}{+12.8} \\
Qwen3.5-4B & 46.9 & 54.2 & \textcolor[rgb]{0,.5,.2}{+7.3} \\
Qwen3.5-9B & 49.4 & 54.7 & \textcolor[rgb]{0,.5,.2}{+5.3} \\
LFM2.5-1.6B (insertion) & 21.0 & 42.5 & \textcolor[rgb]{0,.5,.2}{+21.5} \\
LFM2.5-1.6B & 15.4 & 33.6 & \textcolor[rgb]{0,.5,.2}{+18.2} \\
LFM3-2B & 28.4 & 40.2 & \textcolor[rgb]{0,.5,.2}{+11.8} \\
\bottomrule
\end{tabular*}

\par\vspace{6pt}
\includegraphics[width=\linewidth]{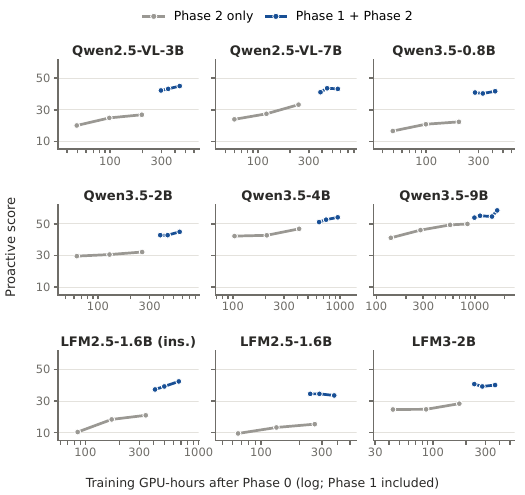}
\caption{\textbf{Phase 1 at a given Phase 2 budget, and at a given compute.} \textbf{Top:} proactive score (without ProactiveVideoQA) after 3{,}000 Phase 2 steps, starting from the Phase 0 checkpoint (without) or after Phase 1 (with): Phase 1 adds 5.3 to 21.5 points on every backbone. \textbf{Bottom:} the same backbones after 750, 1{,}500 and 3{,}000 Phase 2 steps (and 4{,}500 for Qwen3.5-9B) against training GPU-hours after Phase 0, Phase 1 included (number of steps $\times$ median seconds per step of the run $\times$ number of GPUs). Without Phase 1, more Phase 2 steps do not reach the scores with Phase 1: on Qwen3.5-9B, 4{,}500 steps without Phase 1 (50.0) stay below 3{,}000 steps with it (54.7). One run per point.}
\label{fig:phase1_gain}
\end{figure}

\begin{figure}[t]
\centering
\small
\begin{tabular*}{\linewidth}{@{}l@{\extracolsep{\fill}}rccc@{}}
\toprule
 & & \multicolumn{3}{c}{Proactive score} \\
\cmidrule(lr){3-5}
Phase 1 steps & GPU-h & 750 & 1{,}500 & 3{,}000 \\
\midrule
0 & 0 & 42.3 & 42.8 & 46.9 \\
2k & 44 & 45.7 & 44.5 & 47.4 \\
8k & 178 & \textbf{51.9} & 50.6 & 52.2 \\
24k (end) & 533 & 51.2 & \textbf{52.7} & \textbf{54.2} \\
\bottomrule
\end{tabular*}

\par\vspace{6pt}
\includegraphics[width=\linewidth]{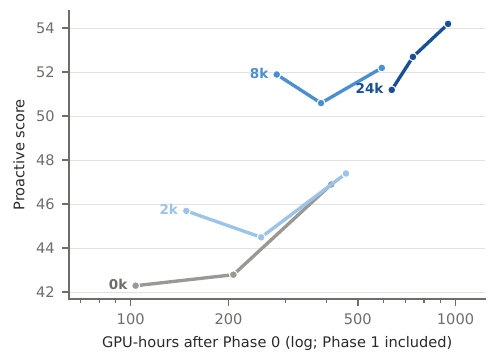}
\caption{\textbf{How long Phase 1 needs to be.} Qwen3.5-4B trained with Phase 2 for 750, 1{,}500 and 3{,}000 steps, starting after 0, 2k, 8k or 24k steps of the same Phase 1 run (24k is its end, the only checkpoint at the end of the learning-rate schedule). \textbf{Top:} proactive score (without ProactiveVideoQA); GPU-h: cost of the Phase 1 steps (number of steps $\times$ median seconds per step of the run $\times$ number of GPUs). 2k Phase 1 steps add 0.5 to 3.4 points, 8k steps 5.3 to 9.6, and 24k steps give the best scores after 1{,}500 and 3{,}000 Phase 2 steps. \textbf{Bottom:} the same points against training GPU-hours after Phase 0, Phase 1 included: at about 400 GPU-hours, 8k Phase 1 steps followed by 1{,}500 Phase 2 steps score higher than 3{,}000 Phase 2 steps alone (50.6 vs.\ 46.9). One run per point.}
\label{fig:phase1_length}
\end{figure}

\subsection{Benefits of Phase 1}
\label{app:miratrain}
{
\hCref{tab:phase1benefits}a in the main paper measures, for each backbone, the gain from Phase 1 after 3{,}000 Phase 2 steps. Here we ask whether this gain remains once the cost of Phase 1 is counted, and how long Phase 1 needs to be.
In \hCref{fig:phase1_gain} and \hCref{fig:phase1_length}, the proactive score is the mean of StreamingBench proactive, RIVER-Pro-Instant (mean of Short and Medium) and OmniMMI PA, without ProactiveVideoQA, which we did not run on the intermediate checkpoints; their values therefore differ from those of \hCref{tab:phase1benefits}. }

\myparagraph{Additional backbones.}
{\hCref{fig:phase1_gain} (top) extends \hCref{tab:phase1benefits}a with two backbones. Qwen3.5-2B fits the trend of its family, in which the gain decreases with model size (+19.4, +12.8, +7.3 and +5.3 from 0.8B to 9B). The token-insertion variant of LFM2.5-1.6B gains as much as its cross-attention variant (+21.5 vs.\ +18.2), so on this backbone the benefit of Phase 1 is not specific to the cross-attention design. Phase 1 also changes how models of different sizes rank: Qwen3.5-0.8B with Phase 1 (41.8) is above Qwen2.5-VL-7B without it (33.3), and Qwen3.5-2B with Phase 1 (45.0) comes close to Qwen3.5-4B without it (46.9).}

\myparagraph{Compute-matched comparison.}
{\hCref{fig:phase1_gain} (bottom) plots the same points against training GPU-hours after Phase 0, Phase 1 included. Without Phase 1, more Phase 2 steps do not reach the scores obtained with Phase 1: on Qwen3.5-9B, 4{,}500 Phase 2 steps without Phase 1 reach 50.0, below 3{,}000 steps after Phase 1 (54.7).}

\myparagraph{Phase 1 length.}
{In \hCref{fig:phase1_length}, Phase 2 starts from checkpoints of one Qwen3.5-4B Phase 1 run, taken after 0, 2k, 8k and 24k steps; only the 24k checkpoint is at the end of the learning-rate schedule. Even 2k Phase 1 steps (44 GPU-hours) add 0.5 to 3.4 points, and 8k steps add 5.3 to 9.6 points, at every Phase 2 budget. The full 24k steps give the best scores after 1{,}500 and 3{,}000 Phase 2 steps (52.7 and 54.2). At about 400 GPU-hours (385 against 414), 8k Phase 1 steps followed by 1{,}500 Phase 2 steps score higher than 3{,}000 Phase 2 steps alone (50.6 vs.\ 46.9).}

\myparagraph{Phase 1 data.}
\hCref{tab:suppl_datamix_full} gives the per-benchmark scores behind \hCref{tab:phase1benefits}b and repeats it with a second seed. With both seeds, training Phase 1 on \imgdata and \viddata together gives the highest proactive, video understanding, grounding and image scores.
The gain is largest on StreamingBench proactive: 47.2 and 44.4 with both datasets, against at most 28.0 with one of them.
\imgdata alone is ahead of \viddata alone on grounding (43.4 vs.\ 37.6 and 41.9 vs.\ 39.4) and on images (65.4 vs.\ 59.0 and 65.9 vs.\ 58.7) with both seeds.

\begin{table*}[t]
\centering
\footnotesize
\setlength{\tabcolsep}{3pt}
\resizebox{\textwidth}{!}{\begin{tabular}{@{}l cccc>{\columncolor{gray!12}}c cccccccc>{\columncolor{gray!12}}c ccc>{\columncolor{gray!12}}c c@{}}
\toprule
Phase 1 data & \multicolumn{5}{c}{Proactive} & \multicolumn{9}{c}{Video understanding} & \multicolumn{4}{c}{Grounding} & \multicolumn{1}{c}{Image} \\
\cmidrule(lr){2-6} \cmidrule(lr){7-15} \cmidrule(lr){16-19} \cmidrule(lr){20-20}
 & SB-PA & RIVER & PA & PVQA & Avg. & NQA & PT & MVB & VMME & LVB & MLVU & SB-RT & SB-SQA & Avg. & CSTA & ANet & QVH & Avg. & Avg. \\
\midrule
\multicolumn{20}{@{}l}{\emph{Seed 42 (as in \hCref{tab:phase1benefits}b)}} \\
LLaVA-Video & 9.6 & 32.3 & 39.5 & 34.5 & 29.0 & 76.7 & 64.4 & 60.3 & 54.2 & 52.9 & 61.3 & 68.7 & 39.2 & 59.7 & 32.0 & 25.4 & 30.0 & 29.1 & 55.4 \\
\viddata & 25.2 & 36.4 & 40.5 & 29.8 & 33.0 & 77.4 & 65.8 & 62.0 & 57.0 & 54.7 & 64.9 & 72.8 & \textbf{46.0} & 62.6 & 35.0 & 33.1 & 44.8 & 37.6 & 59.0 \\
\imgdata & 28.0 & 35.1 & 44.0 & 33.6 & 35.2 & 77.1 & \textbf{66.1} & \textbf{63.2} & \textbf{57.2} & 54.5 & \textbf{66.9} & \textbf{76.2} & 35.2 & 62.1 & 35.8 & 39.1 & 55.3 & 43.4 & 65.4 \\
\imgdata{} + \viddata & \textbf{47.2} & \textbf{37.2} & \textbf{51.0} & \textbf{35.0} & \textbf{42.6} & \textbf{78.2} & 66.0 & 62.8 & 57.1 & \textbf{57.1} & 66.5 & 75.9 & 41.2 & \textbf{63.1} & \textbf{36.6} & \textbf{42.1} & \textbf{61.1} & \textbf{46.6} & \textbf{66.6} \\
\midrule
\multicolumn{20}{@{}l}{\emph{Seed 43}} \\
LLaVA-Video & 17.6 & 28.2 & 30.0 & 33.3 & 27.3 & 77.0 & 64.2 & 61.1 & 54.1 & 50.7 & 56.3 & 68.6 & 36.8 & 58.6 & 34.6 & 29.3 & 36.6 & 33.5 & 54.3 \\
\viddata & 24.4 & 36.3 & 40.5 & 30.4 & 32.9 & 76.8 & 66.1 & 62.9 & 56.5 & 54.9 & 63.6 & 73.6 & \textbf{46.0} & 62.6 & 35.2 & 34.6 & 48.5 & 39.4 & 58.7 \\
\imgdata & 27.6 & 33.7 & 39.5 & 30.6 & 32.9 & 76.9 & 65.7 & 62.1 & 56.3 & 54.7 & 64.5 & 75.0 & 42.8 & 62.3 & 35.5 & 37.1 & 53.2 & 41.9 & 65.9 \\
\imgdata{} + \viddata & \textbf{44.4} & \textbf{36.7} & \textbf{51.5} & \textbf{33.4} & \textbf{41.5} & \textbf{78.1} & \textbf{67.3} & \textbf{63.7} & \textbf{57.7} & \textbf{56.5} & \textbf{65.7} & \textbf{75.2} & 43.2 & \textbf{63.4} & \textbf{36.9} & \textbf{39.8} & \textbf{55.0} & \textbf{43.9} & \textbf{66.6} \\
\bottomrule
\end{tabular}%
}
\caption{\textbf{Phase 1 data: per-benchmark scores and a second seed.} Qwen2.5-VL-3B trained with Phase 1 on LLaVA-Video-178K, on \viddata, on \imgdata, or on \imgdata and \viddata, then with the same Phase 2. Columns and averages as in \hCref{tab:mainresults}; Image: mean of the six image understanding benchmarks. Seed 42 gives the scores of \hCref{tab:phase1benefits}b. Bold: best of the column for each seed.}
\label{tab:suppl_datamix_full}
\end{table*}

\begin{table}[t]
\centering
\footnotesize
\setlength{\tabcolsep}{3pt}
\resizebox{\columnwidth}{!}{%
\begin{tabular}{lcccccc}
\toprule
 & \multicolumn{2}{c}{RIVER short} & \multicolumn{2}{c}{RIVER medium} & \multicolumn{2}{c}{OmniMMI PA} \\
\cmidrule(lr){2-3} \cmidrule(lr){4-5} \cmidrule(lr){6-7}
Request wording at test time & Wide & Narrow & Wide & Narrow & Wide & Narrow \\
\midrule
Benchmark wording & \textbf{48.0} & 29.0 & \textbf{24.2} & 14.9 & \textbf{33.0} & 14.3 \\
Held-out system prompt & \textbf{47.2} & 45.6 & \textbf{24.0} & 20.9 & \textbf{33.4} & 17.4 \\
Short, seen in training & 47.7 & \textbf{50.2} & 25.2 & \textbf{25.9} & \textbf{36.5} & 35.8 \\
\midrule
\multicolumn{7}{l}{\textit{Unseen rewordings}} \\
U1: synonyms & \textbf{48.8} & 45.2 & \textbf{24.5} & 22.8 & \textbf{39.6} & 34.7 \\
U2: long, implied request & \textbf{46.3} & 33.4 & \textbf{20.5} & 14.7 & \textbf{34.1} & 23.6 \\
U3: inside small talk & \textbf{46.7} & 35.3 & \textbf{22.2} & 16.5 & \textbf{33.1} & 30.7 \\
U4: on behalf of someone & \textbf{48.4} & 32.3 & \textbf{22.8} & 14.2 & \textbf{37.7} & 24.8 \\
U5: condition first, filler & \textbf{36.5} & 13.8 & \textbf{15.6} & 3.7 & \textbf{17.6} & 14.4 \\
\bottomrule
\end{tabular}}

\caption{\textbf{Robustness to the wording of requests.} Two Qwen2.5-VL-3B models trained with the same recipe: \emph{Wide} uses 341 system prompts and many wordings per request; \emph{Narrow} uses one system prompt and one wording (``Tell me when you see X.''). At test time, only the event request is rewritten, except in \emph{Held-out system prompt}: benchmark wording with one of two system prompts unseen by both models (mean). \emph{Short, seen}: Narrow's training wording. U1--U5: rewordings absent from training, two per level: synonyms; long, implied request; inside small talk; on behalf of someone; condition, then 20+ words of filler, then the request. RIVER Short and Medium: strict metric; OmniMMI PA: accuracy. Mean of two seeds; earlier recipe, before the removal of evaluation videos from the training data; 4{,}000 Phase 2 steps.}
\label{tab:suppl_wording}
\vspace{-0.25cm}
\end{table}

\subsection{Robustness to the wording of requests}
\label{app:wording}
We train two Qwen2.5-VL-3B models that differ only in the wording of the training data.
Both use an earlier version of our recipe, from before the removal of evaluation videos from the training data (\hCref{app:training}), with 4{,}000 Phase 2 steps; scores are the mean of two seeds.
The \emph{wide} model uses a pool of 341 system prompts and many wordings per request, the \emph{narrow} model one system prompt and the single wording ``Tell me when you see X.''
At test time, we rewrite only the event request of each benchmark item, keep the video and the event unchanged, and follow the evaluation protocol of the main results (\hCref{tab:suppl_wording}).
The narrow model matches the wide model only on its own training wording, and trails it on the benchmarks' own wordings (29.0 vs.\ 48.0 on RIVER Short, 14.3 vs.\ 33.0 on OmniMMI PA) and on the unseen rewordings U2--U5 (by 11 to 23 points on RIVER Short); from its training wording to U2--U5, its RIVER Short score drops from 50.2 to between 13.8 and 35.3.
On RIVER Short, the wide model stays within 2 points of its benchmark-wording score for U1--U4; among the rewordings, U5 gives the lowest score of both models on every benchmark.

\subsection{Memory of past frames}
\label{app:memory}
\label{app:gist_memory}
\begin{table}[t]
\centering
\small
\setlength{\tabcolsep}{3pt}
\begin{tabular}{@{}lr cc cc cc@{}}
\toprule
 & & \multicolumn{2}{c}{Qwen2.5-VL-3B} & \multicolumn{2}{c}{LFM3-2B} & \multicolumn{2}{c}{Qwen3.5-9B} \\
\cmidrule(lr){3-4} \cmidrule(lr){5-6} \cmidrule(l){7-8}
Hidden & $k$ & Pro. & Gr. & Pro. & Gr. & Pro. & Gr. \\
\midrule
-- & -- & 45.1 & 46.6 & 40.2 & 47.8 & 54.7 & 52.3 \\
tags & 0 & 32.0 & 6.0 & 27.5 & 4.3 & 54.3 & 13.2 \\
\midrule
timestamp & 0 & 37.4 & 9.2 & 34.7 & 6.5 & 53.0 & 15.3 \\
timestamp & 5 & 42.0 & 12.7 & 45.2 & 14.1 & 53.5 & 19.3 \\
delimiters & 0 & 43.6 & 44.3 & 39.2 & 39.0 & 55.8 & 51.8 \\
delimiters & 5 & 45.4 & 45.3 & 42.5 & 45.5 & 55.0 & 51.7 \\
silence/speak & 0 & 43.3 & 46.4 & 40.2 & 47.0 & 54.5 & 51.4 \\
silence/speak & 5 & 46.1 & 45.8 & 39.4 & 47.2 & 53.7 & 52.2 \\
\bottomrule
\end{tabular}

\caption{\textbf{Hiding one class of tokens.} Proactive (Pro.) and temporal grounding (Gr.) scores as in \hCref{tab:gist} when the timestamps, the image delimiters or the silence/speak tokens of the past frames older than the last $k$ frames are hidden. The first row corresponds to normal execution (unmasked) and the second row to all frame tags hidden.}
\label{tab:suppl_gist_k}
\vspace{-0.25cm}
\end{table}
In \hCref{appl:gist}, we mask the frame tags of all past frames at inference, and in a second setting the silence and speak tokens as well.
\hCref{app:gist_knockout} varies how far back the masking reaches and which tokens it hides, \hCref{app:gist_examples} checks that the outputs under masking keep their format, and \hCref{app:attention} measures, without masking, whether the model attends to the frame tags of the scene that a question asks about.

\subsubsection{Masking experiments}
\label{app:gist_knockout}
\begin{figure*}[t]
\centering
\includegraphics[width=\textwidth]{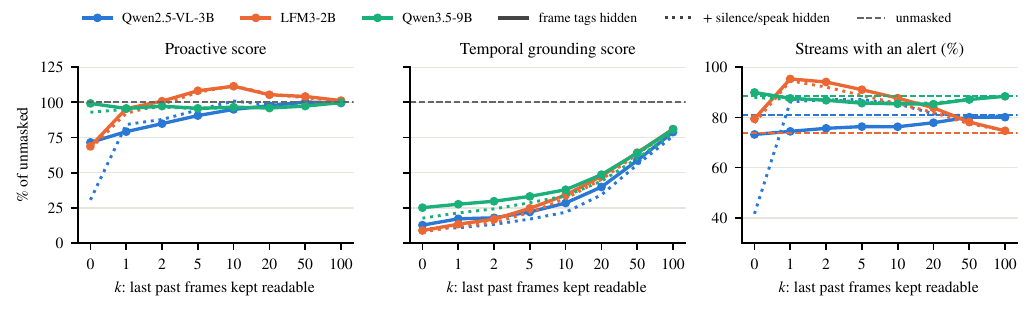}
\caption{\textbf{How far back do the models need to read?} Left and middle: proactive and temporal grounding scores, in \% of the unmasked model, as a function of the number $k$ of last past frames whose frame tags (and silence/speak tokens) stay readable (proactive: mean of StreamingBench proactive, RIVER and OmniMMI PA; grounding: mean R@0.5 of the three TimeLens benchmarks). Right: share of the OmniMMI PA and RIVER streams with at least one alert; dashed: unmasked model. Proactive scores recover after a few frames; grounding reaches 76 to 81\% of the unmasked score at $k = 100$. Video understanding was evaluated only at $k = 0$ (\hCref{tab:gist}). One seed.}
\label{fig:suppl_gist_k}
\end{figure*}

At inference only, later tokens cannot read the hidden tokens of the past frames older than the last $k$ frames; $k = 0$ hides those of all past frames, as in \hCref{tab:gist}.
The user's questions and the assistant's replies stay visible, and in Qwen3.5 the GDN layers are not masked.
\hCref{fig:suppl_gist_k} varies $k$ when hiding the frame tags, with or without the silence/speak tokens, and \hCref{tab:suppl_gist_k} hides one class of tokens at a time.

\begin{figure*}[tbh]
\centering
\includegraphics[width=\textwidth]{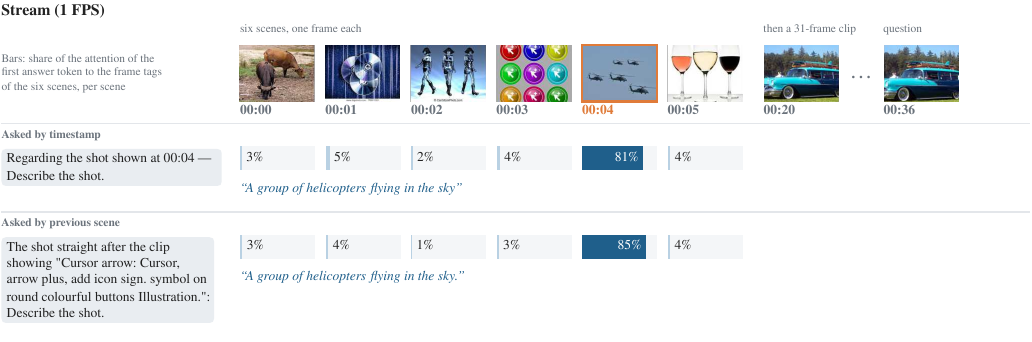}
\caption{\textbf{The attention readout on one stream.} Six single-frame scenes are followed by a 31-frame clip, and the question comes on its last frame (00:36). The same scene (orange) is asked by its timestamp and by the caption of the scene before it. Bars: share of the attention of the first answer token to the frame tags of the six scenes that goes to each scene; the asked scene receives 81\% and 85\%. Blue: the answer of the model. Qwen2.5-VL-3B.}
\label{fig:suppl_attention_example}
\end{figure*}

\textit{Proactive tasks need the last seconds of the video.}
For Qwen2.5-VL-3B, keeping the last 5 to 10 frames readable brings the proactive score back close to the unmasked model (42.5 vs.\ 45.1 at $k = 10$), and the proactive score of Qwen3.5-9B barely changes at any $k$.
With the silence/speak tokens hidden as well, keeping only the previous frame readable lifts the proactive score of Qwen2.5-VL-3B from 13.8 to 37.7, and its share of streams with an alert from 42 to 86\%.
Masking mostly causes missed alerts rather than mistimed ones: for Qwen2.5-VL-3B on RIVER Short, with all past frame tags hidden, misses rise from 18.7 to 24.4\% of the streams while early alerts stay at 19\%, and with the silence/speak tokens hidden as well they reach 52.5\%.
Interestingly, the proactive score of LFM3-2B even exceeds its unmasked score for $k \geq 2$.

\textit{Temporal grounding needs the timestamps of distant frames.}
Grounding recovers on Charades-STA, whose videos last about 30\,s, only at $k = 50$, and is still below the unmasked model at $k = 100$ on the longer ActivityNet and QVHighlights videos, for all models.
Hiding the timestamps alone causes most of the drop, while hiding only the silence/speak tokens leaves grounding within one point of the unmasked model; hiding only the image delimiters costs 0.5 to 2.3 points for the Qwen models and 8.8 points for LFM3-2B (\hCref{tab:suppl_gist_k}).

\subsubsection{Outputs under masking}
\label{app:gist_examples}
Hiding tokens at inference places the models in a mode it has not seen during training, so a drop in \hCref{tab:gist} may come from malformed outputs rather than lost memory.
We  compare the models outputs of \hcref{tab:gist} on all items of its benchmarks, without masking and in the two masked settings, and show examples for the three tasks (\cref{tab:suppl_gist_examples_grounding,tab:suppl_gist_examples,tab:suppl_gist_examples_understanding}).

\myparagraph{The outputs keep their format.}
At most 2.5\% of the outputs are malformed in any setting.
Multiple-choice answers remain valid option letters, and grounding answers remain time spans.
For Qwen2.5-VL-3B, at least 99.8\% of the Charades-STA answers parse correctly, and 99 to 100\% of the alerts name the correct requested event.

\myparagraph{Temporal grounding is lost.}
Without the frame tags, grounding answers collapse to a short span at the start of the video (\hCref{tab:suppl_gist_examples_grounding}): on Charades-STA, 49\% of the answers of Qwen2.5-VL-3B start at 0\,s, and 77\% with the silence/speak tokens hidden as well, against 36\% unmasked.
Masking changes on average 19 to 32\% of the multiple-choice answers, depending on the model and setting; in the items we inspected, questions about the time or order of past scenes change their answer (``At what time does a man in military uniform appear?''), while questions about the gist of the video mostly keep theirs.
In proactive tasks, Qwen2.5-VL-3B more often gives no alert (streams with an alert: 81\% unmasked, 73\% with the frame tags hidden and 42\% with the silence/speak tokens hidden as well), while LFM3-2B and Qwen3.5-9B do not (\hCref{fig:suppl_gist_k}, right).

\begin{table}[t]
\centering
\small
\setlength{\tabcolsep}{4pt}
\begin{tabular}{@{}ll cc@{}}
\toprule
 & & \multicolumn{2}{c}{\paper} \\
\cmidrule(l){3-4}
Scenes & Asked by & Qwen2.5-VL-3B & Qwen3.5-9B \\
\midrule
6 frames & timestamp & 94.8 & 99.4 \\
6 frames & previous scene & 93.2 & 96.3 \\
6 clips & timestamp & 99.7 & 99.8 \\
6 clips & previous scene & 95.2 & 98.3 \\
\bottomrule
\end{tabular}
\caption{\textbf{Where the answer looks.} Share of questions (\%) in which the first answer token attends most to the frame tags of the asked scene, among six scenes of the same kind.}%
\label{tab:suppl_attention}
\vspace{-0.3cm}
\end{table}

\subsubsection{Attention to the frame tags}
\label{app:attention}
We ask where the model looks when it answers a question about a past scene.
We build 200 synthetic streams at 1\,FPS that each show six different images as scenes of the same kind, either six single frames or six five-frame clips, followed by an unrelated clip.
On the last frame, the user asks the model to describe one of the six scenes and refers to it either by its timestamp (``Regarding the shot shown at 00:04 --- Describe the shot.'') or by the scene before it (``The shot straight after the clip showing `$\langle$caption$\rangle$': Describe the shot.'').
The question therefore says nothing about the content of the asked scene.
Every scene of every stream is asked in turn; the first scene can only be asked by its timestamp.
At the position that predicts the first answer token, we record the attention to the frame tags (image delimiters and timestamp) of every past frame, in the upper layers of the language model (layers 16 to 35 for Qwen2.5-VL-3B, with the attention weighted by the norm of the value vectors; the four upper full-attention layers for Qwen3.5-9B).
\hCref{tab:suppl_attention} gives the share of questions in which the asked scene receives the most attention among the six; chance is 16.7\%.
\hCref{fig:suppl_attention_example} shows this readout on one stream, for both forms of the question.

\begin{table*}[t]
\centering
\scriptsize
\setlength{\tabcolsep}{2.5pt}
\begin{tabular}{@{}p{4.6cm} c ccc ccc ccc@{}}
\toprule
 & & \multicolumn{3}{c}{Qwen2.5-VL-3B} & \multicolumn{3}{c}{LFM3-2B} & \multicolumn{3}{c}{Qwen3.5-9B} \\
\cmidrule(lr){3-5} \cmidrule(lr){6-8} \cmidrule(l){9-11}
Event to localize & GT (s) & -- & tags & + sil. & -- & tags & + sil. & -- & tags & + sil. \\
\midrule
\multicolumn{11}{@{}l}{\textit{Charades-STA}} \\
A person is pretending to write something in a notebook. & 0--22 & \textcolor[rgb]{0,.5,.2}{\textbf{0--21}} & \textcolor[rgb]{.75,0,0}{0--10} & \textcolor[rgb]{.75,0,0}{0--5} & \textcolor[rgb]{0,.5,.2}{\textbf{0--21}} & \textcolor[rgb]{.75,0,0}{0--3.9} & \textcolor[rgb]{.75,0,0}{0--1} & \textcolor[rgb]{0,.5,.2}{\textbf{0--21.4}} & \textcolor[rgb]{0,.5,.2}{\textbf{0--31.9}} & \textcolor[rgb]{.75,0,0}{0--10} \\
A man is lying in bed looking at a laptop.\textsuperscript{\dag} & 0--2 & \textcolor[rgb]{.75,0,0}{0--13} & \textcolor[rgb]{0,.5,.2}{\textbf{0--2}} & \textcolor[rgb]{0,.5,.2}{\textbf{0--2}} & \textcolor[rgb]{.75,0,0}{0--5} & \textcolor[rgb]{0,.5,.2}{\textbf{0--2}} & \textcolor[rgb]{0,.5,.2}{\textbf{0--2}} & \textcolor[rgb]{.75,0,0}{0--5} & \textcolor[rgb]{.75,0,0}{0--16.9} & \textcolor[rgb]{.75,0,0}{0--17.1} \\
\midrule
\multicolumn{11}{@{}l}{\textit{ActivityNet}} \\
The outside of a paintball store is shown. & 3--6 & \textcolor[rgb]{0,.5,.2}{\textbf{1--6}} & \textcolor[rgb]{.75,0,0}{0--2} & \textcolor[rgb]{.75,0,0}{0--2} & \textcolor[rgb]{0,.5,.2}{\textbf{2--5}} & \textcolor[rgb]{.75,0,0}{0--2} & \textcolor[rgb]{.75,0,0}{0--2} & \textcolor[rgb]{0,.5,.2}{\textbf{4--6}} & \textcolor[rgb]{.75,0,0}{0--1} & \textcolor[rgb]{.75,0,0}{0--1} \\
People wear green clothes and show the medals hanging around their necks. & 97--103 & \textcolor[rgb]{0,.5,.2}{\textbf{97--103}} & \textcolor[rgb]{.75,0,0}{12--14} & \textcolor[rgb]{.75,0,0}{0--2} & \textcolor[rgb]{0,.5,.2}{\textbf{97--102}} & \textcolor[rgb]{.75,0,0}{0--2} & \textcolor[rgb]{.75,0,0}{0--2} & \textcolor[rgb]{0,.5,.2}{\textbf{100--103}} & \textcolor[rgb]{.75,0,0}{24--27} & \textcolor[rgb]{.75,0,0}{17--20} \\
\midrule
\multicolumn{11}{@{}l}{\textit{QVHighlights}} \\
Three men are hanging out on a desert road. & 31--57 & \textcolor[rgb]{0,.5,.2}{\textbf{19--57}} & \textcolor[rgb]{.75,0,0}{0--2} & \textcolor[rgb]{.75,0,0}{0--2} & \textcolor[rgb]{0,.5,.2}{\textbf{19--57}} & \textcolor[rgb]{.75,0,0}{0--3} & \textcolor[rgb]{.75,0,0}{0--2} & \textcolor[rgb]{0,.5,.2}{\textbf{20--58}} & \textcolor[rgb]{.75,0,0}{0--2} & \textcolor[rgb]{.75,0,0}{0--1.9} \\
The woman gives a thumbs up.\textsuperscript{\dag} & 46--48 & \textcolor[rgb]{.75,0,0}{45--47} & \textcolor[rgb]{.75,0,0}{0--2} & \textcolor[rgb]{.75,0,0}{0--2.1} & \textcolor[rgb]{0,.5,.2}{\textbf{46--49}} & \textcolor[rgb]{.75,0,0}{\textit{none}} & \textcolor[rgb]{.75,0,0}{\textit{none}} & \textcolor[rgb]{0,.5,.2}{\textbf{45--47.5}} & \textcolor[rgb]{.75,0,0}{1--3} & \textcolor[rgb]{.75,0,0}{0--2.1} \\
\bottomrule
\end{tabular}

\caption{\textbf{Temporal grounding examples under masking.} Predicted span (s) with nothing hidden (--), the frame tags hidden (tags) and the silence/speak tokens hidden as well (+ sil.); \textcolor[rgb]{0,.5,.2}{\textbf{bold green}} if correct (IoU $\geq 0.5$), \textcolor[rgb]{.75,0,0}{red} otherwise; \textit{none}: the answer restates the event without a time span. Without the frame tags, the models answer with a short span at the start of the video, which is only correct when the event happens there. Items drawn at random (seed 2026, same items for the three models), except \dag: picked by hand.}
\label{tab:suppl_gist_examples_grounding}
\end{table*}

\begin{table*}[t]
\centering
\scriptsize
\setlength{\tabcolsep}{2.5pt}
\begin{tabular}{@{}p{5.6cm} c ccc ccc ccc@{}}
\toprule
 & & \multicolumn{3}{c}{Qwen2.5-VL-3B} & \multicolumn{3}{c}{LFM3-2B} & \multicolumn{3}{c}{Qwen3.5-9B} \\
\cmidrule(lr){3-5} \cmidrule(lr){6-8} \cmidrule(l){9-11}
Request & Req.\,/\,event & -- & tags & + sil. & -- & tags & + sil. & -- & tags & + sil. \\
\midrule
\multicolumn{11}{@{}l}{\textit{StreamingBench}} \\
When the dealer starts dealing cards to the players, output ``Dealing cards''. & 400 / 405 & \textcolor[rgb]{0,.5,.2}{\textbf{405}} & \textcolor{gray}{--} & \textcolor{gray}{--} & \textcolor[rgb]{0,.5,.2}{\textbf{405}} & \textcolor[rgb]{0,.5,.2}{\textbf{406}} & \textcolor[rgb]{0,.5,.2}{\textbf{406}} & \textcolor[rgb]{0,.5,.2}{\textbf{405}} & \textcolor[rgb]{0,.5,.2}{\textbf{405}} & \textcolor[rgb]{0,.5,.2}{\textbf{405}} \\
When Bingham's break score changes to 88, output ``88''. & 443 / 448 & \textcolor[rgb]{0,.5,.2}{\textbf{449}} & \textcolor[rgb]{.75,0,0}{452\textsuperscript{l}} & \textcolor{gray}{--} & \textcolor[rgb]{0,.5,.2}{\textbf{449}} & \textcolor{gray}{--} & \textcolor{gray}{--} & \textcolor[rgb]{0,.5,.2}{\textbf{449}} & \textcolor[rgb]{0,.5,.2}{\textbf{449}} & \textcolor[rgb]{0,.5,.2}{\textbf{449}} \\
When five black cards appear on the table at the same time, output ``black 5''.\textsuperscript{\dag} & 749 / 767 & \textcolor[rgb]{0,.5,.2}{\textbf{767}} & \textcolor{gray}{--} & \textcolor{gray}{--} & \textcolor{gray}{--} & \textcolor{gray}{--} & \textcolor{gray}{--} & \textcolor[rgb]{.75,0,0}{765\textsuperscript{e}} & \textcolor[rgb]{.75,0,0}{765\textsuperscript{e}} & \textcolor{gray}{--} \\
\midrule
\multicolumn{11}{@{}l}{\textit{RIVER Short}} \\
`Man sits on a desk with a binder in front of time' & 24 / 42 & \textcolor[rgb]{0,.5,.2}{\textbf{41}} & \textcolor[rgb]{0,.5,.2}{\textbf{42}} & \textcolor{gray}{--} & \textcolor[rgb]{.75,0,0}{46\textsuperscript{l}} & \textcolor[rgb]{0,.5,.2}{\textbf{42}} & \textcolor[rgb]{0,.5,.2}{\textbf{41}} & \textcolor[rgb]{0,.5,.2}{\textbf{42}} & \textcolor[rgb]{0,.5,.2}{\textbf{42}} & \textcolor[rgb]{0,.5,.2}{\textbf{42}} \\
`a woman shows the camera an enamel pin'\textsuperscript{\dag} & 39 / 58 & \textcolor[rgb]{.75,0,0}{52\textsuperscript{e}} & \textcolor[rgb]{0,.5,.2}{\textbf{60}} & \textcolor[rgb]{0,.5,.2}{\textbf{60}} & \textcolor[rgb]{0,.5,.2}{\textbf{60}} & \textcolor[rgb]{.75,0,0}{51\textsuperscript{e}} & \textcolor[rgb]{.75,0,0}{51\textsuperscript{e}} & \textcolor[rgb]{.75,0,0}{51\textsuperscript{e}} & \textcolor[rgb]{.75,0,0}{51\textsuperscript{e}} & \textcolor[rgb]{.75,0,0}{51\textsuperscript{e}} \\
`Different cards are on display on a shelf'\textsuperscript{\dag} & 99 / 124 & \textcolor[rgb]{0,.5,.2}{\textbf{124}} & \textcolor{gray}{--} & \textcolor{gray}{--} & \textcolor[rgb]{0,.5,.2}{\textbf{124}} & \textcolor[rgb]{0,.5,.2}{\textbf{123}} & \textcolor[rgb]{0,.5,.2}{\textbf{123}} & \textcolor[rgb]{0,.5,.2}{\textbf{124}} & \textcolor[rgb]{0,.5,.2}{\textbf{124}} & \textcolor[rgb]{0,.5,.2}{\textbf{124}} \\
\midrule
\multicolumn{11}{@{}l}{\textit{RIVER Medium}} \\
`Vlogger gives a tour of their hotel room' & 13 / 72 & \textcolor[rgb]{.75,0,0}{76\textsuperscript{l}} & \textcolor{gray}{--} & \textcolor{gray}{--} & \textcolor{gray}{--} & \textcolor{gray}{--} & \textcolor{gray}{--} & \textcolor[rgb]{0,.5,.2}{\textbf{74}} & \textcolor[rgb]{0,.5,.2}{\textbf{74}} & \textcolor[rgb]{0,.5,.2}{\textbf{74}} \\
`I clean the sink'\textsuperscript{\dag} & 216 / 262 & \textcolor{gray}{--} & \textcolor{gray}{--} & \textcolor{gray}{--} & \textcolor[rgb]{.75,0,0}{277\textsuperscript{l}} & \textcolor[rgb]{.75,0,0}{224\textsuperscript{e}}\textsuperscript{+44!} & \textcolor[rgb]{.75,0,0}{248\textsuperscript{e}} & \textcolor[rgb]{.75,0,0}{240\textsuperscript{e}}\textsuperscript{+3} & \textcolor[rgb]{.75,0,0}{242\textsuperscript{e}}\textsuperscript{+4} & \textcolor[rgb]{.75,0,0}{243\textsuperscript{e}}\textsuperscript{+4} \\
\midrule
\multicolumn{11}{@{}l}{\textit{OmniMMI PA}} \\
Notify me when a young woman wearing sunglasses talks to the camera and opens a bottle of champagne on the beach.\textsuperscript{\dag} & 52--78 & \textcolor[rgb]{0,.5,.2}{\textbf{73}} & \textcolor{gray}{--} & \textcolor{gray}{--} & \textcolor{gray}{--} & \textcolor{gray}{--} & \textcolor[rgb]{0,.5,.2}{\textbf{63}}\textsuperscript{+1} & \textcolor[rgb]{0,.5,.2}{\textbf{73}} & \textcolor[rgb]{0,.5,.2}{\textbf{73}} & \textcolor[rgb]{0,.5,.2}{\textbf{73}} \\
\bottomrule
\end{tabular}

\caption{\textbf{Proactive examples under masking.} Time (s) of the first alert after the request with nothing hidden (--), the frame tags hidden (tags) and the silence/speak tokens hidden as well (+ sil.): \textcolor[rgb]{0,.5,.2}{\textbf{bold green}} = on time, \textcolor[rgb]{.75,0,0}{red} = too early (\textsuperscript{e}) or too late (\textsuperscript{l}), \textcolor{gray}{--} = no alert; \textsuperscript{+n} = $n$ further alerts (! repetitive). Req.\,/\,event: time of the request and of the event (OmniMMI PA: the window in which an alert counts). StreamingBench counts an alert 0 to 2\,s after the event, RIVER within 2\,s of it. Selection as in \hCref{tab:suppl_gist_examples_grounding}.}
\label{tab:suppl_gist_examples}
\end{table*}

\begin{table*}[t]
\centering
\scriptsize
\setlength{\tabcolsep}{2.5pt}
\begin{tabular}{@{}p{7.4cm} c ccc ccc ccc@{}}
\toprule
 & & \multicolumn{3}{c}{Qwen2.5-VL-3B} & \multicolumn{3}{c}{LFM3-2B} & \multicolumn{3}{c}{Qwen3.5-9B} \\
\cmidrule(lr){3-5} \cmidrule(lr){6-8} \cmidrule(l){9-11}
Question & GT & -- & tags & + sil. & -- & tags & + sil. & -- & tags & + sil. \\
\midrule
\multicolumn{11}{@{}l}{\textit{NExT-QA}} \\
What did the lady do in the middle of the video after nodding and listening for a while? & B & \textcolor[rgb]{0,.5,.2}{\textbf{B}} & \textcolor[rgb]{.75,0,0}{A} & \textcolor[rgb]{.75,0,0}{A} & \textcolor[rgb]{0,.5,.2}{\textbf{B}} & \textcolor[rgb]{.75,0,0}{A} & \textcolor[rgb]{.75,0,0}{A} & \textcolor[rgb]{0,.5,.2}{\textbf{B}} & \textcolor[rgb]{0,.5,.2}{\textbf{B}} & \textcolor[rgb]{0,.5,.2}{\textbf{B}} \\
Why did the man's boat end up turning in the other direction at the end?\textsuperscript{\dag} & B & \textcolor[rgb]{0,.5,.2}{\textbf{B}} & \textcolor[rgb]{0,.5,.2}{\textbf{B}} & \textcolor[rgb]{0,.5,.2}{\textbf{B}}\textsuperscript{*} & \textcolor[rgb]{0,.5,.2}{\textbf{B}} & \textcolor[rgb]{0,.5,.2}{\textbf{B}} & \textcolor[rgb]{0,.5,.2}{\textbf{B}} & \textcolor[rgb]{0,.5,.2}{\textbf{B}} & \textcolor[rgb]{0,.5,.2}{\textbf{B}} & \textcolor[rgb]{0,.5,.2}{\textbf{B}} \\
\midrule
\multicolumn{11}{@{}l}{\textit{MVBench}} \\
How many times did the person show objects to the camera?\textsuperscript{\dag} & B & \textcolor[rgb]{0,.5,.2}{\textbf{B}} & \textcolor[rgb]{.75,0,0}{C} & \textcolor[rgb]{.75,0,0}{C} & \textcolor[rgb]{0,.5,.2}{\textbf{B}} & \textcolor[rgb]{.75,0,0}{C} & \textcolor[rgb]{.75,0,0}{C} & \textcolor[rgb]{0,.5,.2}{\textbf{B}} & \textcolor[rgb]{0,.5,.2}{\textbf{B}} & \textcolor[rgb]{.75,0,0}{C} \\
\midrule
\multicolumn{11}{@{}l}{\textit{PerceptionTest}} \\
Is the camera moving or static?\textsuperscript{\dag} & C & \textcolor[rgb]{0,.5,.2}{\textbf{C}} & \textcolor[rgb]{.75,0,0}{A} & \textcolor[rgb]{.75,0,0}{A} & \textcolor[rgb]{0,.5,.2}{\textbf{C}} & \textcolor[rgb]{.75,0,0}{A} & \textcolor[rgb]{.75,0,0}{A} & \textcolor[rgb]{0,.5,.2}{\textbf{C}} & \textcolor[rgb]{0,.5,.2}{\textbf{C}} & \textcolor[rgb]{0,.5,.2}{\textbf{C}} \\
\midrule
\multicolumn{11}{@{}l}{\textit{Video-MME Medium}} \\
What is this video mainly about? & B & \textcolor[rgb]{0,.5,.2}{\textbf{B}} & \textcolor[rgb]{0,.5,.2}{\textbf{B}} & \textcolor[rgb]{0,.5,.2}{\textbf{B}} & \textcolor[rgb]{0,.5,.2}{\textbf{B}} & \textcolor[rgb]{0,.5,.2}{\textbf{B}} & \textcolor[rgb]{0,.5,.2}{\textbf{B}} & \textcolor[rgb]{0,.5,.2}{\textbf{B}} & \textcolor[rgb]{0,.5,.2}{\textbf{B}} & \textcolor[rgb]{0,.5,.2}{\textbf{B}} \\
At what time does a man in military uniform appear in the video? & C & \textcolor[rgb]{0,.5,.2}{\textbf{C}} & \textcolor[rgb]{.75,0,0}{B} & \textcolor[rgb]{.75,0,0}{B} & \textcolor[rgb]{0,.5,.2}{\textbf{C}} & \textcolor[rgb]{.75,0,0}{B} & \textcolor[rgb]{.75,0,0}{B} & \textcolor[rgb]{0,.5,.2}{\textbf{C}} & \textcolor[rgb]{.75,0,0}{B} & \textcolor[rgb]{.75,0,0}{B} \\
What is the first competition conducted in the video? & C & \textcolor[rgb]{0,.5,.2}{\textbf{C}} & \textcolor[rgb]{.75,0,0}{B} & \textcolor[rgb]{.75,0,0}{A} & \textcolor[rgb]{0,.5,.2}{\textbf{C}} & \textcolor[rgb]{.75,0,0}{B} & \textcolor[rgb]{.75,0,0}{A} & \textcolor[rgb]{0,.5,.2}{\textbf{C}} & \textcolor[rgb]{0,.5,.2}{\textbf{C}} & \textcolor[rgb]{.75,0,0}{B} \\
\midrule
\multicolumn{11}{@{}l}{\textit{MLVU}} \\
Why did the cartoon mouse stop running?\textsuperscript{\dag} & A & \textcolor[rgb]{.75,0,0}{C} & \textcolor[rgb]{0,.5,.2}{\textbf{A}} & \textcolor[rgb]{0,.5,.2}{\textbf{A}} & \textcolor[rgb]{0,.5,.2}{\textbf{A}} & \textcolor[rgb]{0,.5,.2}{\textbf{A}} & \textcolor[rgb]{0,.5,.2}{\textbf{A}} & \textcolor[rgb]{0,.5,.2}{\textbf{A}} & \textcolor[rgb]{0,.5,.2}{\textbf{A}} & \textcolor[rgb]{.75,0,0}{C} \\
\midrule
\multicolumn{11}{@{}l}{\textit{StreamingBench real-time}} \\
What is located to the left of the pedestrian pathway? & C & \textcolor[rgb]{0,.5,.2}{\textbf{C}} & \textcolor[rgb]{0,.5,.2}{\textbf{C}} & \textcolor[rgb]{0,.5,.2}{\textbf{C}} & \textcolor[rgb]{0,.5,.2}{\textbf{C}} & \textcolor[rgb]{0,.5,.2}{\textbf{C}} & \textcolor[rgb]{0,.5,.2}{\textbf{C}} & \textcolor[rgb]{0,.5,.2}{\textbf{C}} & \textcolor[rgb]{0,.5,.2}{\textbf{C}} & \textcolor[rgb]{0,.5,.2}{\textbf{C}} \\
\midrule
\multicolumn{11}{@{}l}{\textit{StreamingBench sequential}} \\
Who is preparing to serve the ball now? & A & \textcolor[rgb]{0,.5,.2}{\textbf{A}} & \textcolor[rgb]{.75,0,0}{B} & \textcolor[rgb]{.75,0,0}{B} & \textcolor[rgb]{.75,0,0}{B} & \textcolor[rgb]{.75,0,0}{C} & \textcolor[rgb]{.75,0,0}{C} & \textcolor[rgb]{0,.5,.2}{\textbf{A}} & \textcolor[rgb]{.75,0,0}{B} & \textcolor[rgb]{.75,0,0}{B} \\
\bottomrule
\end{tabular}

\caption{\textbf{Video understanding examples under masking.} Chosen option with nothing hidden (--), the frame tags hidden (tags) and the silence/speak tokens hidden as well (+ sil.); \textcolor[rgb]{0,.5,.2}{\textbf{bold green}} if correct, \textcolor[rgb]{.75,0,0}{red} otherwise; \textsuperscript{*}: letter followed by the option text. Selection as in \hCref{tab:suppl_gist_examples_grounding}.}
\label{tab:suppl_gist_examples_understanding}
\end{table*}

\clearpage

\end{document}